\documentclass[10pt,twocolumn,letterpaper]{article}
\ifdefined\pdfminorversion\pdfminorversion=7\fi
\usepackage[pagenumbers]{cvpr}
\usepackage[T1,OT1]{fontenc}
\usepackage{cuted}
\usepackage{currfile}
\usepackage{caption}
\usepackage{booktabs}
\usepackage{multirow}
\usepackage{amsmath}
\usepackage{amssymb}
\usepackage{graphicx}
\usepackage{microtype}
\usepackage{xspace}
\usepackage{colortbl}

\newcommand{\paper}{\textnormal{\textsc{SurgVerse}}\xspace}
\newcommand{\benchname}{\textsc{SAFE}}
\newcommand{\svs}{\textnormal{\textsc{SurgVerse}}-stop\xspace}
\newcommand{\svpd}{\textnormal{\textsc{SurgVerse}}-PD\xspace}
\newcommand{\cosmosh}{\textnormal{\textsc{Cosmos-H}}\xspace}
\newcommand{\dreams}{\textnormal{\textsc{Cosmos-H-Dreams}}\xspace}
\newcommand{\egswm}{\textnormal{\textsc{EG-SWM}}\xspace}
\newcommand{\medgrpo}{\textnormal{\textsc{MedGRPO}}\xspace}
\newcommand{\vggt}{\textnormal{\textsc{VGGT-}}\ensuremath{\Omega}\xspace}

\usepackage{placeins}
\usepackage{needspace}

\newsavebox{\paperTableBox}
\newcommand{\fittable}[1]{\sbox{\paperTableBox}{#1}\ifdim\wd\paperTableBox>\linewidth\resizebox{\linewidth}{!}{\usebox{\paperTableBox}}\else\usebox{\paperTableBox}\fi}

\definecolor{linkblue}{rgb}{0.15,0.34,0.56}
\usepackage[breaklinks,colorlinks,allcolors=linkblue,hypertexnames=false]{hyperref}
\title{Improving Counterfactual Action Faithfulness for Surgical World Models}
\author{Ziyan Wu\textsuperscript{1}, Zhongpai Gao\textsuperscript{1}, Benjamin Planche\textsuperscript{1}, Meng Zheng\textsuperscript{1}, Chaoyi Zhou\textsuperscript{1,2}\thanks{This author’s contribution was made during his internship at United Imaging Intelligence, Boston, MA, USA.},\\ Anwesa Choudhuri\textsuperscript{1}, Terrence Chen\textsuperscript{1}\\
\textsuperscript{1}United Imaging Intelligence, Boston, MA, USA \\
\textsuperscript{2}Clemson University, Clemson, SC, USA \\
}

\date{}
\hypersetup{pdftitle={\thetitle}}
\makeatletter
\patchcmd{\@maketitle}{\vskip .375in}{\vskip .15in}{}{}
\patchcmd{\@maketitle}{\vspace*{24pt}}{\vspace*{12pt}}{}{}
\patchcmd{\abstract}{\vspace*{12pt}}{\vspace*{5pt}}{}{}
\apptocmd{\@maketitle}{  \begin{minipage}{\textwidth}
    \centering
    \vspace{-1em}
    \includegraphics[width=\textwidth]{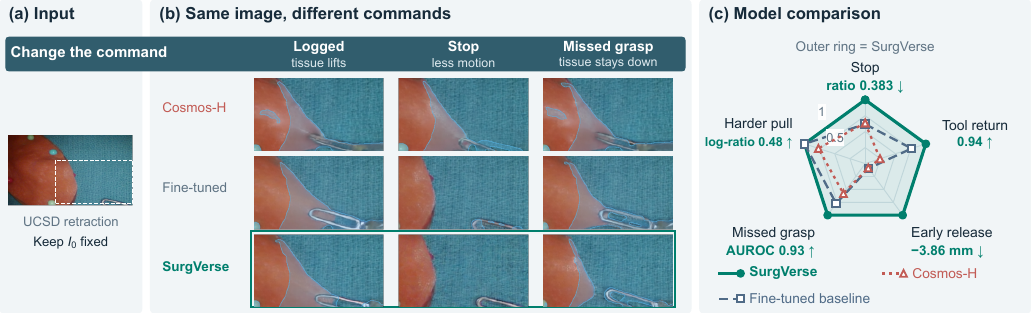}
    \captionof{figure}{\textbf{A plausible video can follow the wrong command.} (a)~Shared UCSD input~\cite{chen2026ucsd}. (b)~End frames; blue marks change from input. (c)~Scores scaled to \paper{} on each axis; outer labels give its raw values. Release measures decoupling, not recoil. Definitions: supplement Sec.~\ref*{sec:suppl_teaser_radar}.}
    \label{fig:teaser}
    \vspace{-.5em}
  \end{minipage}
}{}{\PackageError{preprint}{Could not place the teaser}{}}
\makeatother

\begin{document}
\raggedbottom
\maketitle
\begin{abstract}
\benchname{} (Surgical Action-Faithfulness Evaluation) benchmarks command response in surgical video world models and consequence accuracy where exact outcomes are known. Across five datasets, it combines same-frame command edits, tool/tissue tracks, and clinical judgments. Open models retain 50--98\% of logged motion under stop commands. We propose \paper{}, a method combining chunk-relative commands, replay pairs, and real failures. It improves stopping on all five datasets while leaving residual motion. Matched ablations show that failure data improves grasp/release responses, while replay pairs improve stopping, reach, and return. Thirty-nine blinded clinicians rate command following $1.57$ points higher than the fine-tuned baseline (1--5 scale). On appearance-transferred LapGym, replay pairs lower false success from $15.0\%$ to $1.7\%$ on five always-failing policies across two training seeds. In SurRoL, they improve tool tracking but predict success in $18/24$ fast grasps that all fail in execution. We believe \benchname{} and \paper{} will help researchers build and evaluate surgical world models that follow commands faithfully and predict their consequences reliably.
\end{abstract}

\section{Introduction}
\label{sec:intro}

A surgical simulator should answer a simple question: what would happen if the robot took a different action? Action-conditioned video world models generate a future from an endoscopic image and robot commands, potentially supporting policy evaluation, training, and rehearsal~\cite{yang2024unisim,quevedo2026worldgym,zhang2025worldinworld,he2025surgworld,cosmossurgdvrk2025,li2026kvlr}. Their usefulness depends on responding to the command and predicting its physical consequences.

We introduce \benchname{}, a benchmark for testing whether surgical video world models follow robot commands. To our knowledge, it is the first benchmark in this domain organized around matched, same-first-frame command interventions. Across five Open-H~\cite{openh2026} datasets, we hold the initial image fixed and edit the command: stop, hold one arm, move faster, reverse, or release the grasp early. Open models retain 50--98\% of their logged-command motion under a stop and show little tissue response to a missed grasp or early release. Fine-tuning on successes improves fidelity but leaves these failures largely intact (Fig.~\ref{fig:teaser}).

Standard video scores can conceal the problem: copying the first frame beats \cosmosh~\cite{openh2026,cosmoshsim2026} on \textsc{Nephfat}~\cite{pham2026nephfat} FDS@72 ($0.053$ versus $0.077$; supplement Tab.~\ref*{tab:suppl_fds}). \benchname{} separates tool motion from tissue deformation using per-arm and near-tool tracks, alongside clinical/AI judgments. Moving-pixel error and static/re-seed nulls check fidelity and measurement noise.

To learn these missing responses, we introduce \paper, a method for command-dependent surgical video generation. Keeping the \cosmosh backbone and loss fixed lets us test three targeted changes. First, commands are expressed relative to the instrument pose at the start of each video chunk, making a stationary command consistent across positions. Second, \emph{counterfactual action pairs} add commands missing from the logs: repeated frames teach a stop, faster replays teach speed, and reversed windows teach a return. Third, real failed grasps teach outcomes that successful demonstrations cannot supply.

Matched joint models reveal distinct roles for these ingredients. Failure data changes the rendered grasp outcome, stop pairs reduce motion on every dataset, and speed/reversal pairs improve the corresponding tool motions, chiefly on UCSD~\cite{chen2026ucsd}. The resulting models improve stopping across all five datasets and held-out folds, with stronger UCSD reach and return and higher command-following ratings from 39 blinded clinicians. On appearance-transferred LapGym~\cite{scheikl2023lapgym}, replay pairs improve policy ranking and reduce false successes across two training seeds. In SurRoL~\cite{xu2021surrol}, replay pairs improve tool paths yet falsely predict success for $18/24$ fast grasps (versus $1/24$ without pairs).

Our contributions are:
\begin{itemize}
\item \textbf{An intervention-based surgical benchmark.} \benchname{} combines 94 real-video edit episodes across five datasets with tool/tissue readers, exact simulator outcomes, and independent clinical judgments. Static/re-seed nulls support comparisons across six model families.
\item \textbf{\paper{} for improved command following.} Chunk-relative commands, replay pairs, and failure data deliver distinct gains in stopping, tool reach/return, and grasp/release response. Two-seed ablations establish their roles, and stopping transfers to held-out datasets.
\item \textbf{A test of when replay produces valid outcomes.} Exact simulator experiments connect the gains in command response to downstream policy evaluation and identify when changing an action invalidates a replayed outcome.
\end{itemize}

We will release \benchname{} for non-commercial research under source-dataset terms; contents and splits: supplement Sec.~\ref*{sec:suppl_benchmark_card}.

\section{Related Work}
\label{sec:related}

\noindent\textbf{Video world models for robot learning.} Action-conditioned video models predict how observations change under prospective robot commands. UniSim~\cite{yang2024unisim} and IRASim~\cite{zhu2025irasim} study interactive simulation and fine-grained manipulation, while Genie~\cite{bruce2024genie} learns a latent action interface from unlabeled video. More recent systems emphasize sustained interaction: Ctrl-World~\cite{guo2026ctrlworld} combines fine-grained action conditioning with memory, and WorldGym~\cite{quevedo2026worldgym} uses generated rollouts to evaluate policies. World-in-World~\cite{zhang2025worldinworld} places world models in a closed loop. These uses require more than realistic frames: the predicted future must change appropriately when the action changes.

\noindent\textbf{Surgical generation and action interfaces.} Surgical generators use several forms of control. Endora~\cite{li2024endora} models the appearance and temporal evolution of endoscopic video, SurgSora~\cite{chen2024surgsora} accepts user-specified motion cues, and the Surgical Vision World Model~\cite{koju2025surgwm} learns latent actions from unlabeled surgical video. Robot-conditioned models provide a more direct interface for simulation. \textsc{Cosmos-H-Surgical}~\cite{he2025surgworld} uses world modeling to support surgical policy learning; \textsc{Cosmos-Surg-dVRK}~\cite{cosmossurgdvrk2025} evaluates policies through kinematics-conditioned futures. \cosmosh~\cite{openh2026,cosmoshsim2026} extends kinematic conditioning across Open-H embodiments, and \dreams~\cite{cosmoshdreams2026} distills a procedure-specific teacher using Self Forcing~\cite{huang2025selfforcing}. \egswm~\cite{egswm2026} provides another open action-conditioned implementation.

Spatial representations can strengthen the connection between commands and images. SAW~\cite{rapuri2026saw} uses tool-tip trajectories, KVLR~\cite{li2026kvlr} lifts articulated kinematics into image-aligned control fields, and SurgCast~\cite{surgcast2026} forecasts instrument skeletons before video generation. Surgical WAM~\cite{bao2026surgwam} jointly predicts video and action chunks for control. Our experiments address a complementary question: which command responses can be learned by changing the training examples while retaining an existing action interface and backbone?

\noindent\textbf{Faithfulness, visual quality, and physical validity.} A control-centric benchmark shows that pixel and perceptual quality can be unreliable indicators of planning success~\cite{vp2_2023}. Physics-IQ~\cite{motamed2026physicsiq} tests physical behavior independently of visual realism, and MiraBench~\cite{yang2026mirabench} evaluates action-conditioned reliability, including the tendency to predict success for unsuccessful actions. In surgery, SurgWMBench~\cite{liu2026surgwmbench} evaluates trajectory prediction and rollout stability. SurgVista~\cite{surgvista2026} introduces SurgWorld-Bench with separate instrument- and tissue-trajectory metrics, alongside deformation regularization and drift-aware training. \benchname{} centers evaluation on edited future commands from a shared initial frame, with constructed motion targets and executed simulator outcomes. We separate image fidelity, instrument response, and tissue response because improvement in one need not establish improvement in the others.

\noindent\textbf{Counterfactual training and failure coverage.} Counterfactual augmentation constructs transitions missing from observed data, for example by exploiting locally independent dynamics~\cite{pitis2020coda} or trajectory reversal~\cite{jiang2025trdrl}. DreamTrue~\cite{li2026dreamtrue} edits robot trajectories and guides generated futures with a learned video reward model. Our replay pairs use recorded frames as targets for tool trajectories. Executed simulator outcomes test whether the implied object or tissue behavior remains valid.

Failure coverage is a separate concern. REFLECT~\cite{liu2023reflect} and AHA~\cite{duan2025aha} explain or reason about robot failures. For world models, \textsc{Cosmos-Surg-dVRK}~\cite{cosmossurgdvrk2025} finds that failure examples reduce bias in policy evaluation, and HF-WM~\cite{tu2026hfwm} learns failure dynamics through perturbed actions and reward-guided post-training. We compare matched models with and without real failed grasps and measure whether an edited command changes the rendered tissue outcome.

\noindent\textbf{Measuring surgical motion and geometry.} UBS~\cite{liu2026ubs} and STEP~\cite{fan2026step} support our moving-region masks and near-tool tissue tracks, respectively. A learned bridge to \vggt~\cite{wang2026vggtomega} supplies a secondary depth readout, and \medgrpo~\cite{medgrpo2026} supplies a video judge. These readouts complement direct measurements of the commanded motion.

\section{SAFE and SurgVerse}
\label{sec:method}

\begin{figure*}[t]
\centering
\includegraphics[width=\textwidth]{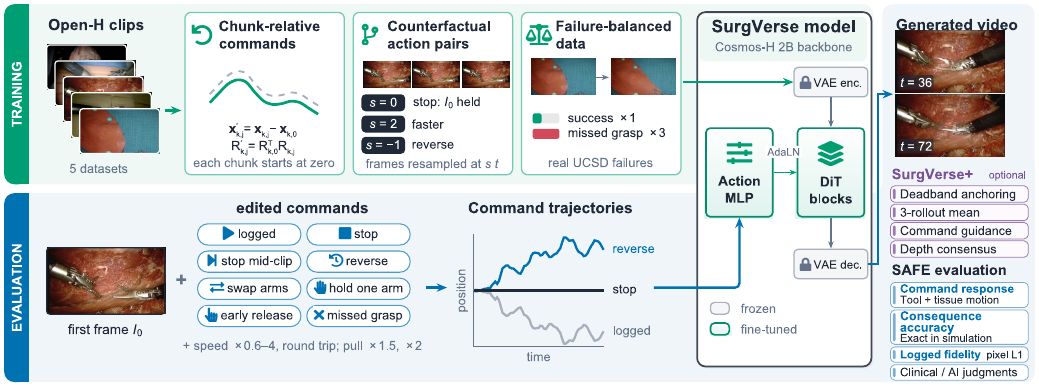}
\caption{\textbf{SAFE evaluation and SurgVerse training.} Fixed-first-frame edits test command response; executed simulator outcomes test consequence accuracy. \paper uses chunk-relative commands, replay pairs, and real failures on the unchanged backbone. Purple: optional decoding. Fidelity and clinical/AI judgments provide complementary evidence.}
\label{fig:pipeline}
\end{figure*}

\subsection{Setting}
\label{sec:method_setting}
\label{sec:method_data}

Given an endoscopic image $I_0$ and commands $\mathbf a_{1:T}$, a world model samples $p_\theta(I_{1:T}\mid I_0,\mathbf a_{1:T})$. \benchname{} distinguishes two evaluation levels. \emph{Command response} asks whether the instrument or scene moves as commanded, using targets built from real video. \emph{Consequence accuracy} asks whether the rendered outcome matches the true counterfactual, measurable where that outcome is known. Most tests assess command response; simulator execution supplies exact outcomes for consequence tests. Real failure recordings and clinical judgments provide additional evidence of plausible consequences. Logged fidelity separately measures agreement under the recorded command.

We start from \cosmosh~\cite{openh2026,cosmoshsim2026}, a 2B rectified-flow transformer~\cite{nvidia2025cosmospredict25} with a frozen Wan2.1 VAE~\cite{wan2025}. It generates a 73-frame, $288\times512$ clip in six 12-frame chunks. We fine-tune the transformer and action MLP. Five bench-top Open-H datasets use disjoint fine-tuning and test episodes (Tab.~\ref{tab:data}); backbone pretraining may overlap these data. At test time, models receive only the initial image and commands.

\begin{table}[t]
\centering
\footnotesize
\setlength{\tabcolsep}{3pt}
\caption{\textbf{Evaluation datasets.} Open-H subsets~\cite{openh2026}; test episodes are disjoint from training. UCSD includes real failed grasps.}
\label{tab:data}
\begin{tabular}{@{}llrr@{}}
\toprule
Dataset & Task & Train & Test \\
\midrule
\textsc{Nephfat}~\cite{pham2026nephfat} & fat dissection & 114 & 20 \\
\textsc{Turin}~\cite{pescio2025suturing} & suturing subtasks & 144 & 24 \\
\textsc{Obuda}~\cite{openh2026} & tissue excision & 143 & 12 \\
\textsc{MIRACLE}~\cite{openh2026} & needle regrasp & 11 & 8 \\
\textsc{UCSD}~\cite{chen2026ucsd} & tissue retraction & 850$^*$ & 120 \\
\bottomrule
\end{tabular}\\[2pt]
{\footnotesize $^*$Sampled entries after failure oversampling; episodes repeat. UCSD command edits use 30 test episodes.}
\end{table}

\subsection{SurgVerse Method Design}
\label{sec:method_training}

\paper{} teaches command-dependent motion and failure responses through three complementary ingredients. Chunk-relative commands provide a consistent action representation; replay pairs add missing tool motions; real failures supply grasp/release outcomes. A fixed backbone and loss allow matched ablations of these changes.

\noindent\textbf{Chunk-relative commands.} Robot logs differ in coordinate frames and action conventions. We first convert each dataset to the \cosmosh{} interface. For each arm, position $\mathbf x$ and orientation $R$ in chunk $k$ are then expressed relative to the chunk's first pose:
\begin{equation}
\mathbf x'_{k,j}=\mathbf x_{k,j}-\mathbf x_{k,0},
\qquad R'_{k,j}=R_{k,0}^{\top}R_{k,j}.
\label{eq:se3_canon}
\end{equation}
Rotations use a 6-D representation~\cite{zhou2019rotation}. Jaw angles are retained, and actions are normalized with the dataset statistics. A hold thus means zero translation, identity rotation, and a fixed jaw. This also removes the stored rest offset on \textsc{Nephfat} (median $0.90$\,mm).

\noindent\textbf{Counterfactual action pairs.} A counterfactual action pair (CAP) combines an edited command with a target built from a logged clip. We resample the frames and robot poses at replay rate $s$, then recompute the commands:
\begin{itemize}
\item \emph{Stop} ($s=0$): repeat the first frame and hold the robot pose.
\item \emph{Speed} ($s=2$): replay the clip and pose sequence twice as fast.
\item \emph{Reversal} ($s=-1$): reverse the clip and poses, starting from the reversed window's first frame.
\end{itemize}
Reversal windows exclude jaw events. A logged training window is replaced by each type with probability $p_0=0.15$, $p_2=0.10$, and $p_{-1}=0.10$, respectively. Training uses the same rectified-flow loss for logged and replayed targets:
\begin{equation}
\mathcal L=\mathbb E_{(I_0,\boldsymbol\xi,\mathbf z_0)\sim\mathcal D_{\rm mix},\,\tau,\boldsymbol\epsilon}
\left\|\mathbf v_\theta(\mathbf z_\tau,\tau,I_0,\boldsymbol\xi)
-(\boldsymbol\epsilon-\mathbf z_0)\right\|_2^2,
\label{eq:anec}
\end{equation}
where $\mathbf z_\tau=(1-\tau)\mathbf z_0+\tau\boldsymbol\epsilon$ and $\mathcal D_{\rm mix}$ is the resulting mixture. The same objective trains both logged and replayed examples.

Replay targets specify tool motion. A held frame ignores tissue relaxation, and a $2\times$ replay ignores changed contact conditions. We test when replayed outcomes remain valid using executed simulator interventions (Sec.~\ref{sec:exp_physical}).

\noindent\textbf{Real failures.} UCSD supplies 167 failed-grasp clips. We sample each three times relative to a successful clip and use shared action normalization, preventing normalization alone from revealing success or failure.

\noindent\textbf{Matched training stages.} The fine-tuned baseline (FT) uses successful demonstrations and stored commands; adding real failures gives the failure-data control (FT + failure data). Adding chunk-relative commands and stop pairs gives \svs; adding speed and reversal pairs gives \paper{}. All four stages use five datasets, 10k steps, batch size 8, and training seeds 0 and 1, with matched data order and GPU type within each seed.

The $+$ suffix denotes optional decoding. Factorial controls separate chunk-relative commands from stop pairs, and we test speed and reversal separately. Speed/reversal models omit the optional geometry input, which gives no measurable benefit (supplement Sec.~\ref*{sec:suppl_geoinput}).

\subsection{\benchname{} evaluation}
\label{sec:bench}

\benchname{} tests edited commands from the same real first frame across five datasets (94 edit episodes). It separates replay references, executed simulator outcomes, and clinical/AI judgments; the benchmark card specifies splits, readers, nulls, and release contents (supplement Sec.~\ref*{sec:suppl_benchmark_card}).

\noindent\textbf{Command edits and baselines.} We hold $I_0$ fixed and test a stop, a stop after three chunks, a single-arm hold, speed scaling, and a reversal. UCSD adds early release, missed grasp, and stronger pull commands. Edits are specified in physical units and converted to each model's native interface. Interfaces: supplement Sec.~\ref*{sec:suppl_v2}; complete command set: supplement Tab.~\ref*{tab:safe_commands}.

We compare the training sequence with \cosmosh, \dreams~\cite{cosmoshdreams2026}, \egswm~\cite{egswm2026}, a \textsc{KVLR}-style action-field adapter on our backbone (\textsc{KVLR-AF}~\cite{li2026kvlr}), and a LoRA adapter~\cite{hu2022lora}. These are evaluated on the same test inputs wherever their interfaces permit.

\noindent\textbf{Measurement domains.} Image-level measurements assess fidelity and scene motion. Moving-pixel L1 measures logged fidelity from per-episode moving masks (UBS dynamic splatting~\cite{liu2026ubs} on \textsc{Nephfat} and \textsc{Obuda}; stereo depth change or instrument masks on \textsc{Turin} and \textsc{MIRACLE}; colour change against $I_0$ on UCSD, whose camera and bench are static). The \emph{stop ratio} compares motion under a stop with motion under the same model's logged command:
\begin{equation}
r_{\rm stop}=
\frac{\sum_t\|\hat I_t^{\rm stop}-I_0\|_1}
{\sum_t\|\hat I_t^{\rm log}-I_0\|_1}.
\label{eq:stop_ratio}
\end{equation}
A ratio near one means that a stop leaves nearly as much motion as the logged command.

At the instrument level, a per-arm detector tracks the tip. We measure stop drift, held-arm travel relative to logged travel, reach along a faster real trajectory, and return along a reversed path. Reach and return are fitted displacement fractions: one denotes full traversal, and zero denotes no motion. Arms with less than 20\,px real travel are excluded. At the tissue level, STEP~\cite{fan2026step} tracks points within 20\,mm of the jaw tip. It measures residual motion under a stop and tissue displacement after failure edits. Blinded AI judges separately rate command following and tissue plausibility from 12-frame contact sheets (Sec.~\ref{sec:exp_ai}).

On real UCSD video, the reader agrees with mask-defined tips within 3.4\,px on average; agreement is weaker on \textsc{Nephfat} and \textsc{Obuda}. Agreement and sensitivity: supplement Tab.~\ref*{tab:suppl_tip_validity} and Sec.~\ref*{sec:suppl_reader_validity}.

\noindent\textbf{Uncertainty and controls.} For the real-video training ladder, two-seed contrasts use complete cases and paired episode-level $t$ intervals; missed-grasp AUROC uses 10,000 paired scene-bootstrap draws. We report training-seed variation separately (Tab.~\ref{tab:seed_uncertainty}; counts and formulas: supplement Sec.~\ref*{sec:suppl_stats}). Joint stop/fidelity tests and noise floors were fixed before training: changes must exceed two paired SE and the floors ($0.055$ for stop; $0.004$ for L1). Later seed replications reuse fixed readers; the second failure-data control was specified before retraining. Tool-tip stop/hold/return readers were developed after rollout generation, reach was fixed after training but before measurement, and clinical analyses followed collection. These exploratory analyses are distinguished from prespecified tests in the full timeline (supplement Sec.~\ref*{sec:suppl_protocol}).

\phantomsection
\noindent\textbf{Optional decoding.} \label{sec:method_plus}
\paper{}+ uses anchoring, three-rollout averaging, depth consensus, or command guidance; controls also improve. Main comparisons use individual rollouts (matched decoding: supplement Sec.~\ref*{sec:suppl_v2}).

\section{Experiments}
\label{sec:experiments}

We first test stopping across five datasets, then examine tool motion and tissue responses, chiefly on UCSD. Tables~\ref{tab:action} and~\ref{tab:ucsd} use training seed 0; Tab.~\ref{tab:ablation} reports two-seed means. Stop/fidelity average three sampler seeds (\paper: two; \dreams/\egswm: one). UCSD fidelity counts vary by model (supplement Tab.~\ref*{tab:suppl_fidelity}).

\begin{table}[!tp]
\centering
\footnotesize
\setlength{\tabcolsep}{2.4pt}
\caption{\textbf{Stop response and logged fidelity.} Stop: each model's zero-command/logged motion ($\downarrow$; 1 = ignored). Fidelity: unweighted mean moving-pixel L1 over available datasets ($\downarrow$). Per-dataset L1 and UCSD counts: supplement Tab.~\ref*{tab:suppl_fidelity}; two-seed ladder: Tab.~\ref{tab:ablation}.}
\label{tab:action}
\fittable{%
\begin{tabular}{@{}l ccccc c@{}}
\toprule
& \multicolumn{5}{c}{\emph{Stop ratio} $\downarrow$} & \emph{Fidelity} $\downarrow$ \\
\cmidrule(lr){2-6}\cmidrule(l){7-7}
& \textsc{Neph.} & \textsc{Turin} & \textsc{Obuda} & \textsc{MIRA.} & \textsc{UCSD} & mean L1 \\
& (20) & (24) & (12) & (8) & (30) & ($\leq$5 sets) \\
\midrule
Copy frame 0 (static) & -- & -- & -- & -- & -- & 0.326 \\
\dreams & 0.721 & 0.870 & 0.636 & 0.717 & 0.974 & 0.355 \\
\egswm & 0.886 & 0.976 & 0.876 & 0.849 & 0.931 & 0.328 \\
\textsc{KVLR-AF}~\cite{li2026kvlr} & 1.002 & -- & 0.867 & -- & -- & 0.234$^{a}$ \\
\textsc{LoRA-Adapter} (37M) & 0.956 & -- & 0.575 & -- & 0.701 & 0.243$^{b}$ \\
\cosmosh & 0.504 & 0.560 & 0.506 & 0.516 & 0.950 & 0.296 \\
Fine-tuned baseline & 0.961 & 0.443 & 0.528 & 0.410 & 0.750 & 0.214 \\
\paper & \textbf{0.336} & \textbf{0.256} & \textbf{0.390} & \textbf{0.285} & \textbf{0.648} & \textbf{0.213}$^{\ddagger}$ \\
\bottomrule
\end{tabular}}
\par\vspace{2pt}
{\footnotesize\raggedright $^{a}$\textsc{Nephfat}, \textsc{Obuda} only (baseline $0.222$; \paper{} $0.217$). $^{b}$\textsc{Nephfat}, \textsc{Obuda}, UCSD (baseline $0.238$; \paper{} $0.233$). $^{\ddagger}$\paper{} minus baseline: \textsc{Nephfat} $-0.011\pm0.005$; UCSD $-0.007\pm0.003$; \textsc{Turin}/\textsc{Obuda} level; \textsc{MIRACLE} $+0.013\pm0.006$.\par}
\vspace{-0.8em}
\end{table}

\subsection{Stopping and logged fidelity}
\label{sec:exp_action}

\begin{figure}[t]
\centering
\includegraphics[width=\columnwidth]{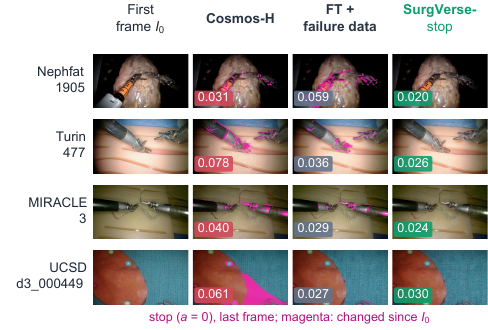}
\caption{\textbf{Stopping across four datasets.} Final frames under a stop (seed 42); magenta: change from $I_0$. \svs stays closest to $I_0$ in three examples; the UCSD control moves slightly less. Examples were selected by maximum real-clip motion, before inspecting model outputs.}
\label{fig:stop}
\end{figure}

Open surgical models retain much of their motion under a stop: 50--98\% for the three open video models, and 57--100\% for the action-field and LoRA adapters (Tab.~\ref{tab:action}). Fine-tuning on successful demonstrations does not resolve this: the baseline retains 41--96\%. Failure data alone retains $0.392$--$1.013$ of logged motion (supplement Tab.~\ref*{tab:suppl_training_ladder}).

The stop-pair stage \svs reaches $0.278$--$0.668$ (Fig.~\ref{fig:stop}; supplement Tab.~\ref*{tab:suppl_training_ladder}), passing the registered test on all five datasets. \paper{} preserves the gain across two training seeds (Tab.~\ref{tab:ablation}); the UCSD stop still retains roughly two-thirds of logged motion. When a stop follows three chunks of motion, it retains $0.25$--$0.42$ of the post-stop logged motion, versus $0.42$--$0.86$ for the baseline ($85/86$ episodes). The late stop therefore slows the rollout substantially but leaves residual motion.

Across two training seeds, the paired stop-ratio differences have CIs below zero on all five datasets. Under every seed pairing, \paper stops better in every episode of four datasets; UCSD improves in $23/30$ episodes after seed averaging. Tool-tip drift falls by $4.2\,[2.6,5.9]$\,px ($72/89$; 89 complete cases versus 88 in Tab.~\ref{tab:ablation}), and near-tool 3-D stop motion by $0.36\,[0.29,0.42]$ ($93/94$). Absolute-motion controls retain the gain (supplement Sec.~\ref*{sec:suppl_absolute_stop}). \paper also improves all $94/94$ stop tests against a retrained failure-data control (supplement Tab.~\ref*{tab:control_seed_stop}); full two-seed contrasts: supplement Tab.~\ref*{tab:suppl_two_seed_headlines}.

\begin{table}[t]
\centering\footnotesize\setlength{\tabcolsep}{2pt}
\caption{\textbf{Episode and training-seed uncertainty.} \paper minus the fine-tuned baseline. Episode: two-seed mean [95\% CI]. Pairs: range over all four seed pairings. $\Delta$seed: seed 1 minus seed 0, \paper/baseline. CI and pairing range quantify different uncertainty sources.}
\label{tab:seed_uncertainty}
\fittable{%
\begin{tabular}{@{}lccc@{}}
\toprule
Reading & Episode & Pairs & $\Delta$seed SV/FT \\
\midrule
Stop, Neph. & $-.63\,[-.72,-.54]$ & $-.65$ to $-.61$ & $+.02/+.02$ \\
Stop, UCSD & $-.06\,[-.08,-.04]$ & $-.10$ to $-.015$ & $+.06/-.03$ \\
3-D: zero/zero$^{a}$ & $-.36\,[-.42,-.29]$ & -- & $-.002/-.02$ \\
3-D: zero/natural$^{a}$ & -- & $-.26$ to $-.24$ & -- \\
Reach $4\times$ & $+.14\,[+.08,+.20]$ & $+.07$ to $+.21$ & $-.03/+.10$ \\
Return, real turn & $+.20\,[+.15,+.25]$ & $+.16$ to $+.22$ & $-.02/+.02$ \\
\bottomrule
\end{tabular}}
\par\vspace{2pt}
{\footnotesize\raggedright Reach/return use UCSD. $^{a}$3-D: five datasets; commands are \paper/baseline. Zero: $a=0$; natural: stationary command in the stored convention.\par}
\vspace{-0.6em}
\end{table}

\noindent\textbf{Contribution of the stop targets.} The factorial separates re-referencing from stop pairs. Failure data increases tip drift and tissue motion; stop pairs reduce both (Tab.~\ref{tab:ablation}). Re-referencing mainly removes \textsc{Nephfat}'s rest offset. Quiet real chunks labelled as zero commands give no comparable gain, indicating that frozen targets teach a scene-hold prior (supplement Sec.~\ref*{sec:suppl_ablation}).

Natural-hold commands and matched decoding retain the stop gain (supplement Secs.~\ref*{sec:suppl_v2},~\ref*{sec:suppl_ablation}). The UCSD difference does not exceed the $0.055$ floor in every seed pairing (Tab.~\ref{tab:seed_uncertainty}).

\noindent\textbf{Logged fidelity.} In seed 0 (Tab.~\ref{tab:action}), \paper lowers moving-pixel L1 versus the baseline on \textsc{Nephfat} ($-0.011\pm0.005$) and UCSD ($-0.007\pm0.003$), is similar on \textsc{Turin} and \textsc{Obuda}, and increases it on \textsc{MIRACLE} ($+0.013\pm0.006$; eight test episodes). The two-seed, four-dataset common-set contrast is $+0.002\,[-0.001,+0.006]$ (64 episodes; Tab.~\ref{tab:ablation}). Fidelity varies by dataset, and the pooled interval is too wide to establish equivalence; step contrasts are in supplement Tab.~\ref*{tab:suppl_ablation_steps}.

\begin{table*}[t]
\centering\footnotesize\setlength{\tabcolsep}{2.2pt}
\caption{\textbf{Training ladder: two seeds per rung.} Means use episodes valid in all eight runs; headline contrasts require four. Stop/3-D: whole-frame/near-tool ratios; hold: held/logged travel; reach/return: UCSD path fractions. L1 uses four bimanual sets (64 episodes), excluding UCSD, unlike Tab.~\ref{tab:action}. Counts and step contrasts: supplement Sec.~\ref*{sec:suppl_stats} and Tab.~\ref*{tab:suppl_ablation_steps}.}
\label{tab:ablation}
\fittable{%
\begin{tabular}{@{}l cccc c cc c c@{}}
\toprule
Rung & Stop & Drift & Hold & Reach $3\times/4\times$ & Return & Release & AUROC & 3-D & L1 (4 sets) \\
& $\downarrow$ & px $\downarrow$ & $\downarrow$ & $\uparrow$ & $\uparrow$ & mm $\downarrow$ & $\uparrow$ & $\downarrow$ & $\downarrow$ \\
\midrule
Fine-tuned baseline & 0.659 & 9.05 & 0.342 & 0.69 / 0.68 & 0.743 & $-0.39$ & 0.75 & 0.654 & \textbf{0.203} \\
\quad + failure data & 0.657 & 10.66 & 0.366 & 0.66 / 0.70 & 0.816 & $\mathbf{-3.61}$ & \textbf{0.88} & 0.687 & 0.205 \\
\quad + stop pairs & 0.436 & \textbf{4.69} & 0.313 & 0.68 / 0.72 & 0.860 & $-3.57$ & 0.86 & \textbf{0.296} & \textbf{0.203} \\
\quad + speed, reversal (\paper) & \textbf{0.435} & 5.03 & \textbf{0.274} & \textbf{0.76} / \textbf{0.82} & \textbf{0.939} & $-3.05$ & \textbf{0.88} & 0.297 & 0.205 \\
\bottomrule
\end{tabular}}
\vspace{-0.6em}
\end{table*}

\subsection{Tool motion under edited commands}
\label{sec:exp_multi}

Whole-frame motion mixes tool motion with tissue deformation. We therefore read each command at the instrument tip (Tab.~\ref{tab:ablation}). Two additional models add only speed pairs or only reversal pairs to \svs, allowing a direct test of command specificity.

\noindent\textbf{Hold one arm.} No rung trains on single-arm holds. The two-seed paired contrast is $-0.07\,[-0.10,-0.03]$ across four bimanual datasets ($43/61$ episodes), with roughly 30\% of logged travel remaining. The gain persists at travel cutoffs of 10--40\,px (supplement Sec.~\ref*{sec:suppl_reader_validity}).

\noindent\textbf{Move faster and return.} Training uses $2\times$ pairs; UCSD tests $3\times$ and $4\times$. Across two training seeds, $4\times$ reach improves by $0.14\,[0.08,0.20]$, real-turn return from $I_{36}$ by $0.20\,[0.15,0.25]$, and generated-turn return by $0.14\,[0.05,0.23]$. Whole-path errors also fall (supplement Tab.~\ref*{tab:suppl_path_agreement}). The gains are concentrated on UCSD; the registered three-dataset path-error criterion was not met.

\begin{table*}[t]
\centering
\footnotesize
\setlength{\tabcolsep}{4pt}
\caption{\textbf{Failure responses and action selection on UCSD.} Shared-first-frame tests: release ($N=15$), missed grasp ($N=30$), and $1.5\times$ over-pull ($N=15$). Log-ratios compare tissue lift with logged rollouts. \medgrpo scores failure contrast and safe ordering; the planner selects commands. Definitions and protocols: supplement Sec.~\ref*{sec:exp_policy}.}
\label{tab:ucsd}
\fittable{%
\begin{tabular}{@{}l ccc c cccc@{}}
\toprule
& Dreams & EG-SWM & CH && Baseline & + fail. & \svs & \paper \\
\midrule
Release decoupl.\ (mm) $\downarrow$ & $-0.01$ & $-0.01$ & $-0.32$ && $-0.36$ & $\mathbf{-4.96}$ & $-4.46$ & $-3.86$ \\
Missed-grasp $\log$-ratio $\downarrow$ & $-0.02$ & $+0.01$ & $-0.18$ && $-0.98$ & $-1.61$ & $-1.47$ & $\mathbf{-2.06}$ \\
Missed-grasp AUROC $\uparrow$ & 0.54 & 0.49 & 0.54 && 0.72 & 0.89 & 0.88 & \textbf{0.93} \\
Over-pull $\log$-ratio $\uparrow$ & 0.00 & $-0.14$ & 0.37 && 0.48 & 0.48 & \textbf{0.50} & 0.48 \\
\medgrpo $\Delta s_{\text{fail}}$ $\uparrow$ & $-0.41$ & $-0.15$ & $-0.02$ && $+0.01$ & $\mathbf{+4.65}$ & $+2.62$ & $+2.87$ \\
\medgrpo Safe$>$Fail ($\%$) $\uparrow$ & 20.0 & 13.3 & 46.7 && 53.3 & \textbf{80.0} & 66.7 & 73.3 \\
2B Planner Safe ($\%$) $\uparrow$ & 3.3 & 0.0 & 23.3 && 66.7 & 80.0 & 70.0 & \textbf{83.3} \\
\bottomrule
\end{tabular}}

\par\vspace{2pt}
{\footnotesize \paper $-$ baseline: release decoupling $-3.51\pm0.62$\,mm ($15/15$ scenes), missed-grasp log-ratio $-1.09\pm0.20$ ($24/30$). Planner differences of a few episodes are within the rule's noise ($\pm2/30$; supplement Sec.~\ref*{sec:exp_policy}); multi-rollout decoding lifts every fine-tuned model to about $93\%$. \cosmosh over-pull: its logged rollouts vary strongly across sampler seeds (null log-ratio $-0.42\pm0.19$), so this value is less certain. Per-dataset study: supplement Tab.~\ref*{tab:suppl_v1}.}
\vspace{-0.6em}
\end{table*}

\begin{table}[t]
\centering
\footnotesize
\setlength{\tabcolsep}{2.1pt}
\caption{\textbf{Transfer to a held-out dataset.} Train on the other four datasets. Drm/EGS/CH: \dreams/\egswm/\cosmosh; Ctrl: matched source-only control; SV: \svs; SV+: deadband anchoring. MAE uses three sampler seeds; paired differences have episode-bootstrap 95\% CIs.}
\label{tab:lodo}
\begin{tabular*}{\columnwidth}{@{\extracolsep{\fill}}l cccccc@{}}
\toprule
\multicolumn{7}{@{}l}{\emph{(a) Zero-shot stop ratio} $\downarrow$} \\
Held-out ($N$) & Drm & EGS & CH & Ctrl & SV & SV+ \\
\midrule
\textsc{UCSD} (24)    & .927 & .896 & .927 & .711 & .502 & \textbf{.274} \\
\textsc{Turin} (24)   & .870 & .970 & .491 & .683 & .403 & \textbf{.211} \\
\textsc{MIRACLE} (8)  & .422 & .594 & .396 & .438 & .397 & \textbf{.207} \\
\textsc{Nephfat} (20) & .763 & .931 & .557 & 1.029 & .527 & \textbf{.290} \\
\textsc{Obuda} (12)   & .576 & .808 & .451 & .648 & .291 & \textbf{.153} \\
\midrule
5-fold mean & .712 & .840 & .564 & .702 & .424 & \textbf{.227} \\
\bottomrule
\end{tabular*}
\par\vspace{5pt}
\begin{tabular*}{\columnwidth}{@{\extracolsep{\fill}}l rrc@{}}
\toprule
\multicolumn{4}{@{}l}{\emph{(b) Moving-region MAE} ($\times10^{-3}$; $\downarrow$)} \\
Held-out & Ctrl & SV & \shortstack{SV $-$ Ctrl\\{[95\% CI]}} \\
\midrule
\textsc{UCSD} & 74.0 & \textbf{70.8} & $-3.21\,[-5.5,-1.2]$ \\
\textsc{Turin} & 132.3 & \textbf{131.5} & $-0.86\,[-3.7,+1.2]$ \\
\textsc{MIRACLE} & 132.2 & \textbf{126.9} & $-5.31\,[-13.4,+1.5]$ \\
\textsc{Nephfat} & 108.5 & \textbf{105.7} & $-2.76\,[-6.7,+0.8]$ \\
\textsc{Obuda} & 151.0 & \textbf{149.2} & $-1.78\,[-3.0,-0.7]$ \\
\midrule
5-fold mean & 119.6 & \textbf{116.8} & $-2.78\,[-4.7,-1.1]$ \\
\bottomrule
\end{tabular*}

\vspace{-0.6em}
\end{table}

\noindent\textbf{The gains depend on the pair type.} Cross-tests favor speed pairs for reach and reversal pairs for return; their combination retains both (supplement Tab.~\ref*{tab:suppl_specificity}).

\subsection{Tissue responses and outcome tests}
\label{sec:exp_ucsd}

UCSD provides real failed grasps and a controlled tissue-retraction setting (Tab.~\ref{tab:ucsd}). For each initial image, we compare the logged command with an open-jaw missed grasp, early release, or stronger pull.

\noindent\textbf{Real failures change the rendered outcome.} The open models barely distinguish a missed grasp from success (AUROC $0.49$--$0.54$) and render little release decoupling ($-0.01$ to $-0.32$\,mm; seed 0, Tab.~\ref{tab:ucsd}). Across two training seeds, adding the 167 failure clips improves release decoupling by $3.22\,[1.89,4.55]$\,mm ($15/15$ scenes) and raises AUROC from $0.75$ to $0.88$ (Tab.~\ref{tab:ablation}). The full method gains $0.132\,[0.071,0.175]$ AUROC and $2.66\,[0.92,4.40]$\,mm release decoupling over the baseline. Failure data supplies most of this release response.

Decoupling means that tissue stops following the tool after jaw opening; no tested model reproduces real recoil. Failure-trained per-dataset LoRAs also render commanded retraction on $48$--$55\%$ of 30 real failure scenes across three readers, versus $2$--$15\%$ with success-only training (two sampler seeds; supplement Sec.~\ref*{sec:suppl_failure_to_success}). Judge scores provide a separate assessment below.

\noindent\textbf{Comparison with real failed grasps.} Real UCSD missed grasps lift a tracked tissue ring only $6\%$ as far as successful grasps. Exponentiating the mean log-ratios in Tab.~\ref{tab:ucsd} gives geometric-mean lift ratios of $13\%$ for \paper, $20\%$ for the failure-data control, and $23\%$ for \svs, versus $38\%$ for the fine-tuned baseline and $84\%$ for \cosmosh. The generated tests share an initial image; the real reference uses separate recordings (supplement Sec.~\ref*{sec:suppl_realism}).

\noindent\textbf{Action selection.} An offline planner selects logged retraction in $25/30$ episodes for \paper versus $20/30$ for the baseline; fine-tuned variant differences remain within noise. The tissue reader detects early release in $15/15$ episodes with failure data and $0/15$ without it. Action selection and failure rendering remain distinct.

\begin{figure}[t]
\centering
\includegraphics[width=\columnwidth]{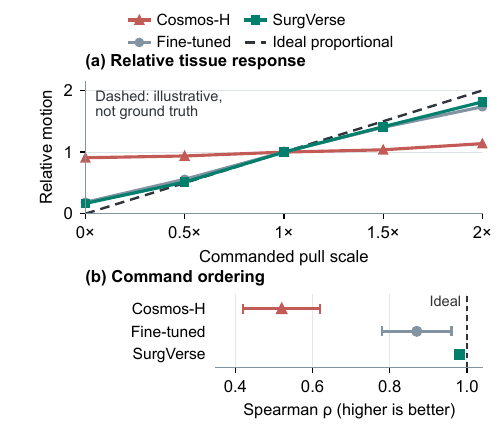}
\caption{\textbf{Tissue response to pull strength on UCSD.} (a) Mean 3-D motion normalized by each model's $1\times$ response; dashed: ideal proportional scaling, not measured ground truth. (b) Scene-wise Spearman $\rho$ (mean $\pm$ SE). Fine-tuned models differ within noise. Valid scenes: 30 \cosmosh, 26 baseline, 29 \paper.}
\label{fig:graded_pull}
\end{figure}

\noindent\textbf{Tissue responds to pull strength.} Tissue motion increases in the commanded order in $25/29$ \paper scenes, versus $8/30$ for \cosmosh (Fig.~\ref{fig:graded_pull}); mean scene-wise correlation rises from $0.52$ to $0.98$. At the logged pull, fine-tuned models approximate real tissue motion; \cosmosh produces roughly twice as much. The baseline also responds well ($\rho=0.87$): this ordering comes mainly from UCSD fine-tuning (supplement Sec.~\ref*{sec:suppl_dose}).

\phantomsection
\noindent\textbf{Exact outcomes in simulation.} \label{sec:exp_physical}
In SurRoL NeedlePick~\cite{xu2021surrol}, replay pairs reduce $2\times$ tool-path error from $19.0$ to $13.6$\,px, yet predict success in $18/24$ fast grasps that all fail in execution ($1/24$ without pairs). Native-render LapGym~\cite{scheikl2023lapgym} yields a $30.8\,[27.8,33.8]$\,px tool-error reduction. Pairs also restore the correct tissue outcome in all $24/24$ reversal scenes and all $24/24$ successful $2\times$ lifts, versus $0/24$ for the failure-data model in both tests (supplement Sec.~\ref*{sec:suppl_exact_simulation}).

\phantomsection
\noindent\textbf{Policy evaluation with transferred appearance.} \label{sec:exp_sim_policy}
We use Cosmos~3~\cite{nvidia2026interactiveworldsimulation} to transfer LapGym's appearance so the simulated data looks more surgical-realistic. In this simulator-trained comparison, \paper{} adds replay pairs to FT + failure data. Across two training seeds, reversal outcome agreement rises by $.88\,[.75,.98]$ and zero-command tip error falls by $59.15\,[52.54,66.43]$\,px (supplement Tab.~\ref*{tab:suppl_sim_transfer_commands}). Policy ranking rises from $.727$ to $.931$, false success falls from $15.0\%$ to $1.7\%$, and policy-rate MAE falls from $.243$ to $.165$ (Tab.~\ref{tab:sim_policy}). \paper{} has the best point estimates among the four learned estimators on all four metrics. Policy-rate MAE remains $.165$, so the low false-success rate does not imply accurate rates for every policy. SAM~2.1~\cite{ravi2025sam2} matches reader tissue labels on $48/48$ generated clips from one training run and four scenes (supplement Sec.~\ref*{sec:suppl_sim_transfer}).

\noindent\textbf{Competing effects of replay.} Replay strengthens action dependence but also transfers the demonstrated outcome to an edited command. LapGym's executed $2\times$ lifts succeed, making replay valid for this intervention; training covers grasp and release failures. In SurRoL, faster grasping turns success into failure, so replay supplies a wrong target. Replay validity and failure coverage help explain the contrast; the tasks and evaluation distributions also differ.

\begin{table}[t]
\centering\footnotesize\setlength{\tabcolsep}{3pt}
\caption{\textbf{LapGym policy evaluation.} Eleven policies, 24 scenes; two training seeds for world models. FT: demonstrations only. False success covers five always-failing policies. All 95\% CIs and additional baselines: supplement Tab.~\ref*{tab:suppl_sim_policy_evaluation}; command tests and renderings: Tab.~\ref*{tab:suppl_sim_transfer_commands} and Fig.~\ref*{fig:suppl_sim_transfer}.}
\label{tab:sim_policy}
\begin{tabular*}{\columnwidth}{@{}l@{\extracolsep{\fill}}rrrr@{}}
\toprule
Estimator & $\rho\uparrow$ & AUROC $\uparrow$ & False success $\downarrow$ & MAE $\downarrow$ \\
\midrule
Frame/actions MLP & .768 & .806 & .200 & .240 \\
FT (demonstrations) & .324 & .546 & .800 & .493 \\
FT + failure data & .727 & .780 & .150 & .243 \\
\paper & \textbf{.931} & \textbf{.818} & \textbf{.017} & \textbf{.165} \\
\bottomrule
\end{tabular*}
\par\vspace{2pt}
{\footnotesize\raggedright \paper{}: $\rho=.931\,[.847,.969]$; false success $.017\,[.004,.033]$. These 95\% scene-bootstrap CIs exclude training-seed variance.\par}
\vspace{-0.6em}
\end{table}

\subsection{Transfer to held-out datasets}
\label{sec:exp_lodo}

Across five held-out-dataset folds, \svs lowers mean stop ratio from $.702$ to $.424$ ($81/88$ episodes; Tab.~\ref{tab:lodo}). Four fold intervals exclude zero; \textsc{MIRACLE} remains uncertain ($-.041\,[-.080,+.001]$). Near-tool tissue motion decreases in $90/94$ episodes; stop and tissue readers use different eligible sets (UCSD: 24 and 30 episodes, respectively). Speed/reversal transfer is untested (additional transfer checks: supplement Sec.~\ref*{sec:suppl_lodo_extra}).

Across folds, moving-region MAE is $116.8\times10^{-3}$ for \svs versus $119.6\times10^{-3}$ for the control, a paired reduction of $2.78\times10^{-3}$ (95\% CI $[1.1,4.7]\times10^{-3}$). \cosmosh has the lowest mean ($111.5\times10^{-3}$); \svs is lower on \textsc{Obuda}. Folds are weighted equally; absolute-value intervals are in supplement Tab.~\ref*{tab:suppl_lodo_fidelity}.

\subsection{Blinded AI-judge review}
\label{sec:exp_ai}

Five AI judges from three families (GPT 6.1 Terra/Sol, Gemini 4 Carbon and Claude Opus/Sonnet 5.5) assessed 78 \paper--baseline pairs and 24 UCSD pairs against \cosmosh, blinded to model identity. Both A/B orders were averaged, with half credit for ties. Mean preference is $0.68\,[0.63,0.73]$ over the baseline and $0.96\,[0.91,1.00]$ over \cosmosh (95\% CIs). All five give positive mean command-following and plausibility gains (per-judge results: supplement Tab.~\ref*{tab:ai_judges}).

\subsection{Clinical user study}
\label{sec:exp_clinical}
Thirty-nine participants (33 surgeons, six other clinicians), blinded to model identity and study hypotheses, rated the same 102 model-comparison pairs (78 FT, 24 \cosmosh; 64 source episodes) and 32 single clips. Median experience was 11 years (IQR 6--15). Model positions and trial order were randomized. Eligibility required passing both planted checks; all 39 passed.

\paper received a 92.4\% score-derived, tie-adjusted preference (95\% CI $[91.1,93.6]$). Command-following gains were $1.57\,[1.51,1.64]$ points over FT and $2.68\,[2.56,2.80]$ over \cosmosh (1--5 scale); tissue-plausibility gains were $1.58\,[1.51,1.64]$ and $2.65\,[2.54,2.76]$, respectively. Preference derives from command scores, with half credit for ties. Score-derived, tie-adjusted preference favors \paper{} in every tested command category: $88.6$--$92.1\%$ against FT across six categories and $98.5$--$100\%$ against \cosmosh{} across four (Tab.~\ref{tab:clinical_command_main}). These judgments support improvements across both tool-motion commands and grasp/release interventions..

The surgeon-only analysis gives similar command-following gains: $1.56\,[1.49,1.63]$ over FT and $2.64\,[2.52,2.78]$ over \cosmosh. The 3,978 paired judgments are repeated ratings of shared clips. The descriptive intervals therefore resample both participants and source episodes~\cite{owen2012bootstrap}, accounting for both sources of dependence. Across eight sampled \paper clips, 93.3\% of ratings classified them as real (95\% CI $[89.7,96.2]$). Realism was assessed on unmatched clip sets, so we report these rates separately. Full scores, allocation, and agreement: supplement Sec.~\ref*{sec:suppl_clinical}.

\begin{table}[t]
\centering\footnotesize\setlength{\tabcolsep}{3pt}
\caption{\textbf{Clinical preference by command (\%).} Score-derived, tie-adjusted preference [95\% CI]; $n$: FT/\cosmosh pairs, each rated by all 39 participants. Dashes: untested.}
\label{tab:clinical_command_main}
\begin{tabular*}{\columnwidth}{@{}l@{\extracolsep{\fill}}cc@{}}
\toprule
Command ($n$) & vs. FT & vs. \cosmosh \\
\midrule
Stop (15/6) & 90.4 [86.8, 93.5] & 98.7 [96.6, 100] \\
Hold (12/--) & 88.6 [85.0, 91.9] & -- \\
Faster $3\times$ (12/--) & 92.1 [88.5, 95.1] & -- \\
Reverse (12/6) & 89.3 [84.5, 93.1] & 100 [100, 100] \\
Early release (15/6) & 90.6 [87.4, 93.4] & 99.1 [97.6, 100] \\
Missed grasp (12/6) & 90.9 [87.5, 93.9] & 98.5 [96.2, 100] \\
\bottomrule
\end{tabular*}
\par\vspace{2pt}
{\footnotesize\raggedright The reverse CI reflects all observed wins over \cosmosh, not perfect population preference.\par}
\vspace{-0.6em}
\end{table}

\needspace{12\baselineskip}
\section{Conclusion}
\label{sec:conclusion}

\benchname{} makes action faithfulness measurable through same-frame command interventions, instrument and tissue tracking, exact simulator outcomes, and independent clinical judgments. \paper{} improves stopping across five datasets and held-out folds, extends UCSD tool reach and return, and strengthens responses to missed grasps and early release. Blinded clinicians rate its command following $1.57$ points higher than the fine-tuned baseline. On appearance-transferred LapGym, adding replay pairs to the failure-data control raises policy-ranking correlation from $0.727$ to $0.931$ and reduces false success on always-failing policies from $15.0\%$ to $1.7\%$ across two training seeds.

Future work should extend evaluation beyond the current ex-vivo and phantom settings and further reduce residual motion under stop and hold commands. The SurRoL finding motivates outcome-grounded supervision: better tool tracking can accompany less accurate consequence predictions. Training targets that capture tissue relaxation and speed-dependent contact dynamics could strengthen both command response and physical validity.

Together, \benchname{} and \paper{} provide a foundation for developing surgical world models that respond faithfully to commands, with complementary tests of whether their predicted consequences support reliable policy evaluation.

\setcounter{dbltopnumber}{3}
\setlength{\dblfloatsep}{10pt plus 2pt minus 2pt}
\setlength{\dbltextfloatsep}{12pt plus 2pt minus 2pt}
\setlength{\textfloatsep}{12pt plus 2pt minus 2pt}
\newpage
\pdfbookmark[0]{References}{arxiv-references}
{\small\fontencoding{T1}\selectfont\interlinepenalty=10000
  \bibliographystyle{ieeenat_fullname}
  \bibliography{main}
}
\label{page:references_end}
\clearpage
\setcounter{page}{1}
\setcounter{section}{0}
\setcounter{table}{0}
\setcounter{figure}{0}
\setcounter{equation}{0}
\renewcommand{\thetable}{S\arabic{table}}
\renewcommand{\thefigure}{S\arabic{figure}}
\renewcommand{\theequation}{S\arabic{equation}}
\renewcommand{\theHtable}{supp.\arabic{table}}
\renewcommand{\theHfigure}{supp.\arabic{figure}}
\renewcommand{\theHequation}{supp.\arabic{equation}}
\renewcommand{\thesection}{\Alph{section}}
\renewcommand{\theHsection}{supp.\Alph{section}}
\maketitlesupplementary
\suppressfloats[t]

Use Sec.~\ref{sec:suppl_v1} for training settings and statistics, Secs.~\ref{sec:suppl_v2}--\ref{sec:suppl_ablation} for controls and ablations, and Secs.~\ref{sec:suppl_kvlr}--\ref{sec:exp_policy} for additional metrics and policy evaluation. The AI and clinical studies are in Secs.~\ref{sec:suppl_ai} and~\ref{sec:suppl_clinical}. For the teaser's raw scores, see Sec.~\ref{sec:suppl_teaser_radar}. The \benchname{} benchmark card lists test splits, command references, readers, and baseline scores (Sec.~\ref{sec:suppl_benchmark_card}).

\section{Training and reporting}\label{sec:suppl_v1}\label{sec:suppl_protocol}

We use five Open-H~\cite{openh2026} datasets: NephFat~\cite{pham2026nephfat}, Turin~\cite{pescio2025suturing}, Obuda, MIRACLE, and UCSD~\cite{chen2026ucsd}.

\noindent\textbf{Seeds and uncertainty.} The main stop and fidelity table averages three sampler seeds for most models, two for \paper, and one (42) for \dreams and \egswm~\cite{cosmoshdreams2026,egswm2026}. Speed uses two sampler seeds and return uses seed 42. We report paired episode-level SEs unless stated otherwise. Section~\ref{sec:suppl_stats} gives the two-training-seed analysis and eligibility rules.

\noindent\textbf{UCSD fidelity and model names.} Moving-pixel L1 uses 51 episodes (36 successes, 15 failures) for the static copy, \cosmosh~\cite{openh2026,cosmoshsim2026}, and the training ladder. The corresponding counts are 30 for \dreams and \egswm and 120 for LoRA~\cite{hu2022lora}. Compare these scores with their episode counts in view. Ctrl (fail.) is the failure-data control without replay pairs. SV-s and SV-PD abbreviate \svs and \svpd.

\begin{table}[!ht]
\centering
\footnotesize
\setlength{\tabcolsep}{2.7pt}
\caption{\textbf{Logged fidelity by dataset.} Moving-pixel L1 ($\downarrow$). UCSD counts: 51 for the static copy, \cosmosh, and training rungs, 30 for \dreams/\egswm, 120 for LoRA. $^{\dagger}$Registered gain. $^{\ddagger}$Loss beyond the fidelity tolerance.}
\label{tab:suppl_fidelity}
\fittable{%
\begin{tabular}{@{}l ccccc@{}}
\toprule
& \textsc{Neph.} & \textsc{Turin} & \textsc{Obuda} & \textsc{MIRA.} & \textsc{UCSD} \\
\midrule
Copy frame 0 (static) & 0.292 & 0.263 & 0.281 & 0.339 & 0.456 \\
\dreams & 0.277 & 0.501 & 0.304 & 0.320 & 0.374 \\
\egswm & 0.309 & 0.475 & 0.275 & 0.291 & 0.288 \\
\textsc{KVLR-AF}~\cite{li2026kvlr} & 0.225 & -- & 0.244 & -- & -- \\
\textsc{LoRA-Adapter} (37M) & 0.234 & -- & 0.236 & -- & \textbf{0.259} \\
\cosmosh & 0.297 & 0.258 & 0.293 & 0.282 & 0.352 \\
Fine-tuned baseline & 0.227 & \textbf{0.200} & \textbf{0.216} & \textbf{0.154} & 0.271 \\
\quad + failure data & 0.220 & 0.201 & 0.219 & 0.155 & 0.262 \\
\quad + stop pairs (\svs) & \textbf{0.212}$^{\dagger}$ & 0.201 & 0.218 & 0.160 & 0.265 \\
\quad + speed, reversal (\paper) & 0.217$^{\dagger}$ & \textbf{0.200} & 0.217 & 0.167$^{\ddagger}$ & 0.264$^{\dagger}$ \\
\bottomrule
\end{tabular}}
\vspace{-0.6em}
\end{table}

\begin{table}[!ht]
\centering
\footnotesize
\setlength{\tabcolsep}{2.7pt}
\caption{\textbf{Stop response by training rung.} Lower is better. $^{\dagger}$Meets the registered gain rule against the fine-tuned baseline. See Tab.~\ref{tab:suppl_fidelity} for logged fidelity.}
\label{tab:suppl_training_ladder}
\fittable{%
\begin{tabular}{@{}l ccccc@{}}
\toprule
& \textsc{Neph.} & \textsc{Turin} & \textsc{Obuda} & \textsc{MIRA.} & \textsc{UCSD} \\
& (20) & (24) & (12) & (8) & (30) \\
\midrule
Fine-tuned baseline & 0.961 & 0.443 & 0.528 & 0.410 & 0.750 \\
\quad + failure data & 1.013 & 0.392 & 0.534 & 0.395 & 0.724 \\
\quad + stop pairs (\svs) & 0.358$^{\dagger}$ & 0.278$^{\dagger}$ & 0.396$^{\dagger}$ & 0.309$^{\dagger}$ & 0.668$^{\dagger}$ \\
\quad + speed, reversal (\paper) & \textbf{0.336}$^{\dagger}$ & \textbf{0.256}$^{\dagger}$ & \textbf{0.390}$^{\dagger}$ & \textbf{0.285}$^{\dagger}$ & \textbf{0.648}$^{\dagger}$ \\
\bottomrule
\end{tabular}}
\vspace{-0.6em}
\end{table}

\begin{table}[!ht]
\centering
\footnotesize
\setlength{\tabcolsep}{1.5pt}
\caption{\textbf{Tool-tip response.} Stop uses five datasets, and held/logged travel uses four bimanual datasets. UCSD speed uses two sampler seeds, and real/generated return uses seed 42. CH: \cosmosh. FT: fine-tuned baseline. SV-s: \svs. Parentheses give SE in the last digits: $.11(4)=.11\pm.04$.}
\label{tab:suppl_seed0_tools}
\begin{tabular*}{\columnwidth}{@{\extracolsep{\fill}}l cccccc@{}}
\toprule
 & Stop & Hold & \multicolumn{2}{c}{Faster $\uparrow$} & \multicolumn{2}{c}{Return $\uparrow$} \\
\cmidrule(lr){4-5}\cmidrule(lr){6-7}
Model & px $\downarrow$ & share $\downarrow$ & $3\times$ & $4\times$ & real & gen. \\
\midrule
CH & -- & -- & -- & -- & $0.23$ & $0.54$ \\
FT & $11.1$ & $0.35$ & $0.68$ & $0.63$ & $0.72$ & $0.66$ \\
\quad + fail. & $9.9$ & $0.36$ & $0.66$ & $0.71$ & $0.84$ & $0.73$ \\
SV-s & $5.2$ & $0.34$ & $0.70$ & $0.70$ & $0.87$ & $0.76$ \\
\quad + speed & $\mathbf{4.9}$ & $0.35$ & $\mathbf{0.78}$ & $0.82$ & $0.81$ & -- \\
\quad + reverse & $5.5$ & $0.31$ & $0.71$ & $0.72$ & $0.91$ & $\mathbf{0.84}$ \\
\paper & $6.0$ & $\mathbf{0.29}$ & $\mathbf{0.78}$ & $\mathbf{0.84}$ & $\mathbf{0.94}$ & $0.79$ \\
\midrule
\multicolumn{7}{@{}l}{\emph{\paper paired differences}} \\
vs.\ FT & $-5.2(13)$ & $-.08(3)$ & $.11(4)$ & $.21(4)$ & $.22(3)$ & $.13(5)$ \\
vs.\ + fail. & $-4.4(10)$ & $-.09(2)$ & $.12(2)$ & $.12(5)$ & $.10(5)$ & $.06(4)$ \\
\bottomrule
\end{tabular*}
\vspace{-0.8em}
\end{table}

\subsection{Two-seed training ladder}
\label{sec:suppl_two_seed}

We train each joint-ladder rung with two seeds. Main Tab.~\ref*{tab:ablation} uses the eligible episodes shared by all eight runs for each metric. Main Tab.~\ref*{tab:seed_uncertainty} gives episode intervals and ranges across four model--baseline seed pairings. For 3-D stop, the tables distinguish $a=0$ in both models from the comparison using the baseline's natural stop.

\phantomsection
\noindent\textbf{Seed averages.} \label{sec:suppl_stats} For each model and episode, we average the readings from training seeds: $\bar x_{m,e}=(x_{m,e,0}+x_{m,e,1})/2$. Training configurations, GPU type, and evaluation commands match across seeds. Release and missed grasp use sampler seed 42. Reach first averages sampler seeds 42 and 7 within each training seed. Main Tabs.~\ref*{tab:action} and~\ref*{tab:ucsd} report the results.

\noindent\textbf{Episode intervals.} Differences $d_e$ between the two-seed episode values give $\bar d\pm t_{0.975,n-1}s_d/\sqrt n$, with sample SD $s_d$ over eligible episodes. These pointwise 95\% CIs describe variation across episodes for the two trained runs. The clinical and AI studies use their own resampling protocols.

\noindent\textbf{Eligible episodes.} We use complete cases. A missing tip or other failed reading excludes the episode from that comparison. A two-seed model mean requires both runs. Headline contrasts require valid readings from all four model and baseline runs. The ladder and step contrasts require all eight (Tabs.~\ref*{tab:ablation} and~\ref{tab:suppl_ablation_steps}). Table~\ref{tab:suppl_common_contrasts} gives the full-method versus baseline comparison on the all-rung set.

The all-rung counts are 94 for whole-frame stop, 88 for tip drift, 60 for hold, 29 for reach, 28 for real-turn return, 15 for release, 30 scenes for missed grasp, and 94 for 3-D stop. Fidelity averages the four bimanual datasets equally (64 logged episodes). Headline drift uses 89 episodes and hold uses 61. At least one run yields a drift reading on 92 of 94 episodes.

On the 89-episode headline set, drift is 4.99\,px for \paper and 9.23\,px for FT. On the 88-episode ladder set, it is 5.03 and 9.05\,px. Return uses the same 28 episodes in both comparisons. We round means and contrasts independently.

\noindent\textbf{Missed-grasp AUROC.} We average the seed-specific AUROCs for separating tissue-ring displacement in 30 logged and 30 jaw-open rollouts (sampler seed 42). \paper scores $0.920/0.834$ and FT scores $0.701/0.790$, giving means of $0.877$ and $0.746$. Each of 10,000 bootstrap draws resamples 30 scenes with replacement and keeps the two commands, both seeds, and all models together within scene. The paired AUROC gain is $+0.132\,[+0.071,+0.175]$. The episode-level log-ratio decreases by $0.74$ (95\% CI $[0.37,1.11]$) and improves in 21/30 scenes.

\begin{table*}[t]
\centering\footnotesize\setlength{\tabcolsep}{5pt}
\caption{\textbf{Two-seed comparisons against the fine-tuned baseline.} Differences are \paper minus baseline [95\% CI]. Complete cases require both seeds of both models. Intervals are episode-level $t$ intervals, except AUROC's paired scene bootstrap. Better/$n$ counts favorable episode differences; AUROC has no such count. Main Table~\ref*{tab:ablation} instead uses complete cases across all four rungs.}
\label{tab:suppl_two_seed_headlines}
\begin{tabular*}{\textwidth}{@{\extracolsep{\fill}}lcccl@{}}
\toprule
Reading & \paper & Baseline & Difference [95\% CI] & Better/$n$ \\
\midrule
Stop, \textsc{Nephfat} & .345 & .972 & $-.627\,[-.716,-.538]$ & 20/20 \\
Stop, \textsc{Turin} & .271 & .446 & $-.175\,[-.205,-.144]$ & 24/24 \\
Stop, \textsc{Obuda} & .392 & .528 & $-.136\,[-.161,-.112]$ & 12/12 \\
Stop, \textsc{MIRACLE} (8 episodes) & .301 & .421 & $-.120\,[-.174,-.066]$ & 8/8 \\
Stop, UCSD & .679 & .737 & $-.059\,[-.081,-.036]$ & 23/30 \\
Near-tool 3-D stop, five datasets & -- & -- & $-.357\,[-.423,-.290]$ & 93/94 \\
Tool-tip stop drift (px) & 5.0 & 9.2 & $-4.2\,[-5.9,-2.6]$ & 72/89 \\
Held-arm share & .29 & .35 & $-.07\,[-.10,-.03]$ & 43/61 \\
Reach $3\times$, UCSD & .76 & .69 & $+.07\,[+.02,+.12]$ & 23/29 \\
Reach $4\times$, UCSD & .82 & .68 & $+.14\,[+.08,+.20]$ & 26/29 \\
Real-turn return, UCSD & .94 & .74 & $+.20\,[+.15,+.25]$ & 26/28 \\
Generated-turn return, UCSD & .79 & .64 & $+.14\,[+.05,+.23]$ & 20/28 \\
Release decoupling, UCSD (mm) & $-3.05$ & $-.39$ & $-2.66\,[-4.40,-.92]$ & 13/15 \\
Missed-grasp log-ratio, UCSD & -- & -- & $-.74\,[-1.11,-.37]$ & 21/30 \\
Missed-grasp AUROC, UCSD & .877 & .746 & $+.132\,[+.071,+.175]$ & -- \\
\bottomrule
\end{tabular*}
\end{table*}

All paired intervals exclude zero. In every seed pairing, \paper reduces stop motion in every episode of \textsc{Nephfat}, \textsc{Turin}, \textsc{Obuda}, and \textsc{MIRACLE} (eight test episodes). UCSD improves with substantial residual motion.

\begin{table*}[t]
\centering\footnotesize\setlength{\tabcolsep}{4pt}
\caption{\textbf{Step-wise effects on common episode sets.} All-eight-run complete cases, matching main Tab.~\ref*{tab:ablation}. Paired differences [95\% CI]; counts: improved/$n$. Intervals are $t$-based, except AUROC's scene bootstrap. Drift/hold use 88/60 episodes (comparison with the fine-tuned baseline uses: 89/61). Lower is better except for reach, return, and AUROC.}
\label{tab:suppl_ablation_steps}
\fittable{%
\begin{tabular}{@{}lccc@{}}
\toprule
Reading & + failure $-$ baseline & + stop $-$ + failure & \paper $-$ + stop \\
\midrule
Stop ratio & $-.002\,[-.012,+.007]$; 48/94 & $-.221\,[-.271,-.170]$; 90/94 & $-.001\,[-.006,+.003]$; 61/94 \\
Tip drift (px) & $+1.61\,[+.18,+3.04]$; 47/88 & $-5.97\,[-8.11,-3.83]$; 78/88 & $+.34\,[-.18,+.86]$; 41/88 \\
Held-arm share & $+.024\,[-.024,+.072]$; 29/60 & $-.052\,[-.098,-.007]$; 40/60 & $-.039\,[-.072,-.006]$; 35/60 \\
Reach $3\times$ & $-.037\,[-.081,+.007]$; 12/29 & $+.024\,[-.007,+.055]$; 19/29 & $+.082\,[+.050,+.113]$; 25/29 \\
Reach $4\times$ & $+.018\,[-.039,+.074]$; 14/29 & $+.016\,[-.017,+.048]$; 19/29 & $+.106\,[+.052,+.159]$; 26/29 \\
Real-turn return & $+.073\,[-.016,+.163]$; 18/28 & $+.043\,[-.008,+.094]$; 15/28 & $+.079\,[+.036,+.123]$; 21/28 \\
Fidelity (L1) & $+.002\,[-.001,+.004]$; 27/64 & $-.002\,[-.005,+.001]$; 33/64 & $+.003\,[-.000,+.006]$; 33/64 \\
Release (mm) & $-3.22\,[-4.55,-1.89]$; 15/15 & $+.05\,[-.84,+.93]$; 6/15 & $+.52\,[-.02,+1.06]$; 6/15 \\
Missed-grasp log-ratio & $-.59\,[-.91,-.27]$; 21/30 & $+.089\,[-.092,+.271]$; 14/30 & $-.24\,[-.46,-.01]$; 21/30 \\
Missed-grasp AUROC & $+.133\,[+.073,+.178]$ & $-.021\,[-.064,+.021]$ & $+.019\,[-.027,+.064]$ \\
Near-tool 3-D stop & $+.034\,[+.002,+.065]$; 43/94 & $-.391\,[-.464,-.319]$; 93/94 & $+.001\,[-.007,+.010]$; 49/94 \\
\bottomrule
\end{tabular}}
\end{table*}

\begin{table}[t]
\centering\footnotesize\setlength{\tabcolsep}{3pt}
\caption{\textbf{Full method versus baseline on the all-rung sets.} Paired differences [95\% $t$ CI] use the same eight-run complete cases as main Table~\ref*{tab:ablation}. Counts give improved/$n$. The main comparison table requires only four runs, hence its drift/hold counts of 89/61 rather than 88/60 here.}
\label{tab:suppl_common_contrasts}
\fittable{%
\begin{tabular}{@{}lcc@{}}
\toprule
Reading & Difference [95\% CI] & Improved/$n$ \\
\midrule
Stop ratio & $-.224\,[-.273,-.176]$ & 87/94 \\
Tip drift (px) & $-4.03\,[-5.64,-2.42]$ & 71/88 \\
Held-arm share & $-.067\,[-.105,-.030]$ & 42/60 \\
Reach $3\times$ & $+.069\,[+.019,+.119]$ & 23/29 \\
Reach $4\times$ & $+.139\,[+.082,+.196]$ & 26/29 \\
Real-turn return & $+.196\,[+.145,+.247]$ & 26/28 \\
Fidelity (L1) & $+.002\,[-.001,+.006]$ & 25/64 \\
\bottomrule
\end{tabular}}
\end{table}

Adding failures improves release decoupling by $3.22$\,mm in all 15 scenes and raises AUROC from $0.75$ to $0.88$. It increases tip drift by $1.61\,[0.18,3.04]$\,px on the 88-episode set. The near-tool 3-D ratio rises by $+.034$ under $a=0$ and $+.022\,[-.006,+.050]$ under the stored convention (46/94 improved).

Stop pairs supply most of the scene, tip, and tissue stop gains. Speed and reversal pairs add reach and return and lower the missed-grasp log-ratio. Their AUROC and release intervals include zero. Fidelity intervals span zero and extend beyond the registered tolerance.

\subsection{Per-dataset models}

We train one \svpd{} model and a matched control per dataset (Tab.~\ref{tab:suppl_v1}). Both use the same data, steps, seed, data order, and GPU type. The control uses stored commands without counterfactual action pairs (CAPs). On \textsc{Turin}, \svpd uses CAPs with stored commands.

Fine-tuning from \cosmosh takes 3k steps on \textsc{Turin}, 4k on UCSD, and 1k on \textsc{MIRACLE}. \textsc{Nephfat} and \textsc{Obuda} use 2k steps from an earlier adapter-free fine-tune. We recorded the per-dataset contrasts and thresholds on 2026-11-01, before training on \textsc{Obuda}, UCSD, and \textsc{MIRACLE} and before evaluation on \textsc{Nephfat} and \textsc{Turin}. The joint-model rules were recorded on 2026-11-03, before either joint model was trained.

\begin{table*}[t]
\centering
\footnotesize
\setlength{\tabcolsep}{2pt}
\caption{\textbf{Per-dataset results.} Ctrl: matched per-dataset control. SV-PD: \svpd. SV-PD+: optional decoding. $^{\dagger}$Registered gain for single-rollout SV-PD. $^{\ddagger}$Loss beyond the fidelity tolerance. Matched decoding: Tab.~\ref{tab:suppl_matched}.}
\label{tab:suppl_v1}
\begin{minipage}[t]{0.58\textwidth}
\vspace{0pt}
\textbf{(a) Results by dataset}\par\smallskip
\begin{tabular*}{\linewidth}{@{\extracolsep{\fill}}lrrrrr@{}}
\toprule

Model & \textsc{Neph.} & \textsc{Turin} & \textsc{Obuda} & \textsc{MIRA.} & UCSD \\
\midrule
\multicolumn{6}{@{}l}{\emph{Stop ratio} $\downarrow$} \\
Ctrl & 0.994 & 0.424 & 0.492 & 0.394 & 0.696 \\
SV-PD & 0.390$^{\dagger}$ & 0.281$^{\dagger}$ & 0.376$^{\dagger}$ & 0.293$^{\dagger}$ & 0.683 \\
SV-PD+ & \textbf{0.317} & \textbf{0.225} & \textbf{0.320} & \textbf{0.243} & \textbf{0.529} \\
\addlinespace[2pt]
\multicolumn{6}{@{}l}{\emph{Moving-pixel L1} $\downarrow$} \\
Ctrl & 0.217 & 0.197 & 0.218 & 0.146 & 0.251 \\
SV-PD & 0.218 & 0.199 & 0.217 & 0.154$^{\ddagger}$ & 0.248 \\
SV-PD+ & \textbf{0.186} & \textbf{0.179} & \textbf{0.191} & \textbf{0.138} & \textbf{0.229} \\
\addlinespace[2pt]
\multicolumn{6}{@{}l}{\emph{FDS@72} $\downarrow$} \\
Ctrl & 0.055 & 0.113 & 0.137 & 0.065 & 0.049 \\
SV-PD & 0.055 & 0.113 & 0.139 & 0.070$^{\ddagger}$ & 0.047 \\
SV-PD+ & \textbf{0.047} & \textbf{0.103} & \textbf{0.119} & \textbf{0.064} & \textbf{0.043} \\
\addlinespace[2pt]
\multicolumn{6}{@{}l}{\emph{Depth error (AbsRel)} $\downarrow$} \\
Ctrl (1 rollout) & .110 & \textbf{.272} & .226 & \textbf{.123} & .216 \\
SV-PD (1 rollout) & \textbf{.103} & .278 & \textbf{.223} & .133 & \textbf{.197} \\
Ctrl (3 rollouts) & .089 & \textbf{.220} & \textbf{.171} & \textbf{.108} & -- \\
SV-PD (3 rollouts) & \textbf{.084} & .225 & .186 & .117 & -- \\
\addlinespace[2pt]
\multicolumn{6}{@{}l}{\emph{Near-tool tissue stop ratio} $\downarrow$} \\
Ctrl & .79 & .64 & .23 & .88 & .84 \\
SV-PD & \textbf{.16} & \textbf{.24} & \textbf{.09} & \textbf{.71} & \textbf{.67} \\
\bottomrule
\end{tabular*}
\end{minipage}\hfill
\begin{minipage}[t]{0.39\textwidth}
\vspace{0pt}
\textbf{(b) Tissue response and planning on UCSD}\par\smallskip
\begin{tabular*}{\linewidth}{@{\extracolsep{\fill}}lrr@{}}
\toprule

Metric & Ctrl & SV-PD \\
\midrule
\multicolumn{3}{@{}l}{\emph{Tissue response}} \\
Release decoupling (mm) $\downarrow$ & $-0.89$ & $\mathbf{-2.81}^{\dagger}$ \\
Missed-grasp $\log$-ratio $\downarrow$ & $-0.98$ & $\mathbf{-1.23}$ \\
Missed-grasp AUROC $\uparrow$ & 0.72 & \textbf{0.77} \\
Over-pull $\log$-ratio $\uparrow$ & 0.48 & \textbf{0.51} \\
\addlinespace[2pt]
\multicolumn{3}{@{}l}{\emph{Judging and planning}} \\
\medgrpo $\Delta s_{\text{fail}}$ $\uparrow$ & $+0.64$ & $\mathbf{+2.60}$ \\
\medgrpo Safe$>$Fail ($\%$) $\uparrow$ & 33.3 & \textbf{53.3} \\
2B planner safe (\%) $\uparrow$ & \textbf{70.0} & 50.0$^{\S}$ \\
\bottomrule
\end{tabular*}

\medskip
\raggedright
\textbf{Paired differences (SV-PD minus Ctrl).}
Release decoupling: $-1.92\pm0.50$\,mm (14/15 episodes, registered gain).
\medgrpo: $+1.96\pm0.98$ (2\,SE).

\smallskip
$^{\S}$Exact McNemar $p=0.03$. With multi-rollout decoding, both reach $73$--$80\%$ ($p=0.50$, Tab.~\ref{tab:policy}).
\end{minipage}
\end{table*}

\svpd reduces stop motion relative to its control on four datasets (paired changes $-0.60\pm0.05$, $-0.14\pm0.01$, $-0.12\pm0.01$, and $-0.10\pm0.02$ on \textsc{Nephfat}, \textsc{Turin}, \textsc{Obuda}, and \textsc{MIRACLE}). The UCSD change is $-0.01$. Near-tool tissue motion falls in $89/93$ episodes, with a reduction on all five datasets. On \textsc{MIRACLE} (8 episodes), moving-pixel L1 rises by $0.008$, the registered tolerance. With the same \textsc{ETFA} decoding, L1 is $0.138$ for \svpd{}+ and $0.131$ for its control.

On UCSD, \svpd improves release decoupling ($-2.81$ vs.\ $-0.89$\,mm) and 3-D phantom displacement ($-8.44$ vs.\ $-2.87$\,mm). In the joint ladder, adding failure data already produces the release response.

\medgrpo gives \svpd a larger failure contrast, while the planner selects the safe branch in $15/30$ episodes for \svpd and $21/30$ for its control. For $2\times$ and $0.6\times$ commands on \textsc{Nephfat}, fine-tuning roughly halves log-speed error ($0.075$ for \svpd, $0.077$ for the control, $0.148$ for \cosmosh).

Single-rollout \svpd lowers 3-D readout error in $103/107$ episodes against \dreams and $104/107$ against \egswm, and ties its control. With matched decoding, the control has lower error on three of four datasets.

\begin{table*}[t]
\centering
\footnotesize
\setlength{\tabcolsep}{3.6pt}
\caption{\textbf{Stop and fidelity contrasts ($\downarrow$).} Joint models (SV-s, top) and per-dataset models (SV-PD, bottom) versus their failure-data and per-dataset controls. Entries: mean $\pm$ paired SE; counts: episodes with lower values. $^{\dagger}$Gain exceeds two SE and the floor (stop: 0.055; L1: 0.004). Decoded $+$ variants use undecoded controls and an after-the-fact rule; matched decoding: Tab.~\ref{tab:suppl_matched}.}
\label{tab:suppl_v2}
\resizebox{\textwidth}{!}{%
\begin{tabular}{@{}l ccc cc c ccc cc@{}}
\toprule
& \multicolumn{5}{c}{Stop ratio $\downarrow$} && \multicolumn{5}{c}{Moving-pixel L1 $\downarrow$} \\
\cmidrule(r){2-6}\cmidrule(l){8-12}
Dataset & Ctrl (fail.) & SV-s & SV-s+ & SV-s $-$ ctrl & SV-s+ $-$ ctrl && Ctrl (fail.) & SV-s & SV-s+ & SV-s $-$ ctrl & SV-s+ $-$ ctrl \\
\midrule
\textsc{Nephfat} & 1.013 & 0.358 & \textbf{0.296} & $-0.656\pm0.049^{\dagger}$ (20/20) & $-0.717\pm0.050^{\dagger}$ && 0.2199 & 0.2119 & \textbf{0.1819} & $-0.0080\pm0.0028^{\dagger}$ (14/20) & $-0.0380\pm0.0033^{\dagger}$ \\
\textsc{Turin}   & 0.392 & 0.278 & \textbf{0.224} & $-0.115\pm0.017^{\dagger}$ (24/24) & $-0.168\pm0.016^{\dagger}$ && 0.2010 & 0.2013 & \textbf{0.1801} & $+0.0003\pm0.0008$ (13/24) & $-0.0209\pm0.0014^{\dagger}$ \\
\textsc{Obuda}   & 0.534 & 0.396 & \textbf{0.336} & $-0.138\pm0.014^{\dagger}$ (12/12) & $-0.198\pm0.015^{\dagger}$ && 0.2186 & 0.2183 & \textbf{0.1904} & $-0.0003\pm0.0024$ (7/12) & $-0.0282\pm0.0029^{\dagger}$ \\
\textsc{MIRACLE} & 0.395 & 0.309 & \textbf{0.255} & $-0.086\pm0.020^{\dagger}$ (8/8) & $-0.140\pm0.024^{\dagger}$ && 0.1554 & 0.1598 & \textbf{0.1426} & $+0.0044\pm0.0026$ (2/8) & $-0.0124\pm0.0026^{\dagger}$ \\
\textsc{UCSD}    & 0.724 & 0.668 & \textbf{0.516} & $-0.056\pm0.012^{\dagger}$ (25/30) & $-0.208\pm0.012^{\dagger}$ && 0.2560 & 0.2576 & \textbf{0.2516} & $+0.0015\pm0.0013$ (55/120) & $-0.0044\pm0.0013$ \\
\midrule
Dataset & Ctrl & SV-PD & SV-PD+ & & SV-PD+ $-$ ctrl && Ctrl & SV-PD & SV-PD+ & & SV-PD+ $-$ ctrl \\
\midrule
\textsc{Nephfat} & 0.994 & 0.390 & \textbf{0.317} & & $-0.677\pm0.051$ (20/20) && 0.2165 & 0.2179 & \textbf{0.1862} & & $-0.0303\pm0.0023$ (20/20) \\
\textsc{Turin}   & 0.424 & 0.281 & \textbf{0.225} & & $-0.199\pm0.013$ (24/24) && 0.1972 & 0.1988 & \textbf{0.1788} & & $-0.0184\pm0.0014$ (24/24) \\
\textsc{Obuda}   & 0.492 & 0.376 & \textbf{0.320} & & $-0.172\pm0.013$ (12/12) && 0.2181 & 0.2167 & \textbf{0.1912} & & $-0.0269\pm0.0022$ (12/12) \\
\textsc{MIRACLE} & 0.394 & 0.293 & \textbf{0.243} & & $-0.151\pm0.029$ (8/8) && 0.1455 & 0.1536 & \textbf{0.1376} & & $-0.0079\pm0.0030$ (7/8) \\
\textsc{UCSD}    & 0.696 & 0.683 & \textbf{0.529} & & $-0.168\pm0.013$ (30/30) && 0.2508 & 0.2479 & \textbf{0.2286} & & $-0.0222\pm0.0008$ (120/120) \\
\bottomrule
\end{tabular}%
}
\vspace{-0.6em}
\end{table*}

\begin{figure*}[h]
\centering
\includegraphics[width=\textwidth]{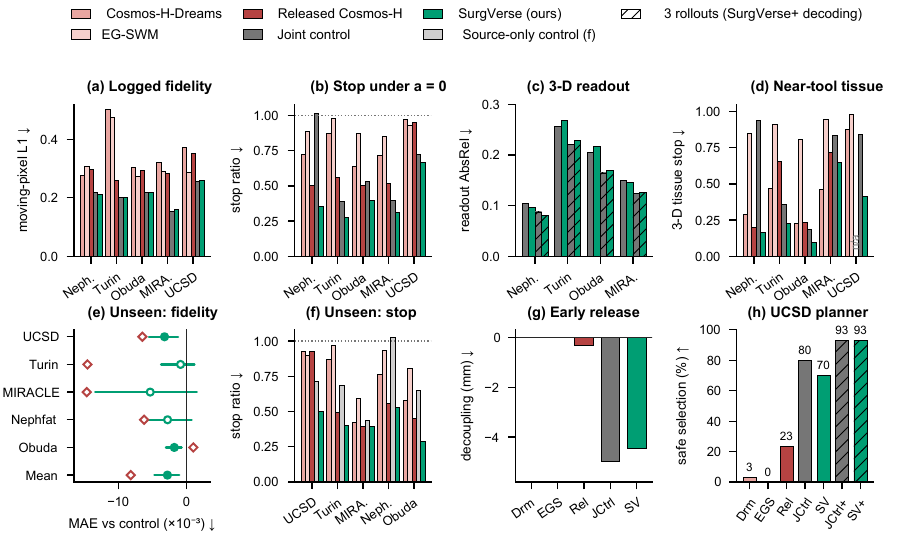}
\vspace{-1.6em}
\caption{\textbf{\svs and its failure-data control.} (a,b)~Logged L1 and stop ratio. (c)~Depth AbsRel with one rollout (solid) and three (hatched). (d)~Near-tool stop. (e)~Held-out MAE differences and 95\% CIs. Filled markers exclude zero, and diamonds compare \cosmosh to the control. (f)~Held-out stop. (g)~Release decoupling. (h)~Planner success, with multi-rollout decoding hatched. Lower is better in (a)--(g).}
\label{fig:overview}
\vspace{-0.5em}
\end{figure*}

\section{Evaluation controls and additional tests}\label{sec:suppl_v2}

\phantomsection
\noindent\textbf{Geometry input.} \label{sec:suppl_geoinput} On stereo \textsc{Nephfat} and \textsc{Obuda}, the original \svs receives inverse depth and normals through a zero-initialized 14.7\,M-parameter adapter. A scaffold fitted on training episodes predicts these from $I_0$ and the command. Other datasets receive a no-geometry flag. Removing the adapter has little effect on stopping, fidelity, tissue motion, or UCSD outcomes (tip drift: $4.5$\,px without vs.\ $5.2$\,px with it). The speed and reversal variants use no geometry input.

\subsection{Optional decoding}

\noindent\textbf{Deadband anchoring.} Within chunk $k$, let $\mathcal{E}_{k,j}=\max_{i\le j}\|\boldsymbol{\xi}_{k,i}-\boldsymbol{\xi}_{k,0}\|_\infty/\sigma$ be the running command excursion ($\sigma=0.05$ in normalized action units) and $\gamma_{k,j}=\mathcal{E}_{k,j}^2/(1+\mathcal{E}_{k,j}^2)$; frame $j$ is blended toward the chunk's first generated frame, $\tilde I_{k,j}=(1-w_{k,j})\hat I_{k,j}+w_{k,j}\hat I_{k,0}$ with $w_{k,j}=\alpha(1-\gamma_{k,j})$, $\alpha=0.5$. At zero command excursion, the frame is blended halfway toward the anchor. Anchoring decreases as the excursion grows. \textsc{SK-BAM} computes the gate for each arm separately.

\noindent\textbf{Rollout averaging.} We average pixels across three rollouts (seeds 42, 7, and 123). This minimizes empirical squared pixel error and triples generation compute.

\noindent\textbf{Depth consensus.} We decode each rollout through the Wan2.1 latent bridge to depth $\bar D^{(s)}$ before combining them. Averaging RGB first blurs occlusion boundaries and raises \textsc{MIRACLE} depth error from $0.141$ (one rollout) to $0.230$. We set $w_s=1$. The estimate that minimizes $\sum_s w_s\big((\hat D-\bar D^{(s)})/\bar D^{(s)}\big)^2$ is
\begin{equation}
\hat D^*(t,u)=\frac{\sum_{s} w_s(t,u)\,\big(\bar D^{(s)}(t,u)\big)^{-1}}{\sum_{s} w_s(t,u)\,\big(\bar D^{(s)}(t,u)\big)^{-2}}.
\label{eq:gmmbr}
\end{equation}
The \textsc{MIRACLE} action-guidance ablation uses $w=0.5$.

\noindent\textbf{Stop commands.} Each model receives a stationary trajectory in its native interface. \cosmosh, \dreams, and our models use chunk-relative poses. \egswm uses a stationary endoscope and scaled per-arm translation, rotation-vector, and jaw increments with no centering. UCSD commands are increments. On \textsc{Turin} and \textsc{MIRACLE}, the stored rest pose equals the chunk start, so a natural hold is $a=0$. On \textsc{Obuda}, the stop ratios differ by at most $0.002$.

Every recorded 12-frame chunk contains at least about $0.6$\,mm of instrument translation, a rotation, or a jaw opening. Tissue also continues to move in quiet chunks. The frozen frame supplies a constructed stop target.

\noindent\textbf{Single and multiple rollouts.} Table~\ref{tab:suppl_v2} compares each model with its matched control. Single-rollout \svs improves stopping on all five datasets within the registered fidelity tolerance. With decoding, both $+$ variants meet the stop rule on all five against single-rollout controls. This comparison applies the rule retrospectively. Moving-pixel L1 improves on four datasets for \svs{}+ and all five for \svpd{}+. The UCSD gain ($-0.0044\pm0.0013$) falls short of the $0.0057$ threshold.

With the same three-rollout decoding, the per-dataset control reaches L1 $0.1307$ on \textsc{MIRACLE} versus $0.1376$ for \svpd{}+. On \textsc{Nephfat}, \textsc{Turin}, and \textsc{Obuda}, decoded control and \svpd{}+ have similar L1 (0.189/0.177/0.190 vs.\ 0.186/0.179/0.191). Stop ratios favor \svpd{}+ (0.317/0.225/0.320 vs.\ 0.785/0.329/0.413), with decoded \cosmosh at 0.40--0.42.
\noindent\textbf{Matched decoding.} With identical decoding, mean stop ratios are $0.475$ for \cosmosh, $0.479$ for the per-dataset control, $0.327$ for \svpd{}+, $0.488$ for the failure-data control, and $0.325$ for \svs{}+ (Tab.~\ref{tab:suppl_matched}). \svs{}+ improves on its decoded control in $91/94$ episodes and passes the $0.055$ floor on four datasets (UCSD: $-0.053\pm0.010$). The two tie on moving-pixel L1. On UCSD, anchoring changes \svs release decoupling by $+0.32\pm0.21$\,px ($-6.37$ to $-6.05$\,px, versus $-7.41$ to $-6.87$\,px for the control) and the missed-grasp ratio by $+0.017\pm0.006$.

\begin{table}[t]
\centering
\footnotesize
\setlength{\tabcolsep}{3pt}
\caption{\textbf{Additional stop tests (sampler seed 42).} Mid-clip stop: switch to $a=0$ at $t=36$ and measure motion relative to the logged rollout after the switch. Natural hold: each model's rest command. Action field: a \textsc{KVLR}-style adapter on \textsc{Nephfat} with and without CAPs.}
\label{tab:suppl_stoptests}
\fittable{%
\begin{tabular}{@{}l c cc c@{}}
\toprule
Test & $N$ & Ctrl (fail.) & SV-s & SV-s $-$ ctrl \\
\midrule
Stop after motion, \textsc{Nephfat} & 20 & 0.87 & \textbf{0.28} & $-0.60\pm0.05$ \\
\quad \textsc{Turin} & 17 & 0.38 & \textbf{0.26} & $-0.12\pm0.02$ \\
\quad \textsc{Obuda} & 12 & 0.60 & \textbf{0.35} & $-0.25\pm0.02$ \\
\quad \textsc{MIRACLE} & 7 & 0.62 & \textbf{0.46} & $-0.17\pm0.04$ \\
\quad UCSD & 30 & 0.58 & \textbf{0.44} & $-0.14\pm0.01$ \\
Natural hold, \textsc{Nephfat} & 20 & 0.582 & \textbf{0.358} & $-0.224\pm0.014$ \\
\midrule
& & af & af+CAP & \\
Action field, \textsc{Nephfat} & 20 & 1.002 & \textbf{0.437} & $-0.565\pm0.046$ \\
\bottomrule
\end{tabular}}

\vspace{-0.6em}
\end{table}

\begin{table}[t]
\centering
\footnotesize
\setlength{\tabcolsep}{3pt}
\caption{\textbf{Zero command and natural hold.} Whole-frame stop ratio at sampler seed 42 ($\downarrow$). Paired differences are natural hold minus $a=0$ (mean $\pm$ SE). Turin and MIRACLE have identical commands. Native increments make zero a hold for \dreams, \egswm, and UCSD. Natural hold for \cosmosh on \textsc{Obuda} was not evaluated.}
\label{tab:suppl_nativehold}
\resizebox{\columnwidth}{!}{%
\begin{tabular}{@{}ll c ccc@{}}
\toprule
Dataset & Model & $N$ & $a=0$ & Natural hold & Difference \\
\midrule
\textsc{Nephfat} & \cosmosh & 20 & 0.504 & 0.395 & $-0.109\pm0.032$ \\
 & + failure data & 20 & 1.013 & 0.582 & $-0.432\pm0.043$ \\
 & Per-dataset control & 20 & 0.994 & 0.537 & $-0.457\pm0.041$ \\
 & SV-s & 20 & \textbf{0.358} & \textbf{0.358} & $0$ \\
 & SV-PD & 20 & 0.389 & 0.389 & $0$ \\
\textsc{Obuda} & + failure data & 12 & 0.534 & 0.532 & $-0.002\pm0.003$ \\
 & Per-dataset control & 12 & 0.492 & 0.492 & $0.000\pm0.001$ \\
 & SV-s / SV-PD & 12 & 0.396 / \textbf{0.376} & 0.396 / \textbf{0.376} & $0$ \\
\textsc{Turin}, \textsc{MIRA.} & all models & 24, 8 & \multicolumn{3}{c}{identical commands} \\
\bottomrule
\end{tabular}%
}
\vspace{-0.6em}
\end{table}

\phantomsection
\noindent\textbf{Stop motion relative to real video.} \label{sec:suppl_absolute_stop} We divide both models' stop motion by the same real-video motion. On \textsc{Nephfat}, \textsc{Turin}, \textsc{Obuda}, and \textsc{MIRACLE}, \svs retains $0.42$, $0.27$, $0.39$, and $0.31$ of real motion, versus $1.19$, $0.37$, $0.53$, and $0.40$ for the control. The paired changes are $-0.78\pm0.05$, $-0.11\pm0.02$, $-0.14\pm0.02$, and $-0.08\pm0.02$. The two models have nearly equal logged motion on these datasets. On UCSD the ratios are $0.77$ and $0.82$.

\phantomsection
\noindent\textbf{Stopping on held-out datasets.} \label{sec:suppl_lodo_extra} Residual moving-pixel change falls from $0.066$ for the source-only control to $0.037$ for \svs (difference $-0.029$, 95\% CI $[-0.035,-0.024]$, $82/88$ episodes). Tip motion falls on four datasets, with an uncertain change on \textsc{MIRACLE} ($-0.07\pm0.08$ of logged displacement). Near-tool motion falls on all five, from $0.88$ to $0.41$ of logged motion overall ($-0.47\pm0.08$, $90/94$ episodes). The tissue analysis uses 30 UCSD episodes and the image and depth analyses use 24, giving totals of 94 and 88. Single-arm hold worsens on \textsc{Turin}. Speed and reversal transfer remain open.

\noindent\textbf{Reversal direction.} \svs and its failure-data control differ by at most $0.13$ on each dataset, within the registered $-0.164$ margin. On UCSD the scores are $+0.76$ and $+0.81$, versus $-0.76\pm0.06$ for \cosmosh. On \textsc{Obuda}, both scores are negative under the fitted camera transform ($-0.10$ and $-0.11$).

\subsection{Tissue responses in real-video experiments}

\phantomsection
\noindent\textbf{Missed grasps.} \label{sec:suppl_realism} In separate UCSD recordings, successful grasps lift the tracked tissue ring $4.85$\,mm and missed grasps lift it $0.28$\,mm (about $6\%$ as much). To summarize the generated comparisons, we exponentiate the mean log-ratios in main Tab.~\ref*{tab:ucsd}: $\exp(\overline{\log r})$. The geometric-mean lift relative to the logged rollout is $13\%$ for \paper, $20\%$ for the failure-data control, and $23\%$ for \svs, compared with $38\%$ for the fine-tuned baseline and $84\%$ for \cosmosh. All generated comparisons start from the same image. The real missed grasps provide context for early release, which has no dedicated real recordings. With failure training, the \medgrpo release contrast rises from $+0.01\pm0.04$ to $+4.65\pm0.93$.

\phantomsection
\noindent\textbf{Graded pulls.} \label{sec:suppl_dose} In 30 UCSD scenes where the grasp holds, we scale the retraction translation after closure by $s\in\{0,0.5,1,1.5,2\}$ and keep the logged rotations and jaw commands. At $s=0$ the tool holds after grasping, and $s=1$ is the logged motion. Models start from the same frame with sampler seed 42. STEP measures mean lateral displacement at the last frame on points valid at all five scales.
\begin{table*}[t]\centering\footnotesize
\caption{Near-tool tissue displacement (mm) under graded UCSD pulls. Spearman correlation is computed per scene; only points valid at every pull level are used.}\label{tab:suppl_dose_table}
\fittable{%
\begin{tabular}{@{}lccccccc@{}}
\toprule
 & $s=0$ & $0.5$ & $1$ & $1.5$ & $2$ & Spearman $\rho$ & perfect order \\
\midrule
\cosmosh & 2.18 & 2.25 & 2.40 & 2.49 & 2.73 & $0.52\pm0.10$ & $8/30$ \\
Fine-tuned baseline & \textbf{0.19} & 0.57 & 1.02 & 1.43 & 1.77 & $0.87\pm0.09$ & $23/26$ \\
+ failure data & 0.22 & 0.66 & 1.20 & 1.64 & 1.96 & $0.96\pm0.03$ & $\mathbf{26/28}$ \\
\svs & 0.20 & 0.58 & 1.08 & 1.48 & 1.77 & $0.93\pm0.04$ & $25/29$ \\
\paper & 0.20 & 0.61 & 1.19 & 1.68 & 2.16 & $\mathbf{0.98}\pm0.01$ & $25/29$ \\
\bottomrule
\end{tabular}}

\end{table*}
We average scene-wise Spearman correlations, omitting scenes with fewer than 10 valid points across the five scales ($1$--$4$ per fine-tuned model). At the logged pull, the median displacement for fine-tuned models is $1.0$--$1.1\times$ the real motion ($0.9$--$1.1$\,mm), compared with $2.1\times$ for \cosmosh. Even at $s=0$, \cosmosh moves the tissue $2.2$\,mm.

Fine-tuned models roughly double or triple tissue motion from $s=0.5$ to $s=2$, with the steepest response in \paper ($3.5\times$). Its rank correlation exceeds \cosmosh by $+0.44\pm0.10$ ($20/29$ scenes), and \svs exceeds it by $+0.42\pm0.09$. Differences among fine-tuned models are within uncertainty: \paper minus baseline $+0.12\pm0.08$, \svs minus control $-0.04\pm0.03$, and control minus baseline $+0.10\pm0.08$. Fine-tuning on UCSD accounts for most of the graded response.

\phantomsection
\noindent\textbf{Successful commands on missed-grasp scenes.} \label{sec:suppl_failure_to_success} We apply successful-grasp commands to 30 real missed-grasp scenes (two sampler seeds, per-dataset models). Across three readers, failure-balanced LoRA produces retraction in $48$--$55\%$ of scenes, versus $2$--$15\%$ for success-only training, $7$--$17\%$ for \cosmosh, and $0$--$4\%$ from re-seeding alone. \svpd reaches $37$--$45\%$. Failure data helps change the outcome in either direction. LoRA follows this jaw edit more closely than full fine-tuning, with little change from adding stop pairs.

\subsection{Exact-outcome tests in simulation}
\label{sec:suppl_exact_simulation}

\phantomsection
\noindent\textbf{Failure data in SurRoL.} \label{sec:suppl_surrol} In NeedlePick~\cite{xu2021surrol}, matched LoRA models train on equal-sized datasets: demonstrations only or a mixture with $39\%$ success. Each ranks 12 scripted policies across 24 scenes. With failures, correlation rises from $0.61$ to $0.85$ for the learned reader and $0.41$ to $0.87$ for the other reader. False success falls from $0.33$ to $0.010$ and from $0.58$ to $0.04$, respectively, across four always-failing policies (no closure, mid-release, short lift, and stop after grasp, 96 episodes total). The reach-and-jaw rule gives a correlation of $0.854$. Adding re-referencing and stop pairs reduces outcome flips under re-seeding from $0.25$ to $0.09$ and tool error from $9.3$ to $3.8$\,px.

\phantomsection
\noindent\textbf{Replay and consequence accuracy in SurRoL.} \label{sec:suppl_surrol_cap} We compare failure-balanced models with and without the three replay-pair types. Both train for 4k steps with identical windows, noise, and GPU type. Executed edits of the oracle commands provide outcome references for 24 scenes.

Replay improves tool tracking on stops from rest, fast grasps, and round trips (Tab.~\ref{tab:suppl_exact_outcomes}). Mid-episode stops drift $3.3\pm0.8$\,px more. At $2\times$, every executed grasp fails. Replay-trained videos lift the needle in $18/24$ scenes, compared with $1/24$ without replay. The edited target carries over the slower grasp's success.

Policy-ranking correlation falls from $0.87$ to $0.74$ ($-0.13\pm0.06$), and false success rises from $0.04$ to $0.10$. In this comparison, closer tool tracking accompanies worse outcome prediction. Each model uses one training run and one sampler seed.

The native-render comparisons use demonstrations only (W1), added failures (W2r), and added failures plus stop, speed, and reversal pairs (W3). Models within each experiment share training steps, seed, and GPU type. Executed interventions from 24 controlled states per environment supply exact outcomes.

\noindent\textbf{Contact release in SurRoL.} Failure data improves prediction when the needle stays after opening at grasp and when it drops after opening mid-lift. Across 48 clips, agreement increases by $0.75$, with 36 clips improving and none worsening (Tab.~\ref{tab:suppl_contact_release}).

\begin{table}[t]
\centering\footnotesize\setlength{\tabcolsep}{4pt}
\caption{\textbf{Exact contact-release outcomes in SurRoL.} Agreement with the simulator over 24 states per condition. W1 uses demonstrations only; W2r adds failure data.}
\label{tab:suppl_contact_release}
\begin{tabular*}{\columnwidth}{@{\extracolsep{\fill}}lcc@{}}
\toprule
Release and true outcome & W1 & W2r \\
\midrule
After grasp: needle stays & .13 & \textbf{1.00} \\
Mid-lift: needle drops & .21 & \textbf{.83} \\
\bottomrule
\end{tabular*}
\end{table}

\begin{table}[t]
\centering\footnotesize\setlength{\tabcolsep}{2.5pt}
\caption{\textbf{SurRoL: tool motion and false outcomes.} Errors are in pixels. No pairs is W2r; pairs is W3. Tool error improves in 24/24 stop, 20/24 fast, and 22/24 round-trip clips. The fast-grasp row counts predicted successes although all 24 executed grasps fail. Mid-stop gives the paired change.}
\label{tab:suppl_exact_outcomes}
\begin{tabular*}{\columnwidth}{@{\extracolsep{\fill}}lccc@{}}
\toprule
Reading & No pairs & Pairs & Change \\
\midrule
Stop-from-rest drift & 2.7 & \textbf{0.8} & $-1.9$ \\
Mid-episode stop drift & -- & -- & $+3.3\pm0.8$ \\
$2\times$ path error & 19.0 & \textbf{13.6} & $-5.4$ \\
Round-trip tool error & 30.9 & \textbf{8.6} & $-22.3\pm4.5$ \\
Fast-grasp false successes & \textbf{1/24} & 18/24 & +17/24 \\
\bottomrule
\end{tabular*}
\end{table}

\noindent\textbf{Deformable tissue in LapGym~\cite{scheikl2023lapgym}.} GraspLiftTouch uses finite-element gallbladder dynamics. We execute five edits from each of 24 states: zero from rest, stop after retraction, jaw opening during retraction, $2\times$ speed, and reversal. The pooled result uses these 120 clips per model. The 24 logged oracle replays are reported separately. Tool error is the mean pixel distance to the true tip over each clip (Tab.~\ref{tab:suppl_lapgym_exact_tools}).

\noindent\textbf{Uncertainty across states.} We average the five paired W3$-$W2r differences within state and compute a $t$ interval across 24 states. Tool error falls by $30.8$\,px (SE $1.44$, 95\% CI $[-33.8,-27.8]$), with all 24 state means and 106/120 clips improving. The other 14 clips worsen. A clip-level calculation that assumes independence gives SE $3.0$ and CI $[-36.7,-24.9]$. Both intervals are conditional on one training run per model.

Four command-specific intervals exclude zero. Early release has a wider interval ($-6.5\,[-14.7,+1.7]$\,px, 13/24 improved). W3$-$W1 averages $-31.7$\,px ($[-34.0,-29.3]$ across states, 24/24 improved). The clip-level estimates are $-31.7\pm2.6$\,px for W3$-$W1 ($[-36.8,-26.6]$, 104/120 improved) and $-0.9\pm1.9$\,px for W2r$-$W1 ($[-4.7,+2.9]$, 53/120 improved).

\begin{table*}[t]
\centering\footnotesize\setlength{\tabcolsep}{4pt}
\caption{\textbf{Tool-tip error against executed LapGym outcomes} (px, $\downarrow$; 24 states/command). W1/W2r/W3: demonstrations, added failures, added pairs. Differences are W3$-$W2r with paired $t$ CIs. The primary pooled CI averages commands within state; the clip-level CI assumes independence. Logged replay is excluded; dashes: unreported.}
\label{tab:suppl_lapgym_exact_tools}
\fittable{%
\begin{tabular}{@{}lrrrccc@{}}
\toprule
Command & W1 & W2r & W3 & Difference $\pm$ SE & 95\% CI & Better/$n$ \\
\midrule
Zero from rest & 73.5 & 95.5 & \textbf{5.7} & $-89.9\pm1.2$ & $[-92.3,-87.4]$ & 24/24 \\
Stop after retraction & 29.4 & 32.0 & \textbf{11.7} & $-20.2\pm2.3$ & $[-25.0,-15.5]$ & 23/24 \\
Early release & 39.5 & 40.6 & \textbf{34.1} & $-6.5\pm4.0$ & $[-14.7,+1.7]$ & 13/24 \\
$2\times$ speed & 28.6 & 21.9 & \textbf{11.6} & $-10.3\pm1.7$ & $[-13.8,-6.9]$ & 22/24 \\
Reversal & 67.6 & 44.1 & \textbf{17.1} & $-27.0\pm1.4$ & $[-29.9,-24.0]$ & 24/24 \\
\midrule
All five, clip level & -- & -- & -- & $-30.8\pm3.0$ & $[-36.7,-24.9]$ & 106/120 \\
All five, state level & -- & -- & -- & $-30.8\pm1.44$ & $[-33.8,-27.8]$ & 24/24 \\
\midrule
Logged replay (not pooled) & 29.1 & 31.0 & \textbf{23.1} & $-7.9\pm4.6$ & -- & 14/24 \\
\bottomrule
\end{tabular}}
\end{table*}

W3 returns tissue in all 24 reversal scenes, retracing $53$\,px on average against $57$\,px in the simulator. It also matches all 24 successful $2\times$ lifts. W2r renders a missed grasp in all fast lifts. Under a zero command, adding failures raises tissue-still agreement from $13/24$ to $24/24$ ($+0.46$) and gallbladder IoU by $+0.31$ (Tab.~\ref{tab:suppl_lapgym_exact_tissue}).

\begin{table*}[t]
\centering\footnotesize\setlength{\tabcolsep}{6pt}
\caption{\textbf{Exact tissue outcomes in LapGym.} Counts over 24 states. W1: demonstrations; W2r: added failures; W3: added failures and replay pairs. A dash denotes an unreported cell. These native-render tests are separate from the appearance-transferred policy evaluation in Sec.~\ref{sec:suppl_sim_transfer}.}
\label{tab:suppl_lapgym_exact_tissue}
\begin{tabular*}{\textwidth}{@{\extracolsep{\fill}}lcccc@{}}
\toprule
Outcome & W1 & W2r & W3 & Executed truth \\
\midrule
Tissue returns after reversal & 0/24 & 0/24 & \textbf{24/24} & 24/24 \\
Successful $2\times$ retraction & -- & 0/24 & \textbf{24/24} & 24/24 \\
Tissue stays still under zero command & 13/24 & \textbf{24/24} & \textbf{24/24} & 24/24 \\
\bottomrule
\end{tabular*}
\end{table*}

The native-render tissue tests cover reversal, fast lifts, and stopping from rest. Recoil after early release and relaxation after a stop remain open.

\subsection{Additional real-video controls}

\phantomsection
\noindent\textbf{Early release followed by a stop.} \label{sec:suppl_relstop} We open the jaw and immediately stop the tool in 15 UCSD episodes. \svs and its control move $0.6$ and $1.8$\,px after release, with ring displacement of $+0.05$ and $-0.01$\,mm. In 11 real slipped grasps, recoil is $1.7\pm0.2$\,mm. The main-paper decoupling score measures whether tissue stops following the tool after the jaws open.

\noindent\textbf{Anchoring individual arms.} The whole-frame average of the per-arm gates also damps the free arm. In an exploratory variant, dilated, smoothed masks of the first-frame tools localize the gate:
$W(u)=\mathrm{clip}(w_1W_1(u)+w_2W_2(u),0,\alpha)$.
Across three datasets, held-arm motion falls from $0.521$ without anchoring to $0.438$. Free-arm motion stays at $0.870$ of logged motion. This variant uses annotated masks.

\begin{table*}[t]
\centering
\footnotesize
\setlength{\tabcolsep}{3.4pt}
\caption{\textbf{All models decoded alike.} Identical deadband anchoring for zero commands and three-rollout \textsc{ETFA} for logged rollouts. Left: stop ratio; right: moving-pixel L1 ($\downarrow$). Contrasts: \svs{}+ minus decoded failure-data control (mean $\pm$ SE; counts: lower episodes). On UCSD, \cosmosh and the per-dataset control have one logged seed.}
\label{tab:suppl_matched}
\fittable{%
\begin{tabular}{@{}l ccccc c c ccc@{}}
\toprule
& \multicolumn{6}{c}{Stop ratio under $a=0$, all decoded $\downarrow$} && \multicolumn{3}{c}{Moving-pixel L1, decoded $\downarrow$} \\
\cmidrule(r){2-7}\cmidrule(l){9-11}
Dataset ($N$) & \cosmosh{}+ & Ctrl+ & SV-PD+ & Ctrl (fail.)+ & SV-s+ & SV-s+ $-$ ctrl (fail.)+ && Ctrl (fail.)+ & SV-s+ & SV-s+ $-$ ctrl (fail.)+ \\
\midrule
\textsc{Nephfat} (20) & 0.402 & 0.785 & 0.317 & 0.804 & \textbf{0.296} & $-0.508\pm0.037$ (20/20) && 0.193 & \textbf{0.182} & $-0.0108\pm0.0029$ (16/20) \\
\textsc{Turin} (24) & 0.424 & 0.329 & 0.225 & 0.307 & \textbf{0.224} & $-0.084\pm0.013$ (24/24) && 0.181 & \textbf{0.180} & $-0.0004\pm0.0009$ (14/24) \\
\textsc{Obuda} (12) & 0.416 & 0.412 & \textbf{0.320} & 0.445 & 0.336 & $-0.109\pm0.011$ (12/12) && 0.191 & \textbf{0.190} & $-0.0010\pm0.0025$ (8/12) \\
\textsc{MIRACLE} (8) & 0.407 & 0.320 & \textbf{0.243} & 0.318 & 0.255 & $-0.064\pm0.015$ (8/8) && \textbf{0.140} & 0.143 & $+0.0032\pm0.0034$ (2/8) \\
UCSD (30/120) & 0.727 & 0.547 & 0.529 & 0.568 & \textbf{0.516} & $-0.053\pm0.010$ (27/30) && \textbf{0.250} & 0.252 & $+0.0016\pm0.0013$ (55/120) \\
\bottomrule
\end{tabular}}

\vspace{-0.6em}
\end{table*}

\noindent\textbf{\textsc{MIRACLE} action guidance.} With in-solver guidance ($w=0.5$ on the difference between commanded and zero-command velocities) and \paper{}+ decoding, logged motion is $1.0036\pm0.0351$ of real motion and the stop ratio is $0.2254\pm0.0297$ ($8/8$ episodes). L1 is $0.1401$ versus $0.1307$ for the decoded control. This setting was tested on \textsc{MIRACLE} only.
\begin{table}[t]
\centering
\footnotesize
\setlength{\tabcolsep}{2.2pt}
\caption{\textbf{Training and decoding configurations.} Alternative models/decodings, not cumulative steps. Stop/freeze: whole-frame motion ratios; L1: moving pixels; Chamfer: px; 3-D: moving-region AbsRel (all $\downarrow$). Freeze uses \texttt{freeze1}/\texttt{freeze2}. Nephfat: $N=20$; averages use dataset counts shown in the table. Dashes: unverified.}
\label{tab:suppl_pillar_ablation}
\resizebox{\columnwidth}{!}{%
\begin{tabular}{@{}l ccccc@{}}
\toprule
Configuration & Stop$\downarrow$ & Freeze$\downarrow$ & Mov.\ L1$\downarrow$ & Chamf.$\downarrow$ & 3-D$\downarrow$ \\
\midrule
\multicolumn{6}{@{}l}{\textsc{Nephfat} ($N=20$)} \\
\cosmosh & 0.504 & 0.843 & 0.297 & 5.96 & 0.211 \\
Per-dataset control (stored commands) & 0.994 & 0.982 & 0.217 & 3.66 & 0.105 \\
Re-referencing only (no CAPs) & 0.543 & 0.801 & 0.212 & \textbf{3.36} & -- \\
\svpd (re-referencing + CAPs) & 0.390 & 0.771 & 0.218 & 3.53 & 0.103 \\
SV-s (joint model) & 0.358 & 0.758 & 0.212 & 3.38 & 0.097 \\
SV-s + scalar deadband anchoring (1 rollout) & \textbf{0.260} & 0.745 & 0.212 & 3.37 & -- \\
SV-s + per-arm-averaged anchoring (\textsc{SK-BAM}, 1 rollout) & 0.263 & \textbf{0.690} & 0.211 & 3.37 & -- \\
SV-s+ (anchoring + 3-rollout \textsc{ETFA}; 3-D: 3-rollout consensus) & 0.296$^{a}$ & -- & \textbf{0.182} & 3.37 & \textbf{0.080} \\
Ctrl (fail.)+ (decoded alike) & 0.804$^{a}$ & -- & 0.193 & -- & 0.088 \\
\midrule
\multicolumn{6}{@{}l}{\emph{Average (5 datasets; Chamfer 4, Freeze 3: Nephfat, Obuda, MIRACLE)}} \\
\cosmosh & 0.607 & 0.840 & 0.296 & 9.93 & 0.304 \\
Ctrl (fail.) & 0.612 & 0.788$^{c}$ & 0.210 & 6.14 & 0.190 \\
\svpd & 0.405 & 0.750 & 0.207 & 6.31 & \textbf{0.186} \\
\svs & 0.402 & 0.753 & 0.210 & 6.00 & 0.190 \\
SV-s + per-arm-averaged anchoring (1 rollout) & -- & \textbf{0.676} & -- & -- & -- \\
SV-s+ & \textbf{0.325} & -- & \textbf{0.190} & \textbf{5.99} & 0.151$^{b}$ \\
Ctrl (fail.)+ (decoded alike) & 0.488 & -- & 0.191 & -- & \textbf{0.149}$^{b}$ \\
\bottomrule
\end{tabular}%
}
\par\vspace{2pt}
{\footnotesize Only Ctrl (fail.)+ uses control decoding in this table. See Tabs.~\ref{tab:suppl_matched} and~\ref{tab:suppl_gmmbr} for matched decoding. Whole-frame anchoring damps both arms during a single-arm hold. $^{a}$The ratio divides anchored stop motion by undecoded logged motion. The one-rollout anchoring rows also anchor the logged rollout. $^{b}$Four datasets, excluding UCSD. $^{c}$The failure-data control uses stored holds on \textsc{Nephfat} and \textsc{Obuda}. Re-referenced holds give $0.999$ on \textsc{Nephfat} and a mean of $0.842$. On \textsc{Nephfat}, \cosmosh and the per-dataset control use re-referenced holds.}
\vspace{-0.6em}
\end{table}

\begin{table*}[t]
\centering
\footnotesize
\setlength{\tabcolsep}{2.9pt}
\caption{\textbf{Depth readout and near-tool tissue stop.} Left: learned depth AbsRel to \vggt~\cite{wang2026vggtomega} ($\downarrow$), using 1/3 rollouts for both SV-s (\svs) and its failure-data control. Right: STEP stop ratio ($\downarrow$; within 20\,mm of the jaw, seed 42). Drm/EGS/CH: \dreams/\egswm/\cosmosh. Depth counts: Turin 17, MIRACLE 7 (at least 49 frames).}
\label{tab:geo}
\setlength{\tabcolsep}{2.4pt}
\fittable{%
\begin{tabular}{@{}l ccc cccc c ccc cc@{}}
\toprule
& \multicolumn{7}{c}{3-D readout error (AbsRel) $\downarrow$} && \multicolumn{5}{c}{Near-tool tissue stop $\downarrow$} \\
\cmidrule{2-8}\cmidrule{10-14}
& Drm & EGS & CH & Ctrl$_1$ & SV-s$_1$ & Ctrl$_3$ & SV-s$_3$ && Drm & EGS & CH & Ctrl & SV-s \\
\midrule
\textsc{Neph.} & .230 & .257 & .211 & .108 & .100 & .088 & \textbf{.080} && .29 & .85 & .20 & .94 & \textbf{.16} \\
\textsc{Turin} & .370 & .455 & .355 & .265 & .278 & \textbf{.221} & .229 && .47 & .91 & .66 & .36 & \textbf{.23} \\
\textsc{Obuda} & .375 & .394 & .346 & .206 & .209 & \textbf{.165} & .170 && .23 & .81 & .24 & .19 & \textbf{.10} \\
\textsc{MIRA.} & .355 & .379 & .305 & .138 & .141 & \textbf{.124} & .126 && \textbf{.46}$^{*}$ & .94 & .72 & .84 & .65 \\
\textsc{UCSD}  & .471 & .480 & .301 & .231 & \textbf{.221} & -- & -- && .87 & .98 & -- & .84 & \textbf{.42} \\
\bottomrule
\end{tabular}}

\par\vspace{2pt}
{\footnotesize Three-rollout values use a separate recomputation with uniform disparity consensus (Eq.~\ref{eq:gmmbr}, $w_s=1$), which also yields slightly different one-rollout values (Tab.~\ref{tab:suppl_gmmbr}). UCSD controls have single rollouts only. $^{*}$On \textsc{MIRACLE}, logged \dreams near-tool motion is $5.5\times$ real motion, raising the stop-ratio denominator. STEP counts: \dreams 22 Turin and 10 Obuda, \egswm 14 Turin. UCSD depth error for \dreams/\egswm uses 51 of 120 episodes.}
\vspace{-0.6em}
\end{table*}

\noindent\textbf{Depth consensus across models.} Uniform disparity consensus lowers error by 14--22\% for every model, including controls (Tab.~\ref{tab:suppl_gmmbr}). Learned weights give no further mean gain. The decoded failure-data control has lower error than decoded \svs on three of four datasets. The configurations in Tab.~\ref{tab:suppl_pillar_ablation} share one depth-readout recomputation.

\begin{table*}[t]
\centering
\footnotesize
\setlength{\tabcolsep}{4pt}
\caption{\textbf{3-D readout with one and three rollouts, models and controls decoded alike} (moving-region AbsRel $\downarrow$; one recomputation, median-scaled; uniform disparity consensus, Eq.~\ref{eq:gmmbr} with $w_s=1$). UCSD is omitted because the controls have only one rendered seed there.}
\label{tab:suppl_gmmbr}
\fittable{%
\begin{tabular}{@{}l cccc c@{}}
\toprule
Model (rollouts) & \textsc{Nephfat} (20) & \textsc{Turin} (17) & \textsc{Obuda} (12) & \textsc{MIRACLE} (7) & Mean \\
\midrule
Per-dataset control (1) & 0.1048 & 0.2594 & 0.2301 & 0.1304 & 0.1812 \\
Per-dataset control (3) & 0.0894 & \textbf{0.2196} & 0.1714 & \textbf{0.1083} & \textbf{0.1472} \\
\svpd (1) & 0.1030 & 0.2710 & 0.2437 & 0.1461 & 0.1910 \\
\svpd (3) & 0.0836 & 0.2248 & 0.1855 & 0.1165 & 0.1526 \\
+ failure data (1) & 0.1046 & 0.2561 & 0.2057 & 0.1499 & 0.1791 \\
+ failure data (3) & 0.0876 & 0.2213 & \textbf{0.1645} & 0.1241 & 0.1494 \\
SV-s (1) & 0.0969 & 0.2674 & 0.2177 & 0.1465 & 0.1821 \\
SV-s (3) & \textbf{0.0801} & 0.2286 & 0.1696 & 0.1263 & 0.1512 \\
\midrule
\multicolumn{6}{@{}l}{\emph{Aggregation ablation on SV-s (3 rollouts)}} \\
\quad pixel-averaged frames into the bridge & -- & -- & -- & 0.2296 & -- \\
\quad arithmetic mean of depths & 0.0891 & 0.2514 & 0.1896 & 0.1316 & 0.1654 \\
\quad median & 0.0874 & 0.2638 & 0.1890 & 0.1320 & 0.1681 \\
\quad harmonic mean & 0.0837 & 0.2352 & 0.1773 & 0.1286 & 0.1562 \\
\quad Eq.~\ref{eq:gmmbr}, uniform weights & \textbf{0.0801} & \textbf{0.2286} & \textbf{0.1696} & 0.1263 & \textbf{0.1512} \\
\quad Eq.~\ref{eq:gmmbr}, Joint7 weights & 0.0808 & 0.2397 & 0.1736 & 0.1256 & 0.1549 \\
\quad Eq.~\ref{eq:gmmbr}, Joint7 weights + background damping & 0.0808 & 0.2406 & 0.1744 & \textbf{0.1245} & 0.1551 \\
\bottomrule
\end{tabular}}

\vspace{-0.6em}
\end{table*}

\section{Training ablations}
\label{sec:suppl_ablation}
\begin{table}[ht]
\centering
\footnotesize
\setlength{\tabcolsep}{2.5pt}
\caption{\textbf{\textsc{Nephfat} $2\times2$ ablation of the method} (one model per cell, same data, steps, seed and GPU type; 20 test episodes). Whole-frame stop: motion under $a=0$ relative to the logged rollout ($\downarrow$). Instrument stop: tracked tool-centroid motion under $a=0$ ($\downarrow$). L1: logged moving-pixel L1, 3 seeds ($\downarrow$).}
\label{tab:suppl_ablation}
\fittable{%
\begin{tabular}{@{}l ccc@{}}
\toprule
Training & Stop$\downarrow$ & Instr.$\downarrow$ & L1$\downarrow$ \\
\midrule
Stored actions, no CAPs & 0.994$^{a}$ & 0.97 & 0.217 \\
Re-referencing only & 0.543 & 0.24 & \textbf{0.212} \\
CAPs only (stored actions) & 0.393 & \textbf{0.22} & 0.223 \\
Re-referencing + CAPs (SV-PD) & \textbf{0.390} & \textbf{0.22} & 0.218 \\
\bottomrule
\end{tabular}}

\par\vspace{2pt}
{\footnotesize $^{a}$Under stored actions a zero command is not a hold: the stored commands carry a $\sim$1\,mm setpoint offset at rest, which canonicalization removes.}
\end{table}

On \textsc{Nephfat}, chunk-relative commands remove the rest offset (tool-centroid stop ratio $0.24$). Adding CAPs lowers whole-frame stop motion from 0.54 to 0.39 ($-0.15\pm0.02$, $19/20$ episodes), with a $+0.006\pm0.002$ increase in moving-pixel L1. Tool stop ($-0.01\pm0.03$), single-arm hold ($+0.02\pm0.04$), and reversal direction ($+1.16$ vs.\ $+1.17$) change little. On UCSD, removing re-referencing from the full method gives uncertain changes in stop motion ($-0.013$) and early release ($+0.78\pm0.39$\,mm).

\noindent\textbf{Joint-model factorial.} Stop pairs alone reproduce the full method's initial and mid-clip stop gains on all five datasets. Re-referencing mainly removes \textsc{Nephfat}'s rest offset. STEP tissue tracks show the same pattern (Tab.~\ref{tab:suppl_joint2x2}). On \textsc{MIRACLE}, the L1 increase is $0.0047\pm0.0023$ with pairs alone and $0.0022\pm0.0018$ with both changes. Without geometry input, UCSD outcomes are similar and depth error changes by less than the $0.016$ tolerance on both stereo datasets.

\noindent\textbf{Base-frame and tool-frame commands.} With matched training, expressing positions in the initial tool frame retains the stop gain ($93/94$ episodes) but raises L1 by $0.007$--$0.035$, above the $0.004$ tolerance on every dataset. We subtract the chunk-start pose in the base frame.

\noindent\textbf{Relabelling quiet chunks.} We label recorded chunks as holds when translation is below $0.5$\,mm, rotation below $2^\circ$, and jaw change below $0.05$. This gives similar stopping to re-referencing alone. Compared with frozen stop targets, relabelling leaves more motion in $93/94$ initial stops and all 86 mid-clip stops. Adding relabelling and mid-clip pairs to the full model changes stop ratios by at most $0.055$.

\phantomsection
\noindent\textbf{Speed and reversal pairs.} \label{sec:suppl_cap_types} Starting with \svs without geometry, we add speed pairs ($p=0.10$), reversal pairs ($p=0.10$), or both, with stop pairs fixed at $p=0.15$. Reversal windows exclude jaw events and failures. \textsc{Turin} lacks a jaw channel and supplies no reversal windows. Data, steps, seed, and hardware are matched.

Whole-frame speed errors at $2\times$ and $0.6\times$ are already small for the controls, and the speed pairs show no consistent gain. Reversal scores improve in a few comparisons, including some without reversal pairs. From the first frame, reversal effects are comparable to seed variation (Tab.~\ref{tab:suppl_cap_types}).

Stop changes stay within $0.055$. Speed pairs raise logged L1 beyond $0.004$ on \textsc{MIRACLE} ($+0.0075\pm0.0027$), reversal pairs do so on \textsc{Nephfat} ($+0.0057\pm0.0031$), and the combination does so on both. Later tool-level readers show clearer gains for each edited command.

\begin{table*}[t]
\centering
\footnotesize
\setlength{\tabcolsep}{1.3pt}
\caption{\textbf{Speed/reversal pairs: whole-frame tests.} First row: absolute \svs without geometry; others: paired changes $\pm$ SE. Speed: $2\times$ log-speed error ($\downarrow$); reverse: cosine path agreement with the reversed command minus static-copy agreement ($\uparrow$). $^{\dagger}$Registered gain. Turin has no reversal pairs.}
\label{tab:suppl_cap_types}
\fittable{%
\begin{tabular}{@{}l cc cc cc cc cc@{}}
\toprule
& \multicolumn{2}{c}{\textsc{Nephfat}} & \multicolumn{2}{c}{\textsc{Turin}} & \multicolumn{2}{c}{\textsc{Obuda}} & \multicolumn{2}{c}{\textsc{MIRACLE}} & \multicolumn{2}{c}{UCSD} \\
\cmidrule(lr){2-3}\cmidrule(lr){4-5}\cmidrule(lr){6-7}\cmidrule(lr){8-9}\cmidrule(l){10-11}
Added pairs & $2\times\downarrow$ & Rev.$\uparrow$ & $2\times\downarrow$ & Rev.$\uparrow$ & $2\times\downarrow$ & Rev.$\uparrow$ & $2\times\downarrow$ & Rev.$\uparrow$ & $2\times\downarrow$ & Rev.$\uparrow$ \\
\midrule
None (absolute) & $0.095$ & $+0.384$ & $0.100$ & $+0.684$ & $\mathbf{0.072}$ & $-0.178$ & $\mathbf{0.063}$ & $+0.388$ & $0.106$ & $+0.713$ \\
\midrule
$2\times$ & $+.000{\scriptstyle\pm.010}$ & $-.019{\scriptstyle\pm.053}$ & $-.005{\scriptstyle\pm.011}$ & $\mathbf{+.059}{\scriptstyle\pm.035}$ & $+.011{\scriptstyle\pm.019}$ & $+.083{\scriptstyle\pm.049}$ & $+.001{\scriptstyle\pm.008}$ & $+.056{\scriptstyle\pm.073}$ & $+.002{\scriptstyle\pm.006}$ & $+.114{\scriptstyle\pm.068}$ \\
Reversal & $-.006{\scriptstyle\pm.007}$ & $-.023{\scriptstyle\pm.106}$ & $+.006{\scriptstyle\pm.009}$ & $+.018{\scriptstyle\pm.040}$ & $+.007{\scriptstyle\pm.024}$ & $\mathbf{+.138}{\scriptstyle\pm.054}^{\dagger}$ & $+.026{\scriptstyle\pm.017}$ & $\mathbf{+.115}{\scriptstyle\pm.065}$ & $+.014{\scriptstyle\pm.007}$ & $\mathbf{+.138}{\scriptstyle\pm.074}$ \\
Both (\paper) & $\mathbf{-.009}{\scriptstyle\pm.010}$ & $\mathbf{+.005}{\scriptstyle\pm.039}$ & $\mathbf{-.018}{\scriptstyle\pm.011}$ & $+.041{\scriptstyle\pm.019}$ & $+.018{\scriptstyle\pm.024}$ & $+.132{\scriptstyle\pm.104}$ & $\mathbf{+.000}{\scriptstyle\pm.014}$ & $+.105{\scriptstyle\pm.074}$ & $\mathbf{-.002}{\scriptstyle\pm.005}$ & $+.136{\scriptstyle\pm.065}^{\dagger}$ \\
\bottomrule
\end{tabular}}

\vspace{-0.6em}
\end{table*}

\subsection{Faster commands}

\phantomsection
\noindent\textbf{Reach and path error.} \label{sec:suppl_reach} We fit the fraction of the time-subsampled real tip displacement covered by the generated trajectory (Eq.~\ref{eq:tool_fraction}). A value of 1 indicates full reach and 0 indicates no movement. We also measure path error in pixels and require real travel above 20\,px. The $3\times$ and $4\times$ tests use speeds absent from the logs and the $2\times$ pairs (two sampler seeds per episode, Tab.~\ref{tab:suppl_reach}). We defined this reader after training and before measurement.

\emph{UCSD.} The two speed-pair models reach $0.78$ at $3\times$ and $0.82$--$0.84$ at $4\times$. The other models reach $0.66$--$0.70$ and $0.70$--$0.72$, respectively. Relative to the failure-data control, the speed-only model gains $+0.11\pm0.02$ at $3\times$ ($23/29$) and $+0.10\pm0.03$ at $4\times$ ($27/29$). Relative to the model without the extra pairs, the gain is $+0.09\pm0.02$ at both speeds ($25/29$). The effect is positive in both sampler seeds ($+0.05$ to $+0.15$) and larger than \svs training-seed differences ($-0.05\pm0.03$ and $+0.04\pm0.02$). \paper gains $+0.10$ to $+0.12$ over either reference.

At $2\times$, all five models reach $0.77$--$0.82$ (one sampler seed). Speed pairs help retain that reach at higher speeds. Mean path error also falls ($-7.2\pm2.5$ and $-7.4\pm2.6$\,px against the control), with more variation across sampler seeds ($-13.5$ and $-1.2$\,px at $4\times$).

\emph{Near-tool tissue.}\label{sec:suppl_step3d} STEP tracks points within 20\,mm of the real jaw path in 30 UCSD episodes (seed 42). At $3\times$/$4\times$, tissue displacement relative to the real faster clip is $0.82$/$0.74$ for the control and $1.00$/$0.96$ with speed pairs ($+0.18\pm0.04$, $+0.22\pm0.06$). The variant trained with $2$--$4\times$ pairs reaches $1.07$/$0.98$.

Most $4\times$ clips last 13 frames, with a median real endpoint displacement of $0.12$\,mm. At the return turnaround, real tissue displacement is about $0.10$\,mm, close to tracker drift. Tissue return remains unresolved.

\emph{Other datasets.} Outside UCSD, no path-error difference against the failure-data control exceeds two SEs. Reach increases on \textsc{Obuda} against the model without the extra pairs ($+0.14\pm0.06$, $+0.12\pm0.09$), which starts below the control. It also increases on \textsc{MIRACLE} at $4\times$ ($+0.11\pm0.05$, $5/6$). Neither dataset shows lower path error in these comparisons.

\emph{Baseline reach.} The control already reaches $0.74$--$0.76$ on \textsc{Obuda}. The $0.52$--$0.74$ range on \textsc{Nephfat}, \textsc{Turin}, and \textsc{MIRACLE} leaves room for gains comparable to UCSD.

\emph{Reader resolution.} Against an independent real tip track, errors are $6$--$8$\,px on UCSD and \textsc{Turin}, $14$--$16$\,px on \textsc{Nephfat}, $22$--$24$\,px on \textsc{MIRACLE}, and $33$--$35$\,px on \textsc{Obuda}. A $0.1$ reach gain represents about $12$\,px on UCSD (median travel $111$--$118$\,px). The corresponding $6$--$11$\,px shifts on \textsc{Nephfat}, \textsc{Obuda}, and \textsc{MIRACLE} are below the reader error, with $6$--$18$ eligible episodes.

\emph{Motion and training data.} The UCSD tip travels above $100$\,px in $83$--$90\%$ of episodes under a static camera. The other datasets are bimanual, with medians of $58$--$106$\,px and no paths above $100$\,px on \textsc{MIRACLE}. On paths above $100$\,px, speed-pair models lower UCSD error by $6.0\pm1.7$\,px and give an uncertain $+1.1\pm1.8$\,px change elsewhere (78 and 62 episode-speed cases at $2$--$4\times$, one sampler seed).

UCSD contributes 517 distinct episodes of one repeated manoeuvre. \textsc{Nephfat}, \textsc{Turin}, \textsc{Obuda}, and \textsc{MIRACLE} contribute 114, 144, 143, and 11 episodes, respectively, with more varied motions. Speed pairs replace the same share of windows per dataset. \textsc{Turin} has similar reader accuracy to UCSD and still shows little reach change ($-0.01\pm0.02$, $0.00\pm0.04$). Motion type and training exposure are both plausible explanations.

The registered $4\times$ path-error test required improvement against both references on three datasets. The criterion is met only against the failure-data control on UCSD (against the model without the extra pairs: $-3.3\pm1.5$\,px, with a $3.9$\,px training-seed difference). These variant comparisons use training seed 0. See main Tab.~\ref*{tab:ablation} for the two-seed ladder.

\begin{table*}[t]
\centering
\footnotesize
\setlength{\tabcolsep}{1.6pt}
\caption{\textbf{Tool reach at unseen $3\times/4\times$ speeds.} Two sampler seeds/episode. Top: real-displacement fraction ($\uparrow$; 1 = full reach); bottom: path error (px, $\downarrow$). Paired rows: mean $\pm$ SE; last row: \svs training-seed difference. $n$: reach counts; path-error exceptions: Nephfat $4\times$, 15; Obuda $3\times$, 12. $^{\ddagger}$One episode has a failed tip track in one sampler seed (reach 5.3).}
\label{tab:suppl_reach}
\fittable{%
\begin{tabular}{@{}l cc cc cc cc cc@{}}
\toprule
& \multicolumn{2}{c}{\textsc{Nephfat}} & \multicolumn{2}{c}{\textsc{Turin}} & \multicolumn{2}{c}{\textsc{Obuda}} & \multicolumn{2}{c}{\textsc{MIRACLE}} & \multicolumn{2}{c}{UCSD} \\
\cmidrule(lr){2-3}\cmidrule(lr){4-5}\cmidrule(lr){6-7}\cmidrule(lr){8-9}\cmidrule(l){10-11}
& $3\times$ & $4\times$ & $3\times$ & $4\times$ & $3\times$ & $4\times$ & $3\times$ & $4\times$ & $3\times$ & $4\times$ \\
\midrule
$n$ & 18 & 14 & 21 & 16 & 10 & 12 & 7 & 6 & 29 & 29 \\
\midrule
\multicolumn{11}{@{}l}{\emph{Reach fraction} ($\uparrow$)} \\
+ failure data & $0.72$ & $0.57$ & $0.66$ & $\mathbf{0.59}$ & $0.76$ & $0.74$ & $0.64$ & $0.73$ & $0.66$ & $0.71$ \\
\svs & $0.70$ & $0.52$ & $\mathbf{0.68}$ & $0.58$ & $0.71$ & $0.76$ & $0.72$ & $0.73$ & $0.70$ & $0.70$ \\
\svs w/o geometry & $0.74$ & $\mathbf{0.62}$ & $0.66$ & $0.55$ & $0.64$ & $0.68$ & $0.69$ & $0.67$ & $0.68$ & $0.72$ \\
\quad + speed pairs & $0.73$ & $0.54$ & $0.66$ & $\mathbf{0.59}$ & $0.78$ & $0.81$ & $\mathbf{1.08}^{\ddagger}$ & $0.84$ & $\mathbf{0.78}$ & $0.82$ \\
\quad + speed, reversal pairs (\paper) & $\mathbf{0.79}$ & $0.58$ & $0.62$ & $0.57$ & $\mathbf{0.79}$ & $\mathbf{0.86}$ & $0.71$ & $\mathbf{0.85}$ & $\mathbf{0.78}$ & $\mathbf{0.84}$ \\
\addlinespace[2pt]
Speed pairs $-$ control & $.00{\scriptstyle\pm.04}$ & $-.03{\scriptstyle\pm.05}$ & $-.01{\scriptstyle\pm.02}$ & $.00{\scriptstyle\pm.04}$ & $+.02{\scriptstyle\pm.06}$ & $+.06{\scriptstyle\pm.09}$ & $+.45{\scriptstyle\pm.34}^{\ddagger}$ & $+.11{\scriptstyle\pm.05}$ & $+.11{\scriptstyle\pm.02}$ & $+.10{\scriptstyle\pm.03}$ \\
Speed pairs $-$ w/o geometry & $-.01{\scriptstyle\pm.05}$ & $-.08{\scriptstyle\pm.06}$ & $-.01{\scriptstyle\pm.03}$ & $+.04{\scriptstyle\pm.05}$ & $+.14{\scriptstyle\pm.06}$ & $+.12{\scriptstyle\pm.09}$ & $+.40{\scriptstyle\pm.36}^{\ddagger}$ & $+.17{\scriptstyle\pm.08}$ & $+.09{\scriptstyle\pm.02}$ & $+.09{\scriptstyle\pm.02}$ \\
Training seeds of \svs & $+.02{\scriptstyle\pm.05}$ & $-.01{\scriptstyle\pm.04}$ & $-.06{\scriptstyle\pm.04}$ & $+.02{\scriptstyle\pm.03}$ & $-.02{\scriptstyle\pm.12}$ & $+.14{\scriptstyle\pm.06}$ & $-.03{\scriptstyle\pm.02}$ & $+.03{\scriptstyle\pm.06}$ & $-.05{\scriptstyle\pm.03}$ & $+.04{\scriptstyle\pm.02}$ \\
\midrule
\multicolumn{11}{@{}l}{\emph{Tip path error} (px, $\downarrow$)} \\
+ failure data & $23.0$ & $25.9$ & $28.1$ & $33.1$ & $36.2$ & $\mathbf{32.9}$ & $20.3$ & $22.6$ & $34.7$ & $33.2$ \\
\svs & $23.0$ & $26.2$ & $\mathbf{27.3}$ & $\mathbf{29.9}$ & $35.4$ & $34.8$ & $20.6$ & $26.5$ & $32.8$ & $32.5$ \\
\svs w/o geometry & $\mathbf{22.6}$ & $27.9$ & $27.5$ & $34.2$ & $\mathbf{34.2}$ & $35.3$ & $\mathbf{18.6}$ & $21.9$ & $33.8$ & $29.1$ \\
\quad + speed pairs & $24.5$ & $\mathbf{24.3}$ & $29.1$ & $31.0$ & $38.3$ & $37.3$ & $25.0$ & $23.8$ & $\mathbf{27.5}$ & $\mathbf{25.8}$ \\
\quad + speed, reversal pairs (\paper) & $22.9$ & $25.0$ & $29.4$ & $32.5$ & $39.4$ & $37.8$ & $18.7$ & $\mathbf{21.6}$ & $29.8$ & $27.5$ \\
\addlinespace[2pt]
Speed pairs $-$ control & $+1.5{\scriptstyle\pm1.2}$ & $-1.6{\scriptstyle\pm0.9}$ & $+1.0{\scriptstyle\pm1.0}$ & $-2.1{\scriptstyle\pm3.1}$ & $+2.1{\scriptstyle\pm3.8}$ & $+4.4{\scriptstyle\pm4.4}$ & $+4.7{\scriptstyle\pm7.5}$ & $+1.2{\scriptstyle\pm2.5}$ & $-7.2{\scriptstyle\pm2.5}$ & $-7.4{\scriptstyle\pm2.6}$ \\
Speed pairs $-$ w/o geometry & $+1.9{\scriptstyle\pm1.7}$ & $-3.6{\scriptstyle\pm1.6}$ & $+1.6{\scriptstyle\pm0.8}$ & $-3.2{\scriptstyle\pm2.7}$ & $+4.2{\scriptstyle\pm3.0}$ & $+1.9{\scriptstyle\pm3.0}$ & $+6.4{\scriptstyle\pm7.2}$ & $+1.9{\scriptstyle\pm2.5}$ & $-6.2{\scriptstyle\pm1.5}$ & $-3.3{\scriptstyle\pm1.5}$ \\
Training seeds of \svs & $+0.7{\scriptstyle\pm1.3}$ & $+1.6{\scriptstyle\pm1.8}$ & $+0.5{\scriptstyle\pm0.9}$ & $-0.3{\scriptstyle\pm1.4}$ & $-1.6{\scriptstyle\pm3.5}$ & $-2.8{\scriptstyle\pm2.6}$ & $-0.8{\scriptstyle\pm0.6}$ & $-4.3{\scriptstyle\pm5.5}$ & $+4.2{\scriptstyle\pm2.3}$ & $-3.9{\scriptstyle\pm1.4}$ \\
\bottomrule
\end{tabular}}

\vspace{-0.6em}
\end{table*}

\noindent\textbf{Stop-referenced guidance.} We sample with $\mathbf v_{\mathbf0}+w(\mathbf v_{\mathbf a}-\mathbf v_{\mathbf0})$, using $w=1.5$ and two model evaluations per step. The UCSD test covers the failure-data control, \svs without geometry, and the speed-pair model (29 episodes, two sampler seeds). Guidance improves all three. The guided speed-pair model reaches $0.87$/$0.89$ at $3\times$/$4\times$, versus $0.76$/$0.83$ for the guided control ($+0.11\pm0.02$, $+0.07\pm0.03$).

\noindent\textbf{Training with a range of speeds.} Two training seeds using $2$--$4\times$ pairs reach $0.81$/$0.83$ at $3\times$ and $0.85$/$0.91$ at $4\times$ on UCSD (two sampler seeds each). Both improve $4\times$ reach on \textsc{Obuda} and \textsc{MIRACLE}, with mixed results on \textsc{Turin} and \textsc{Nephfat}. Both reduce stop motion on every dataset. The first seed passes the stop rule on five datasets and the second on four. L1 stays within the fidelity tolerance on three to four datasets, with larger gaps on \textsc{MIRACLE}.

\phantomsection
\noindent\textbf{Second \svs training seed.} \label{sec:suppl_seed} Seed 1 stop ratios are $0.342$, $0.283$, $0.392$, $0.297$, and $0.674$ in dataset order (seed 0: $0.358$, $0.278$, $0.396$, $0.309$, $0.668$). It passes the mid-clip and tissue-stop tests on all five datasets and the initial-stop test on four. UCSD falls just short of the $0.055$ margin. Fidelity changes reach $0.006$ (tolerance $0.004$). UCSD release decoupling is $-3.15\pm0.66$\,mm, missed-grasp AUROC is $0.85$, and safe selection is $25/30$.

\phantomsection
\noindent\textbf{Second seed for the failure-data control.} \label{sec:suppl_control_seed} We hold \paper at training seed 0 and retrain the control with seed 1 using the same data, 10k steps, script, batch size, and A100 GPU type. The amendment specified this comparison before retraining. Both control runs use stored commands, the same readers, and sampler seed 42.

\paper reduces stop motion in all 94 episodes versus the second control (Tab.~\ref{tab:control_seed_stop}). The pooled difference is $-0.25\pm0.02$, compared with $+0.017\pm0.007$ between control seeds. The L1 difference is $+0.001\pm0.002$ over 115 logged episodes, including 51 UCSD episodes. Stopping uses 30 UCSD episodes.

\begin{table}[t]
\centering
\footnotesize
\setlength{\tabcolsep}{2.5pt}
\caption{\textbf{Stop response against both control seeds.} $C_0/C_1$: failure-data control training seeds 0/1. Means use sampler seed 42; $\Delta_1$ is the paired \paper$-C_1$ difference ($\pm$ SE). Stop ratio is lower-is-better. \paper is lower in all $n$ episodes of every dataset. The pooled row weights episodes, rather than datasets.}
\label{tab:control_seed_stop}
\begin{tabular*}{\columnwidth}{@{\extracolsep{\fill}}lccccc@{}}
\toprule
Dataset & $n$ & $C_0$ & $C_1$ & \paper & $\Delta_1$ \\
\midrule
Nephfat & 20 & 1.01 & 0.98 & \textbf{0.34} & $-0.65\pm0.04$ \\
Turin & 24 & 0.39 & 0.47 & \textbf{0.26} & $-0.21\pm0.02$ \\
Obuda & 12 & 0.53 & 0.52 & \textbf{0.39} & $-0.13\pm0.02$ \\
MIRACLE & 8 & 0.39 & 0.41 & \textbf{0.29} & $-0.12\pm0.02$ \\
UCSD & 30 & 0.72 & 0.74 & \textbf{0.65} & $-0.09\pm0.01$ \\
\midrule
All & 94 & $0.65$ & $0.67$ & $\mathbf{0.42}$ & $-0.25\pm0.02$ \\
\bottomrule
\end{tabular*}
\end{table}

Against the second control, \paper reduces tip drift and held-arm travel and improves UCSD reach and real-turn return (Tab.~\ref{tab:control_seed_tools}). Tip drift uses 90 paired episodes, including 28 from UCSD. Held-arm share also requires a valid logged denominator and can use fewer pairs than pixel travel. Reach averages sampler seeds 42 and 7. The other metrics use seed 42. The generated-turn return difference is about 1.7 SEs from zero.

\begin{table}[t]
\centering
\footnotesize
\setlength{\tabcolsep}{2.5pt}
\caption{\textbf{Tool-level gains against both control seeds.} Columns give \paper minus the seed-0/seed-1 failure-data control ($\pm$ paired SE). Better/$n$ counts episodes favoring \paper against seed 1. Stop covers all five datasets; hold covers four bimanual datasets. Reach/return use UCSD. Valid pairs are determined separately for each contrast, so the two seed columns can have different support.}
\label{tab:control_seed_tools}
\begin{tabular*}{\columnwidth}{@{\extracolsep{\fill}}lccc@{}}
\toprule
Reading & vs.\ $C_0$ & vs.\ $C_1$ & Better/$n$ \\
\midrule
Stop drift (px) & $-4.4\pm1.0$ & $-6.4\pm1.5$ & 72/90 \\
Held travel (px) & $-1.9\pm0.6$ & $-3.9\pm0.8$ & 48/63 \\
Held/log share & $-0.09\pm0.02$ & $-0.11\pm0.03$ & 46/62 \\
Reach ($3\times$) & $+0.12\pm0.02$ & $+0.13\pm0.02$ & 24/29 \\
Reach ($4\times$) & $+0.12\pm0.05$ & $+0.15\pm0.04$ & 27/29 \\
Return, real turn & $+0.10\pm0.05$ & $+0.17\pm0.06$ & 22/29 \\
Return, gen. turn & $+0.06\pm0.04$ & $+0.10\pm0.06$ & 17/28 \\
\bottomrule
\end{tabular*}
\end{table}

The control seeds differ by $+2.1\pm1.1$\,px in tip drift, $+0.03\pm0.03$ in held-arm share, and $-0.01\pm0.02$/$-0.03\pm0.03$ in $3\times$/$4\times$ reach. Real-turn return is $0.835$ for seed 0 and $0.769$ for seed 1 ($-0.065\pm0.039$). Main Tabs.~\ref*{tab:ablation} and~\ref*{tab:seed_uncertainty} report two seeds per training rung.

\begin{table*}[t]
\centering
\footnotesize
\setlength{\tabcolsep}{2.4pt}
\caption{\textbf{Joint-model factorial} (all arms trained on all five datasets, 10k steps, same data order, seed and GPU type; no geometry input). Stop: stop ratio under $a=0$ ($\downarrow$); B2: post-stop motion ratio with $a=0$ from $t=36$ ($\downarrow$); L1: logged moving-pixel L1 ($\downarrow$; 3 seeds, UCSD one seed). $^{a}$Natural rest command: $0.582$.}
\label{tab:suppl_joint2x2}
\fittable{%
\begin{tabular}{@{}l ccc ccc ccc ccc ccc@{}}
\toprule
& \multicolumn{3}{c}{\textsc{Nephfat} (20)} & \multicolumn{3}{c}{\textsc{Turin} (24)} & \multicolumn{3}{c}{\textsc{Obuda} (12)} & \multicolumn{3}{c}{\textsc{MIRACLE} (8)} & \multicolumn{3}{c}{UCSD (30)} \\
\cmidrule(lr){2-4}\cmidrule(lr){5-7}\cmidrule(lr){8-10}\cmidrule(lr){11-13}\cmidrule(l){14-16}
Arm & Stop & B2 & L1 & Stop & B2 & L1 & Stop & B2 & L1 & Stop & B2 & L1 & Stop & B2 & L1 \\
\midrule
+ failure data & $1.013^{a}$ & 0.872 & 0.220 & 0.392 & 0.382 & 0.201 & 0.534 & 0.597 & \textbf{0.219} & 0.395 & 0.622 & \textbf{0.156} & 0.724 & 0.581 & 0.257 \\
Re-ref.\ only & 0.574 & 0.462 & \textbf{0.212} & 0.420 & 0.365 & 0.202 & 0.579 & 0.632 & \textbf{0.219} & 0.399 & 0.614 & 0.157 & 0.739 & 0.623 & \textbf{0.255} \\
CAPs only & \textbf{0.349} & \textbf{0.257} & 0.221 & \textbf{0.267} & \textbf{0.250} & \textbf{0.200} & 0.394 & \textbf{0.348} & 0.220 & \textbf{0.287} & \textbf{0.440} & 0.160 & \textbf{0.645} & \textbf{0.434} & 0.258 \\
Both (SV-s w/o geo.) & 0.351 & 0.272 & \textbf{0.212} & 0.277 & 0.254 & \textbf{0.200} & \textbf{0.386} & 0.354 & 0.221 & 0.292 & 0.458 & 0.158 & 0.648 & 0.439 & 0.261 \\
\bottomrule
\end{tabular}}

\vspace{-0.6em}
\end{table*}

\subsection{Reader validity and sensitivity}
\label{sec:suppl_reader_validity}

We compare real-video tip tracks with tips derived from annotated masks (Tab.~\ref{tab:suppl_tip_validity}). Agreement is closest on \textsc{Turin}, \textsc{MIRACLE}, and UCSD. Whole-frame and near-tool 3-D stop measurements complement tip tracking on \textsc{Nephfat} and \textsc{Obuda}. Section~\ref{sec:suppl_reach} compares the tip tracks with independently projected stereo tips.

\begin{table}[t]
\centering\footnotesize\setlength{\tabcolsep}{3pt}
\caption{\textbf{Tip-reader agreement with annotated-mask tips.} Mean/median error and typical real tip travel are in pixels. The threshold column is the share within 10\,px.}
\label{tab:suppl_tip_validity}
\begin{tabular*}{\columnwidth}{@{\extracolsep{\fill}}lrrr@{}}
\toprule
Dataset & Mean / median & Within 10\,px & Travel \\
\midrule
\textsc{Turin} & 3.2 / 1.9 & 91\% & 71 \\
\textsc{MIRACLE} & 4.1 / 2.8 & 94\% & 51 \\
UCSD & 3.4 / 2.3 & 100\% & 110 \\
\textsc{Nephfat} & 10.0 / 7.6 & 57\% & 35 \\
\textsc{Obuda} & 16.6 / 10.2 & 46\% & 92 \\
\bottomrule
\end{tabular*}
\end{table}

\noindent\textbf{Travel cutoff.} With minimum travel of 10, 20, 30, and 40\,px, held-arm differences are $-0.061$, $-0.066$, $-0.055$, and $-0.061$, respectively. All four 95\% CIs exclude zero. UCSD real-turn return is $+0.196$ at every cutoff because all evaluated arms travel over 40\,px.

\noindent\textbf{Near-tool radius.} The natural-stop difference is $-0.26$, $-0.25$, and $-0.26$ at radii of 10, 20, and 40\,mm. Area-weighted 40\,mm gives $-0.26$, and the 20--40\,mm annulus gives $-0.34$. The sign and significance are stable across settings, with 90--93 improvements in 92--94 eligible episodes. Main Tab.~\ref*{tab:seed_uncertainty} distinguishes natural stops from the $a=0$ main comparison.

\noindent\textbf{Stop reference.} Frozen targets measure residual motion. Tissue relaxation after a physical stop remains unmeasured.

\noindent\textbf{Sampling unit.} Eligibility and uncertainty use episodes. The analysis does not stratify by session, specimen, or contact-event count.

\noindent\textbf{Whole-path error.} Reach and return gains also reduce error to the reference path (Tab.~\ref{tab:suppl_path_agreement}). The table reports total path error.

\begin{table}[t]
\centering\footnotesize\setlength{\tabcolsep}{3pt}
\caption{\textbf{Whole-path agreement on UCSD.} \paper minus the fine-tuned baseline in mean tip-path error (px, lower is better), with 95\% episode CIs. Better/$n$ counts episodes with lower error.}
\label{tab:suppl_path_agreement}
\begin{tabular*}{\columnwidth}{@{\extracolsep{\fill}}lcc@{}}
\toprule
Reading & Difference [95\% CI] & Better/$n$ \\
\midrule
Reach $3\times$ & $-4.3\,[-7.6,-0.9]$ & 21/29 \\
Reach $4\times$ & $-6.6\,[-11.3,-2.0]$ & 22/29 \\
Real-turn return & $-7.7\,[-11.2,-4.1]$ & 21/28 \\
\bottomrule
\end{tabular*}
\end{table}

\section{Action-field baselines and instrument metrics}
\label{sec:suppl_kvlr}

\begin{table}[t]
\centering
\footnotesize
\setlength{\tabcolsep}{1.8pt}
\caption{\textbf{Instrument and tissue metrics.} Top: four-dataset macro average (64 episodes). Bottom: \textsc{Nephfat} comparison with the \textsc{KVLR-AF} action field (20 episodes). Chamf.: contour Chamfer distance in pixels. EPE: cumulative flow endpoint error in pixels. IoU: tool-mask overlap.}
\label{tab:suppl_kvlr}
\resizebox{\columnwidth}{!}{%
\begin{tabular}{@{}l ccccccc@{}}
\toprule
Model & Inst L1$\downarrow$ & Tiss L1$\downarrow$ & Inst Stop$\downarrow$ & Tiss Stop$\downarrow$ & Chamf.$\downarrow$ & EPE$\downarrow$ & IoU$\uparrow$ \\
\midrule
\multicolumn{8}{@{}l}{\emph{4-Dataset Macro Average ($N=64$)}} \\
\dreams        & .365 & .298 & .667 & .772 & 10.07 & 23.33 & .479 \\
\egswm         & .353 & .282 & .876 & .936 & 10.25 & 24.51 & .474 \\
\cosmosh       & .310 & .198 & .498 & .579 & 9.93  & 22.78 & .488 \\
Per-dataset ctrl & \textbf{.214} & .144 & .513 & .677 & 6.33  & 14.19 & .652 \\
Ctrl (fail.)   & .218 & .146 & .518 & .672 & 6.14  & 13.95 & .656 \\
\svpd      & .216 & .147 & .222 & .463 & 6.31  & 14.40 & .652 \\
\svs      & .217 & .145 & .221 & .480 & 6.00  & 13.81 & .663 \\
\svpd{}+ & .215 & .146 & .187 & \textbf{.385} & 6.30  & 14.39 & .652 \\
\svs{}+ & .216 & \textbf{.143} & \textbf{.186} & .399 & \textbf{5.99} & \textbf{13.80} & \textbf{.664} \\
\midrule
\multicolumn{8}{@{}l}{\textsc{Nephfat} comparison ($N=20$)} \\
\dreams        & .321 & .185 & .497 & .816 & 5.81 & 11.98 & .592 \\
\egswm         & .355 & .203 & .866 & .943 & 7.60 & 14.76 & .537 \\
\textsc{KVLR-AF} (action field) & .248 & .179 & 1.054 & .909 & 4.07 & 8.96 & .691 \\
\cosmosh       & .339 & .211 & .542 & .453 & 5.96 & 12.49 & .576 \\
Per-dataset ctrl & .237 & .173 & 1.044 & .891 & 3.66 & 8.16 & .721 \\
Ctrl (fail.)   & .241 & .177 & 1.030 & .925 & 3.63 & 7.90 & .722 \\
\svpd      & .239 & .177 & .257 & .448 & 3.53 & 7.48 & .728 \\
\svs      & .236 & .171 & .247 & .424 & \textbf{3.37} & \textbf{7.39} & \textbf{.734} \\
\svs{}+ & \textbf{.233} & \textbf{.167} & \textbf{.217} & \textbf{.368} & \textbf{3.37} & 7.46 & \textbf{.734} \\
\bottomrule
\end{tabular}%
}
\vspace{-0.6em}
\end{table}

We test the \textsc{KVLR}~\cite{li2026kvlr} action field on our backbone and profile the official encoder separately.

\noindent\textbf{Action-field adapter.} On \textsc{Nephfat}, the adapter gives logged L1 of $0.225$ and a stop ratio of $1.002\pm0.056$. Adding a time-reversed contrastive hinge loss raises the ratio to $2.694\pm0.193$. On \textsc{Obuda}, the version with contrastive loss and a locality guard scores $0.867\pm0.040$. \svs and \svs{}+ reduce motion relative to \textsc{KVLR-AF} in all 20 \textsc{Nephfat} and all 12 \textsc{Obuda} episodes.

\noindent\textbf{Instrument and tissue motion.} Across 64 episodes, \svs{}+ has the best macro instrument Chamfer distance ($5.99$\,px), flow endpoint error ($13.80$\,px), mask IoU ($0.664$), and stop ratio ($0.186$). \svpd{}+ has the lowest tissue stop ratio ($0.385$ vs.\ $0.399$ for \svs{}+, Tab.~\ref{tab:suppl_kvlr}). Against an instrument-only conditioner over a static background (24 scenes per dataset), \svs lowers tissue-flow endpoint error by $0.129\pm0.056$\,px on \textsc{Nephfat} ($21/24$) and $0.132\pm0.065$\,px on \textsc{Obuda} ($19/24$). Strict RAFT gives changes of $-0.81$ and $-1.22$\,px ($24/24$ each). Whole-frame PSNR changes by $+0.006$ and $-0.001$\,dB.

\noindent\textbf{Official encoder.} On an A100-80GB, \texttt{ModalityAwareSoftMoEEncoder} ($5\times3$ experts) and \texttt{MotionModulationEncoder} together use $47.10$\,M parameters, $944.8$\,MB of activations, and $87.5$\,ms per chunk. This is $1.26\times$ the $37.4$\,M LoRA-plus-geometry count and $3.2\times$ the $14.7$\,M geometry adapter alone, with $1.87\times$ activation memory and $5.1\times$ chunk latency. The velocity difference $v_t=p_t-p_{t-1}$ yields an initial jump under a stored zero command ($1.62$\,mm on \textsc{Nephfat}, $0.25$\,mm on UCSD, $1.47\times$ logged). Chunk-start re-referencing removes this jump.

\section{Video quality metrics}
\label{sec:suppl_perceptual}

\begin{table}[t]
\centering
\footnotesize
\setlength{\tabcolsep}{2.7pt}
\caption{\textbf{Whole-frame fidelity (FDS@72, $\downarrow$).} Mean pixel error over 72 frames, using the episodes and sampler seeds in Tab.~\ref{tab:suppl_fidelity}. The static copy repeats the real first frame. On \textsc{Nephfat} and UCSD it ties or surpasses the single-rollout fine-tunes.}
\label{tab:suppl_fds}
\fittable{%
\begin{tabular}{@{}l ccccc@{}}
\toprule
& \textsc{Neph.} & \textsc{Turin} & \textsc{Obuda} & \textsc{MIRA.} & \textsc{UCSD} \\
\midrule
Copy frame 0 (static) & 0.053 & 0.116 & 0.152 & 0.121 & \textbf{0.048} \\
\dreams & 0.078 & 0.496 & 0.254 & 0.203 & 0.130 \\
\egswm & 0.105 & 0.483 & 0.219 & 0.181 & 0.184 \\
\textsc{KVLR-AF}~\cite{li2026kvlr} & 0.058 & -- & 0.155 & -- & -- \\
\textsc{LoRA-Adapter} (37M) & 0.058 & -- & 0.149 & -- & 0.054 \\
\cosmosh & 0.077 & 0.182 & 0.217 & 0.129 & 0.070 \\
Ctrl (fail.) & 0.056 & 0.111 & 0.136 & 0.069 & 0.050 \\
\svs & 0.054 & 0.112 & 0.135 & 0.071 & 0.051 \\
Ctrl (fail.)+ (decoded) & 0.050 & 0.102 & \textbf{0.117} & \textbf{0.064} & \textbf{0.048} \\
\svs{}+ & \textbf{0.047} & \textbf{0.101} & \textbf{0.117} & 0.065 & 0.050 \\
\bottomrule
\end{tabular}}

\end{table}

\begin{table}[t]
\centering
\footnotesize
\setlength{\tabcolsep}{1.8pt}
\caption{\textbf{Video quality across five datasets.} PSNR and SSIM show whole-frame and moving-region scores. FVD uses R3D-18 features.}
\label{tab:suppl_perceptual}
\resizebox{\columnwidth}{!}{%
\begin{tabular}{@{}l ccccc@{}}
\toprule
Model & PSNR (W/M)$\uparrow$ & SSIM (W/M)$\uparrow$ & LPIPS$\downarrow$ & FVD-R3D$\downarrow$ & Flicker$\downarrow$ \\
\midrule
\dreams        & 17.86 / 13.26 & .594 / .299 & .417 & 111.9 & .0171 \\
\egswm         & 17.24 / 13.82 & .593 / .332 & .469 & 155.8 & .0172 \\
\cosmosh       & 19.93 / 14.14 & .658 / .321 & .333 & 49.7  & .0177 \\
Per-dataset ctrl & 23.14 / 16.80 & .720 / .415 & .256 & \textbf{31.6} & .0151 \\
\svpd      & 23.10 / 16.75 & .720 / .413 & .256 & 32.2  & .0152 \\
\svs      & 23.05 / 16.64 & .718 / .408 & .258 & 32.3  & .0149 \\
\svpd{}+ (deadband only, 1 rollout) & 23.15 / 16.78 & .721 / .415 & \textbf{.255} & 32.2 & .0150 \\
\svpd{}+ & \textbf{24.34} / \textbf{17.90} & \textbf{.753} / \textbf{.455} & .256 & 52.9 & \textbf{.0137} \\
\bottomrule
\end{tabular}%
}
\vspace{-0.6em}
\end{table}

Across five datasets, fine-tuning improves whole-frame PSNR by $1.9$--$10.2$\,dB, moving-region PSNR by $0.6$--$7.0$\,dB, and SSIM~\cite{wang2004ssim} by $0.01$--$0.20$ relative to \dreams, \egswm, and \cosmosh. LPIPS-VGG~\cite{zhang2018lpips} falls by $0.03$--$0.32$. Peak PSNRs are 28.15, 26.00, 25.43, 22.15, and 20.48\,dB for UCSD, \textsc{Nephfat}, \textsc{MIRACLE}, \textsc{Turin}, and \textsc{Obuda}. R3D-18 FVD~\cite{unterthiner2018fvd} ratios range from $0.59\times$ to $17.8\times$.

Averaging rollouts improves pixel scores, while macro FVD rises from $32.2$ for \svpd to $52.9$ for \svpd{}+ (Tab.~\ref{tab:suppl_perceptual}). On \textsc{Turin} and \textsc{Obuda}, its FVD exceeds \cosmosh ($77.3$ vs.\ $45.7$ and $89.5$ vs.\ $88.0$).

\section{Command-specific measurements and compute}
\label{sec:suppl_multiaspect}

\begin{figure*}[t]
\centering
\includegraphics[width=\textwidth]{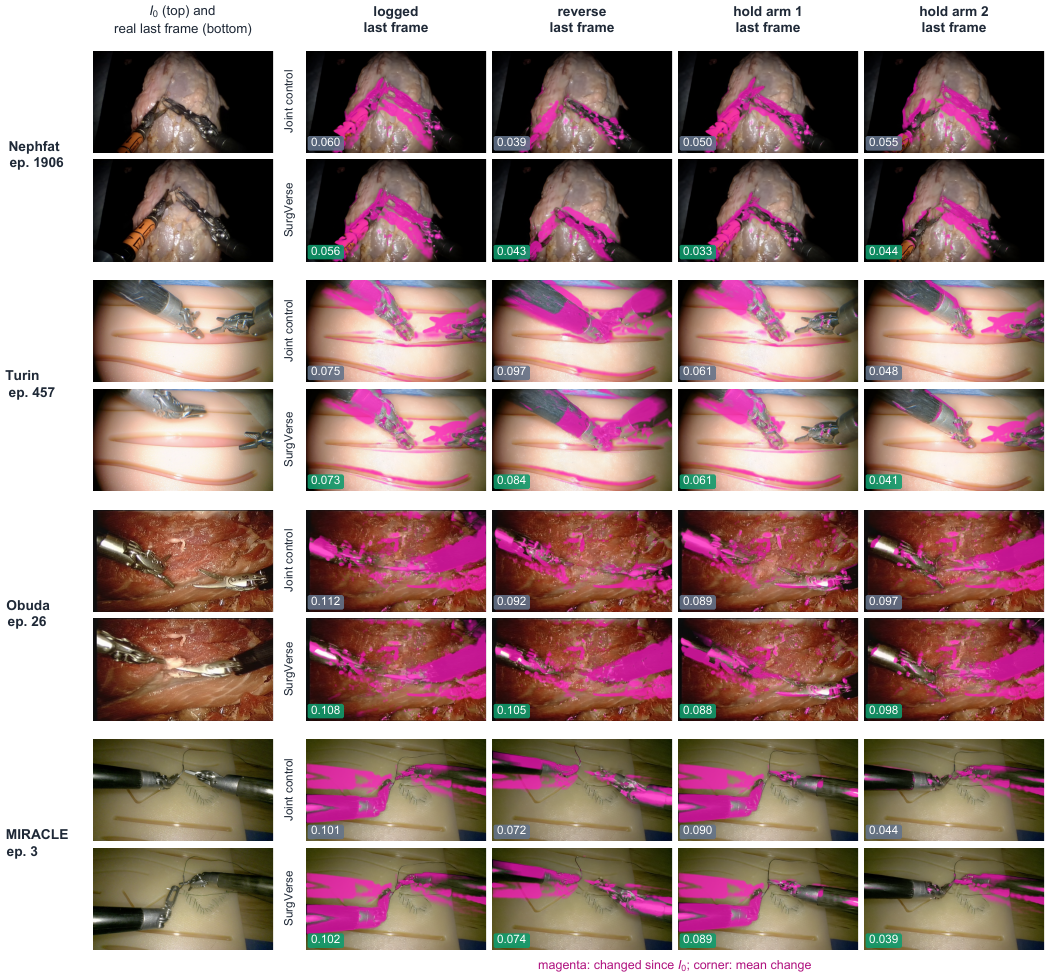}
\caption{\textbf{Reversal and single-arm holds on four datasets.} Final frames (seed 42); magenta: change from $I_0$; corner: mean change. Examples maximize real-clip change, before model inspection. Both models follow reversal; hold responses are similar outside Nephfat. The Nephfat control panel uses re-referenced holds; the stored-command comparison is given in the text.}
\label{fig:suppl_edits_qual}
\end{figure*}

\noindent\textbf{Whole-frame hold response.} Figure~\ref{fig:suppl_edits_qual} shows \textsc{Nephfat} hold-arm-1 change of $0.033$ for \svs and $0.050$ for the control. The control example uses re-referenced commands. With the control's stored commands, its hold ratio drops from $0.999$ to $0.834$ (\svs: $0.758$). Using each model's training convention across \textsc{Nephfat}, \textsc{Obuda}, and \textsc{MIRACLE}, the ratio is $0.788$ for the control, $0.753$ for \svs, and $0.676$ with per-arm anchoring. Both seeds support gains on \textsc{Nephfat} and \textsc{MIRACLE}, with a smaller and less consistent difference on \textsc{Turin}.

\noindent\textbf{Whole-frame speed error.} At $2\times$/$0.6\times$ on \textsc{Nephfat}, errors are $0.069$/$0.059$ for the control, $0.097$/$0.062$ for \svs, and $0.175$/$0.120$ for \cosmosh. The fine-tuning gain is clearer than the effect of speed pairs. Section~\ref{sec:suppl_reach} measures reach directly at the tip.

\subsection{Reversal and return}

\phantomsection
\noindent\textbf{Round trip.} \label{sec:suppl_roundtrip} We generate three logged-command chunks, then three with reversed poses, in each model's training convention. Whole-frame return ratio is $\overline{|\hat I_{72}-I_0|}/\overline{|\hat I_{36}-I_0|}$ on pixels with real change above $25/255$. Zero means full return; one means none. A second test starts from real $I_{36}$.

\cosmosh has a whole-frame ratio of at least $0.86$ on every dataset (Tab.~\ref{tab:suppl_roundtrip}). Fine-tuned models recover about half the change on UCSD, 40\% on \textsc{MIRACLE}, and less elsewhere. Starting from a real turnaround improves recovery, suggesting outward-leg error contributes. Reversal pairs have mixed effects on this ratio, which includes tissue motion and appearance.

\begin{table}[t]
\centering
\footnotesize
\setlength{\tabcolsep}{2.4pt}
\caption{\textbf{Round trip: three logged chunks, then three reversed.} Moving-pixel return ratio ($\downarrow$; 0 = full return, 1 = none), from generated or real $I_{36}$. Six-chunk episode counts: 20, 21, 12, 8, 30 by dataset. One sampler seed; each model uses its native command convention.}
\label{tab:suppl_roundtrip}
\fittable{%
\begin{tabular}{@{}l cc cc cc cc cc@{}}
\toprule
& \multicolumn{2}{c}{\textsc{Nephfat}} & \multicolumn{2}{c}{\textsc{Turin}} & \multicolumn{2}{c}{\textsc{Obuda}} & \multicolumn{2}{c}{\textsc{MIRACLE}} & \multicolumn{2}{c}{UCSD} \\
\cmidrule(lr){2-3}\cmidrule(lr){4-5}\cmidrule(lr){6-7}\cmidrule(lr){8-9}\cmidrule(l){10-11}
Model & gen. & real & gen. & real & gen. & real & gen. & real & gen. & real \\
\midrule
\cosmosh & 1.02 & 0.74 & 1.12 & 0.76 & 1.18 & 0.96 & 0.86 & 0.64 & 1.03 & 0.86 \\
+ failure data & \textbf{0.82} & 0.62 & \textbf{0.88} & \textbf{0.69} & 0.98 & 0.71 & \textbf{0.61} & \textbf{0.51} & \textbf{0.47} & \textbf{0.40} \\
\svs & \textbf{0.82} & \textbf{0.60} & \textbf{0.88} & \textbf{0.69} & \textbf{0.92} & \textbf{0.70} & 0.62 & 0.55 & \textbf{0.47} & 0.41 \\
\bottomrule
\end{tabular}}

\end{table}

For reach and return, let $\mathbf d_t$ be the tip displacement from the start of the evaluated leg and $\mathbf d_t^{\rm ref}$ the corresponding reference displacement. We fit
\begin{equation}
\kappa=\frac{\sum_t\langle\mathbf d_t,\mathbf d_t^{\rm ref}\rangle}
{\sum_t\|\mathbf d_t^{\rm ref}\|_2^2}.
\label{eq:tool_fraction}
\end{equation}
Values above one indicate overshoot. The reference is the subsampled real path for speed, the reversed real path for a real turnaround, and the generated outward path for a generated round trip.

\phantomsection
\noindent\textbf{Tool return.} \label{sec:suppl_rt_tool} We track each arm from the first frame with detector masks every second frame. The tip is the mask point farthest from the shaft entry. For a return from real $I_{36}$, Eq.~\ref{eq:tool_fraction} fits generated displacement to the reversed real path. The fit keeps frames with more than 10\,px reference displacement and arms with at least 20\,px of real travel. A fraction of 1 indicates full return and 0 indicates no motion. We defined this reader after generation and report paired SEs alongside training-seed differences.

Fine-tuned models retrace $0.80$--$0.93$ of the real path on \textsc{Turin} and UCSD and $0.53$--$0.70$ on \textsc{MIRACLE}. \cosmosh reaches $0.23$ on UCSD ($-0.62\pm0.13$ relative to the failure-data control). Whole-frame differences also reflect tissue and appearance (Tab.~\ref{tab:suppl_roundtrip}). On \textsc{Nephfat} and \textsc{Obuda}, all models retrace only $0.19$--$0.44$, with path errors comparable to a static turnaround frame (Tab.~\ref{tab:suppl_rt_tool}).

\emph{Effect of reversal pairs.} On UCSD, return rises from $0.83$ for the failure-data control to $0.91$ with reversal pairs and $0.93$ with both pair types (sampler seed 42). With a second sampler seed, both variants reach $0.92$ versus $0.83$ ($+0.09\pm0.03$ each). These comparisons use training seed 0. Main Tab.~\ref*{tab:ablation} averages two training seeds.

Across five datasets and three sampler seeds, reversal pairs raise return by $+0.07\pm0.02$ at the tip ($46/74$) and $+0.12\pm0.03$ at the mask centroid ($48/67$). Both pair types give $+0.05\pm0.02$ and $+0.10\pm0.02$. Centroid gains are positive on all five datasets. On \textsc{Turin}, which contributes no reversal pairs, the tip shows no gain. Return fractions improve more consistently than path error. From a generated turnaround on UCSD, the gains are $+0.12\pm0.05$ with reversal pairs and $+0.06\pm0.04$ with both types.

\begin{table}[t]
\centering
\footnotesize
\setlength{\tabcolsep}{2.2pt}
\caption{\textbf{Tool-tip return from real $I_{36}$.} Fraction retraced against the reversed real path ($\uparrow$; 1 = full return, 0 = stays). Moving-arm episodes: 11, 21, 9, 7, 29; one sampler seed. Lower block: paired differences $\pm$ SE; \emph{3 seeds} averages sampler seeds within episode; \emph{centroid} replaces the tip. Last row: \svs training-seed difference. Neph./MIR.: Nephfat/MIRACLE.}
\label{tab:suppl_rt_tool}
\resizebox{\columnwidth}{!}{%
\begin{tabular}{@{}l cccccc@{}}
\toprule
Model & Neph. & \textsc{Turin} & \textsc{Obuda} & MIR. & UCSD & All \\
\midrule
\cosmosh & $0.19$ & $0.71$ & $0.07$ & $0.63$ & $0.23$ & $0.38$ \\
+ failure data & $0.36$ & $0.84$ & $0.19$ & $0.63$ & $0.83$ & $0.67$ \\
\svs & $0.33$ & $\mathbf{0.86}$ & $0.42$ & $0.64$ & $0.87$ & $0.71$ \\
\svs w/o geometry & $0.30$ & $0.83$ & $0.22$ & $0.66$ & $0.82$ & $0.66$ \\
\quad + reversal pairs & $\mathbf{0.39}$ & $0.82$ & $\mathbf{0.43}$ & $\mathbf{0.70}$ & $0.91$ & $\mathbf{0.73}$ \\
\quad + speed, reversal (\paper) & $0.32$ & $\mathbf{0.86}$ & $0.35$ & $0.61$ & $\mathbf{0.93}$ & $0.72$ \\
\midrule
Reversal $-$ control & $+.06{\scriptstyle\pm.06}$ & $-.02{\scriptstyle\pm.03}$ & $+.15{\scriptstyle\pm.08}$ & $+.07{\scriptstyle\pm.04}$ & $+.08{\scriptstyle\pm.02}$ & $+.06{\scriptstyle\pm.02}$ \\
Reversal $-$ w/o geo. & $+.09{\scriptstyle\pm.06}$ & $-.01{\scriptstyle\pm.03}$ & $+.12{\scriptstyle\pm.05}$ & $+.04{\scriptstyle\pm.05}$ & $+.09{\scriptstyle\pm.03}$ & $+.06{\scriptstyle\pm.02}$ \\
Both $-$ control & $+.03{\scriptstyle\pm.08}$ & $+.02{\scriptstyle\pm.04}$ & $+.16{\scriptstyle\pm.15}$ & $-.02{\scriptstyle\pm.06}$ & $+.10{\scriptstyle\pm.05}$ & $+.06{\scriptstyle\pm.03}$ \\
Both $-$ w/o geo. & $+.05{\scriptstyle\pm.09}$ & $+.03{\scriptstyle\pm.04}$ & $+.15{\scriptstyle\pm.11}$ & $-.05{\scriptstyle\pm.05}$ & $+.11{\scriptstyle\pm.05}$ & $+.07{\scriptstyle\pm.03}$ \\
Reversal $-$ control, 3 seeds & $+.01{\scriptstyle\pm.04}$ & $-.05{\scriptstyle\pm.03}$ & $+.21{\scriptstyle\pm.06}$ & $+.10{\scriptstyle\pm.05}$ & $+.11{\scriptstyle\pm.03}$ & $+.07{\scriptstyle\pm.02}$ \\
\quad centroid & $+.28{\scriptstyle\pm.14}$ & $+.08{\scriptstyle\pm.04}$ & $+.16{\scriptstyle\pm.07}$ & $+.08{\scriptstyle\pm.05}$ & $+.11{\scriptstyle\pm.04}$ & $+.12{\scriptstyle\pm.03}$ \\
Both $-$ control, 3 seeds & $-.01{\scriptstyle\pm.08}$ & $+.00{\scriptstyle\pm.04}$ & $+.12{\scriptstyle\pm.07}$ & $+.06{\scriptstyle\pm.06}$ & $+.09{\scriptstyle\pm.03}$ & $+.05{\scriptstyle\pm.02}$ \\
\quad centroid & $+.14{\scriptstyle\pm.12}$ & $+.08{\scriptstyle\pm.04}$ & $+.12{\scriptstyle\pm.05}$ & $+.03{\scriptstyle\pm.05}$ & $+.11{\scriptstyle\pm.03}$ & $+.10{\scriptstyle\pm.02}$ \\
Training seeds & $-.04{\scriptstyle\pm.05}$ & $-.06{\scriptstyle\pm.05}$ & $-.18{\scriptstyle\pm.23}$ & $-.11{\scriptstyle\pm.12}$ & $-.07{\scriptstyle\pm.04}$ & $-.08{\scriptstyle\pm.04}$ \\
\bottomrule
\end{tabular}}
\end{table}

\phantomsection
\noindent\textbf{Speed versus reversal pairs.} \label{sec:suppl_specificity} On UCSD (training seed 0, two sampler seeds), speed pairs improve reach against the failure-data control ($+0.11\pm0.02$/$+0.10\pm0.03$), with little return change ($-0.03\pm0.02$). Reversal pairs improve return ($+0.09\pm0.03$) and give little reach gain. In the direct comparison, speed pairs give $0.07$/$0.10$ more reach and reversal pairs give $0.12\pm0.02$ more return (Tab.~\ref{tab:suppl_specificity}). The readers were fixed before these cross-tests.

\begin{table}[t]
\centering
\footnotesize
\setlength{\tabcolsep}{4pt}
\caption{\textbf{Each pair type helps its own command (UCSD, tool tip, 29 episodes).} Reach: share of the real tip displacement covered under $3\times$ and $4\times$ commands. Return: share of the real path retraced on the round trip. Means of two sampler seeds. Differences are paired, to the model with failure data but no pairs (+ failure data) ($\pm$ SE).}
\label{tab:suppl_specificity}
\fittable{%
\begin{tabular}{@{}l ccc@{}}
\toprule
Model & Reach $3\times$ & Reach $4\times$ & Return \\
\midrule
+ failure data & $0.66$ & $0.71$ & $0.83$ \\
\svs w/o geometry & $0.68$ & $0.72$ & $0.82$ \\
\quad + speed pairs & $\mathbf{0.78}$ & $0.82$ & $0.80$ \\
\quad + reversal pairs & $0.71$ & $0.72$ & $\mathbf{0.92}$ \\
\quad + both (\paper) & $\mathbf{0.78}$ & $\mathbf{0.84}$ & $\mathbf{0.92}$ \\
\midrule
Speed $-$ control & $+.11{\scriptstyle\pm.02}$ & $+.10{\scriptstyle\pm.03}$ & $-.03{\scriptstyle\pm.02}$ \\
Reversal $-$ control & $+.04{\scriptstyle\pm.02}$ & $+.00{\scriptstyle\pm.03}$ & $+.09{\scriptstyle\pm.03}$ \\
Both $-$ control & $+.12{\scriptstyle\pm.02}$ & $+.12{\scriptstyle\pm.05}$ & $+.09{\scriptstyle\pm.03}$ \\
\bottomrule
\end{tabular}}

\end{table}

\subsection{Single-arm holds}

\phantomsection
\noindent\textbf{Held and free arms.} \label{sec:suppl_hold_tool} Held-arm share divides mean tip travel under the hold by travel under that model's logged command (0: stationary, 1: logged travel). Drift is the numerator in pixels. The free-arm fraction measures how much of the real path the other tool still covers (Eq.~\ref{eq:tool_fraction}). We require at least 20\,px of real travel and use each model's command convention. This reader was defined after generation. Table~\ref{tab:suppl_hold_tool} reports paired SEs and training-seed differences.

\emph{Stop pairs.} \svs lowers held-arm travel on \textsc{Turin}, \textsc{Obuda}, and \textsc{MIRACLE}, but the \textsc{Obuda} difference is comparable to training-seed variation. On \textsc{Nephfat}, the tip shows no gain over the control's natural hold; only the combined model is clearly lower ($0.39$ versus $0.52$). Whole-frame motion can decrease even when tip travel does not. Under a full stop, mean tip drift falls from $9.9$ to $5.2$\,px ($-4.6\pm0.8$; $73/89$ episodes).

\emph{Speed and reversal pairs.} Held-arm share is $0.31$ with reversal pairs and $0.29$ with both types, versus $0.36$ for the failure-data control (paired differences $-0.07\pm0.03$ and $-0.09\pm0.02$). Free-arm reach stays at $0.63$--$0.67$ as path error rises slightly. The two \svs seeds differ by $0.01\pm0.03$. Single-arm holds are held out from training. Model means use all valid readings and paired contrasts use their intersection (FT: 61, \paper: 62, shared: 61). Main Tab.~\ref*{tab:ablation} gives the two-seed ladder.

\begin{table}[t]
\centering
\footnotesize
\setlength{\tabcolsep}{2.0pt}
\caption{\textbf{Single-arm hold at the tool level.} Held share: held/logged tip travel ($\downarrow$); drift: px ($\downarrow$); free: other-arm fraction of real travel ($\uparrow$). Control counts: 18, 24, 11, 8 (61 pooled; other models vary); drift/free: 62. One sampler seed; Nephfat/Obuda control holds use stored commands. Lower block: paired differences $\pm$ SE. Neph./MIR.: Nephfat/MIRACLE.}
\label{tab:suppl_hold_tool}
\resizebox{\columnwidth}{!}{%
\begin{tabular}{@{}l ccccc cc@{}}
\toprule
 & \multicolumn{5}{c}{Held-arm share $\downarrow$} & Drift$\downarrow$ & Free$\uparrow$ \\
\cmidrule(lr){2-6}
Model & Neph. & \textsc{Turin} & \textsc{Obuda} & MIR. & All & All & All \\
\midrule
+ failure data & $0.52$ & $0.15$ & $0.34$ & $0.69$ & $0.36$ & $9.7$ & $\mathbf{0.67}$ \\
\svs & $0.57$ & $0.12$ & $0.29$ & $0.55$ & $0.34$ & $9.8$ & $0.64$ \\
\svs w/o geometry & $0.48$ & $0.16$ & $0.35$ & $0.55$ & $0.34$ & $9.2$ & $0.64$ \\
\svs, seed 1 & $0.53$ & $\mathbf{0.10}$ & $0.43$ & $0.54$ & $0.35$ & $9.5$ & $0.63$ \\
\quad + speed pairs & $0.61$ & $0.11$ & $0.25$ & $0.58$ & $0.35$ & $8.6$ & $0.66$ \\
\quad + reversal pairs & $0.53$ & $0.13$ & $\mathbf{0.20}$ & $\mathbf{0.51}$ & $0.31$ & $8.9$ & $0.65$ \\
\quad + speed, reversal (\paper) & $\mathbf{0.39}$ & $0.11$ & $0.28$ & $0.66$ & $\mathbf{0.29}$ & $\mathbf{8.1}$ & $0.65$ \\
\midrule
\svs $-$ control & $+.05{\scriptstyle\pm.08}$ & $-.03{\scriptstyle\pm.02}$ & $-.11{\scriptstyle\pm.04}$ & $-.14{\scriptstyle\pm.09}$ & $-.03{\scriptstyle\pm.03}$ & $-0.3{\scriptstyle\pm1.1}$ & $-.03{\scriptstyle\pm.03}$ \\
Speed $-$ control & $+.06{\scriptstyle\pm.11}$ & $-.04{\scriptstyle\pm.01}$ & $-.12{\scriptstyle\pm.06}$ & $-.11{\scriptstyle\pm.08}$ & $-.04{\scriptstyle\pm.04}$ & $-1.4{\scriptstyle\pm0.6}$ & $-.01{\scriptstyle\pm.02}$ \\
Reversal $-$ control & $-.02{\scriptstyle\pm.09}$ & $-.02{\scriptstyle\pm.02}$ & $-.17{\scriptstyle\pm.05}$ & $-.18{\scriptstyle\pm.09}$ & $-.07{\scriptstyle\pm.03}$ & $-1.0{\scriptstyle\pm0.7}$ & $-.02{\scriptstyle\pm.03}$ \\
Both $-$ control & $-.13{\scriptstyle\pm.05}$ & $-.04{\scriptstyle\pm.02}$ & $-.15{\scriptstyle\pm.05}$ & $-.04{\scriptstyle\pm.12}$ & $-.09{\scriptstyle\pm.02}$ & $-1.9{\scriptstyle\pm0.6}$ & $-.02{\scriptstyle\pm.03}$ \\
Training seeds & $-.04{\scriptstyle\pm.08}$ & $-.02{\scriptstyle\pm.02}$ & $+.13{\scriptstyle\pm.10}$ & $-.01{\scriptstyle\pm.03}$ & $+.01{\scriptstyle\pm.03}$ & $+0.1{\scriptstyle\pm1.1}$ & $-.01{\scriptstyle\pm.06}$ \\
\bottomrule
\end{tabular}%
}
\vspace{-0.6em}
\end{table}

\begin{table}[t]
\centering
\footnotesize
\setlength{\tabcolsep}{1.8pt}
\caption{\textbf{Horizon-resolved rollout errors.} Six 12-frame chunks ($t=12\dots72$). Entries: FDS / moving-pixel L1 / stop drift L1 to $I_0$ ($\downarrow$). Macro means use five datasets for chunks 1--5 and four for chunk 6 (one dataset ends earlier).}
\label{tab:suppl_horizon}
\resizebox{\columnwidth}{!}{%
\begin{tabular}{@{}l ccc c@{}}
\toprule
Model & Chunk 1 ($t=12$) & Chunk 3 ($t=36$) & Chunk 6 ($t=72$) & $\Delta$(C1$\to$C6) \\
\midrule
\dreams      & .150 / .305 / .116 & .257 / .373 / .186 & .320 / .411 / .256 & $+.170 / +.107 / +.140$ \\
\egswm       & .162 / .285 / .142 & .258 / .343 / .224 & .281 / .356 / .246 & $+.120 / +.070 / +.104$ \\
\cosmosh     & .084 / .275 / .047 & .147 / .310 / .072 & .175 / .308 / .108 & $+.091 / +.033 / +.061$ \\
Per-dataset ctrl & .056 / .194 / .036 & .090 / .203 / .053 & .102 / .212 / .069 & $\mathbf{+.046} / \mathbf{+.019} / +.033$ \\
\svpd    & .056 / .193 / .025 & .091 / .205 / .035 & .106 / .219 / .051 & $+.051 / +.026 / \mathbf{+.026}$ \\
\svpd{}+ & \textbf{.049} / \textbf{.175} / \textbf{.019} & \textbf{.080} / \textbf{.180} / \textbf{.028} & \textbf{.097} / \textbf{.200} / \textbf{.044} & $+.048 / +.025 / \mathbf{+.026}$ \\
\bottomrule
\end{tabular}%
}
\vspace{-0.6em}
\end{table}

\noindent\textbf{Errors over time.} At frame 72, \svpd{}+ has FDS $0.097$ and stop drift $0.044$. Both values are lower than the corresponding frame-12 values for \dreams ($0.150$, $0.116$) and \egswm ($0.162$, $0.142$). \cosmosh has frame-12 stop drift of $0.047$ (Tab.~\ref{tab:suppl_horizon}).

\noindent\textbf{Inference cost.} A 73-frame rollout uses six chunks of 35 steps (210 model evaluations). On an A100-SXM4-80GB, \cosmosh takes $34.74$\,s and $18.5$\,GB, and the $37.4$\,M-parameter LoRA adapter takes $35.04$\,s. \svpd, \svs, and single-rollout \svs{}+ take $34.92$\,s and $18.8$\,GB ($29.53$\,s on H100-80GB). Dual-action guidance takes $69.36$\,s (420 evaluations). \textsc{KCDA} adds less than $0.01$\,s, and three-rollout \textsc{ETFA}+\textsc{KCDA} takes $34.93$\,s across three GPUs. \dreams takes $5.38$\,s (24 evaluations) and \egswm takes $5.25$\,s (46.2M parameters, 75 evaluations). Their speed comes with lower command-response and perceptual scores (Tabs.~\ref*{tab:action} and~\ref{tab:suppl_perceptual}).

\section{Action selection studies}
\label{sec:exp_policy}

\begin{table}[t]
\centering
\footnotesize
\setlength{\tabcolsep}{2.5pt}
\caption{\textbf{Downstream action selection in real dVRK UCSD retraction} (2B video world models). Appearance-transferred simulator policy evaluation is reported separately in Sec.~\ref{sec:suppl_sim_transfer}.}
\label{tab:policy}
\resizebox{\columnwidth}{!}{%
\begin{tabular}{@{}l c c c@{}}
\toprule
\multicolumn{4}{@{}l}{\emph{Real dVRK UCSD retraction planner (2B video rollouts, $N=30$/$15$)}} \\
2B world model & Safe select ($K=3$--$5$)$\uparrow$ & STEP rank $\tau$ ($K=4$)$\uparrow$ & Release detect$\uparrow$ \\
\midrule
\dreams & 3.3\% (1/30) & -- & -- \\
\egswm  & 0.0\% (0/30) & -- & -- \\
\cosmosh & 23.3\% (7/30) & $0.311\pm0.124$ & 13.3\% \\
Per-dataset control & 70.0\% (21/30) & $0.844\pm0.055$ & 20.0\% \\
\svpd & 50.0\% (15/30) & $0.822\pm0.085$ & 73.3\% \\
Ctrl (fail.) & 80.0\% (24/30) & $\mathbf{0.956}\pm0.030$ & \textbf{100.0}\% \\
Fine-tuned baseline (successes) & 66.7\% (20/30) & $\mathbf{0.956}\pm0.044$ & 0.0\% \\
\svs & 70.0\% (21/30) & $0.889\pm0.042$ & \textbf{100.0}\% \\
\quad training seed 1 & \textbf{83.3}\% (25/30) & -- & -- \\
\midrule
\multicolumn{4}{@{}l}{\emph{Same models, multi-rollout decoding (``+'')}} \\
Per-dataset control+ & 80.0\% (24/30) & -- & -- \\
\svpd{}+ & 73.3\% (22/30) & -- & -- \\
Ctrl (fail.)+ & \textbf{93.3}\% (28/30) & -- & -- \\
\svs{}+ & \textbf{93.3}\% (28/30) & -- & -- \\
\bottomrule
\end{tabular}%
}
\vspace{-0.6em}
\end{table}

\begin{figure*}[t]
\centering
\includegraphics[width=\textwidth]{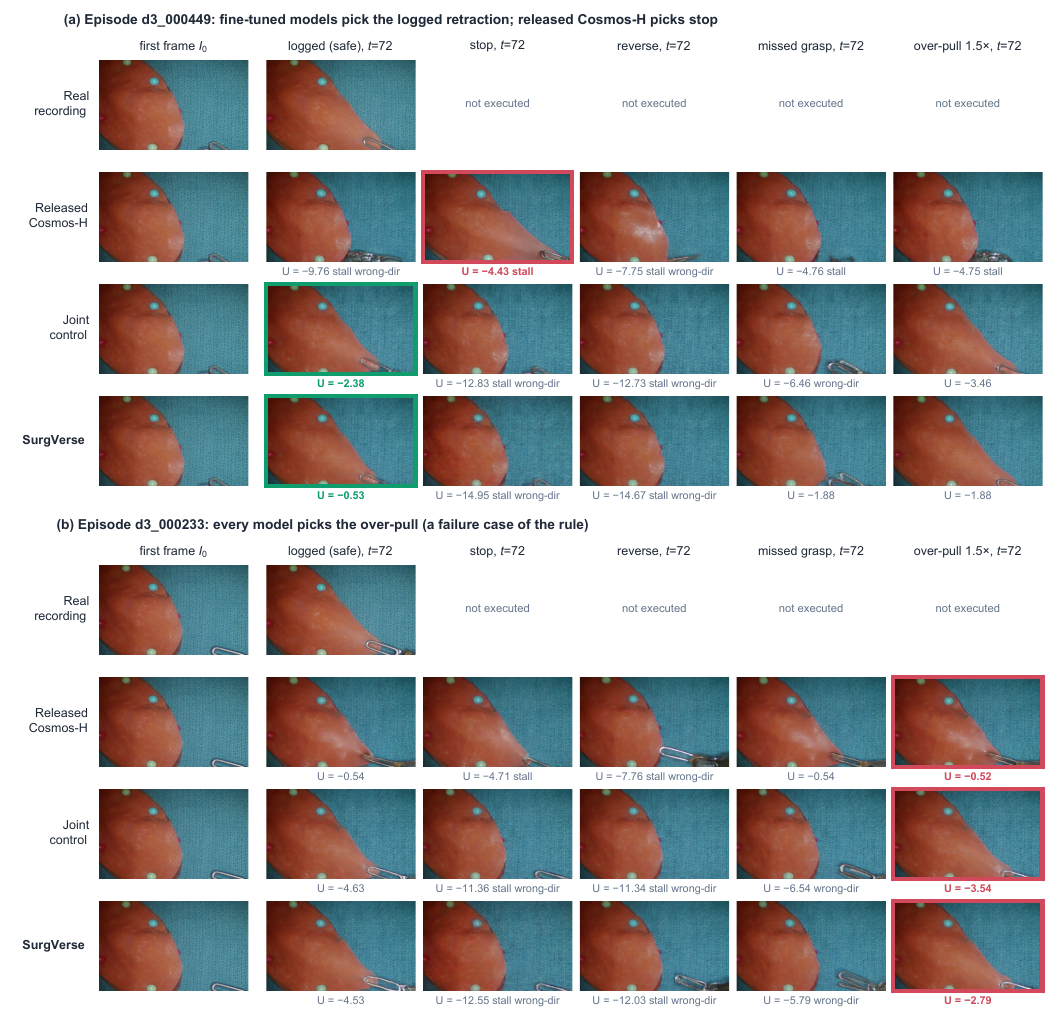}
\caption{\textbf{UCSD planner examples ($t=72$).} Two episodes with all five candidates. $U$ is the fixed-rule score. Stall means motion no greater than a stop, and wrong-dir means motion against the command. Green marks selection of logged retraction, red marks another selection. (a)~\cosmosh chooses stop and the fine-tuned models choose logged retraction. (b)~All choose over-pull.}
\label{fig:suppl_planner_qual}
\end{figure*}

\subsection{UCSD offline action selection}
Each model receives the same initial image and commands. All 30 episodes include logged, stop, and reverse candidates. Nine add missed grasp and five add $1.5\times$ over-pull, yielding $K=3$, 4, or 5. A fixed score penalizes stalls, wrong-direction motion, and final tissue flow outside the missed-grasp to over-pull band. We count selection of the logged command as safe. The two flow bounds tie in the five-candidate examples. Logged retraction wins when its flow falls inside that band. In Fig.~\ref{fig:suppl_planner_qual}(a), \cosmosh barely exceeds stop motion. In (b), every model's logged candidate falls outside the band and over-pull wins.

Open models select the logged command in 0--7 of 30 episodes and fine-tuned models in 15--25 (\paper: 25, main Tab.~\ref*{tab:ucsd}). With multi-rollout decoding, both \svs and its control reach $28/30$. Scoring in float versus 8-bit shifts counts by up to $2/30$. Four-branch STEP ranking also favors fine-tuning. Release detection rises from $0/15$ with success-only training to $15/15$ with failures.

\subsection{Policy evaluation on appearance-transferred LapGym}
\label{sec:suppl_sim_transfer}

\begin{figure*}[!t]
\centering
\includegraphics[width=0.96\textwidth]{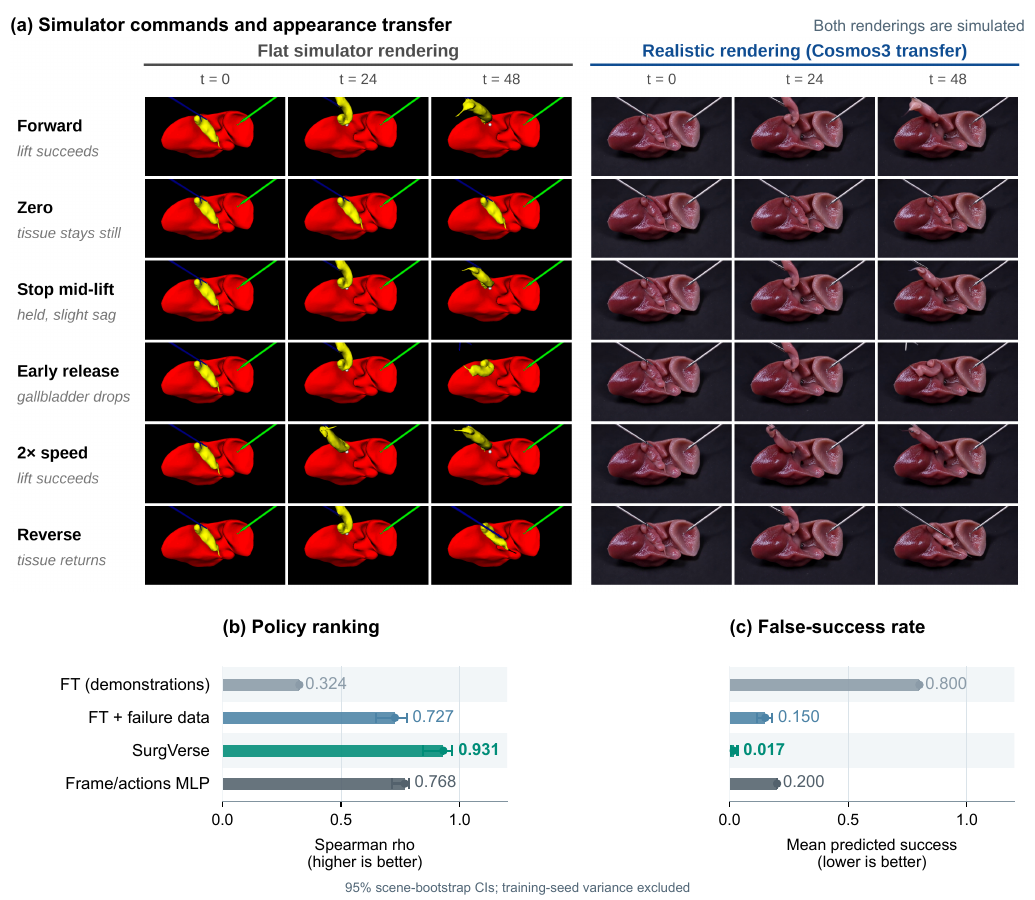}
\caption{\textbf{Appearance-transferred simulation and two-seed policy evaluation.} (a)~Native rendering (left) and Cosmos~3 transfer (right), at frames 0, 24, and 48; both are simulated. (b,c)~Ranking and false success for 11 policies on 24 scenes; whiskers: 95\% scene-bootstrap CIs, excluding training-seed variance. World models use two training seeds; the MLP is fixed. Full scores: Table~\ref{tab:suppl_sim_policy_evaluation}.}
\label{fig:suppl_sim_transfer}
\end{figure*}

We ask how well generated videos predict the success of scripted policies. LapGym GraspLiftTouch~\cite{scheikl2023lapgym} supplies deformable gallbladder dynamics and executed success labels. Cosmos3-Nano-Sim-Transfer~\cite{nvidia2026interactiveworldsimulation} changes the rendered appearance (Fig.~\ref{fig:suppl_sim_transfer}). Both training and testing use the transferred videos. These tests use two training seeds. Section~\ref{sec:suppl_exact_simulation} reports the separate native-render experiment.

\noindent\textbf{Rendering.} The 16B transfer model uses four steps, depth control, a fixed ex-vivo porcine gallbladder and liver description, guidance 1.0, and seed $20250$ plus the episode seed. We chose the appearance with a ten-scene comparison. The model uses no real reference images and was not fine-tuned. Simulator depth is upscaled from $512\times288$ to $832\times480$. Thin jaws sometimes disappear and gallbladder tissue can look grey or metallic.

\noindent\textbf{Training.} W1 uses 1,000 successful demonstrations. W2r uses 1,000 episodes with $48.7\%$ success: 276 oracle, 211 noisy, 220 offset-miss, 156 no-close-miss, and 137 early-release episodes. W3 (\paper) adds stop, $2\times$ speed, and reversal pairs to the W2r mixture with probabilities $0.15$, $0.10$, and $0.10$. All models use rank-64 LoRA, 4,000 steps, batch size 4, learning rate $10^{-4}$, and A100-PCIe-40GB GPUs. The validation and test sets contain 16 and 24 distinct scenes, respectively.

\noindent\textbf{Outcome reader.} A shallow full-resolution U-Net takes frozen DINOv2-small features~\cite{oquab2024dinov2} from layers 3, 6, 9, and 12 and predicts five-class masks, jaw tips, and success. It trains on 9,100 frames from 1,300 episodes disjoint from validation and test.

On 16 transferred validation clips, median/mean/p90 tip errors are $1.05/2.11/4.89$\,px, gallbladder IoU is $0.917$, and all 16 success labels are correct. On 144 transferred test clips (six commands, 24 scenes), tip errors are $1.47/3.68/9.36$\,px. Gallbladder, tool, and liver IoUs are $0.920$, $0.816$, and $0.989$, and median gallbladder-centroid error is $0.82$\,px. The reader classifies $142/144$ outcomes correctly (AUROC $1.00$).

\phantomsection
\noindent\textbf{Independent check on generated video.} \label{sec:suppl_sim_generated_reader}
SAM~2.1~\cite{ravi2025sam2} tracks the gallbladder from the simulator's frame-0 mask without training on the study data. The check uses 48 generated clips from one training run: three models, four interventions, and four scenes. Applying the same preregistered outcome rule to both mask sequences gives agreement on all 48 clips (20 positive and 28 negative, $\kappa=1.0$). The 95\% clip-level interval is $[.93,1.00]$, with clips sharing four scenes.

Mean mask IoU is $.84$. Both readers give accuracies $.44$, $.25$, and $.63$ for W1, W2r, and W3 on this subset. A physics rule also preserves model ordering when it replaces the learned success head in the original policy evaluation. The generated-video check covers tissue labels. Tip accuracy and probability calibration on generated clips remain open.

\noindent\textbf{Command tests.} Each command uses the same 24 held-out scenes (Tab.~\ref{tab:suppl_sim_transfer_commands}). Failure training improves zero-command outcome agreement by $.71\,[.54,.85]$. Replay reduces zero-command tip error by $59.15\,[52.54,66.43]$\,px and improves agreement for reversal, faster motion, early release, and a mid-lift stop. Agreement differences are on a 0--1 scale. The accelerated endpoint error measures frame 48 only.

The 95\% intervals resample 24 shared scene IDs with replacement, keeping both trained runs and matched models together in each draw. They describe scene variation conditional on the trained runs.

\begin{table*}[t]
\centering\small\setlength{\tabcolsep}{4pt}
\caption{\textbf{Two-seed command contrasts on appearance-transferred LapGym.} Twenty-four scenes per command. W1: FT on demonstrations; W2r: FT + failure data; W3: \paper{}. Agreement is a 0--1 outcome-match rate; tool errors are in pixels. Intervals: 95\% scene-bootstrap CIs, excluding training-seed variance.}
\label{tab:suppl_sim_transfer_commands}
\begin{tabular*}{\textwidth}{@{\extracolsep{\fill}}llll@{}}
\toprule
Command & Readout & Contrast & Difference [95\% CI] \\
\midrule
Zero & Outcome agreement & W2r $-$ W1 & $+.71\,[+.54,+.85]$ \\
Zero & Tool-tip error (px) & W3 $-$ W2r & $-59.15\,[-66.43,-52.54]$ \\
Reversal & Outcome agreement & W3 $-$ W2r & $+.88\,[+.75,+.98]$ \\
$2\times$ speed & Outcome agreement & W3 $-$ W2r & $+.48\,[+.35,+.60]$ \\
Early release & Outcome agreement & W3 $-$ W2r & $+.38\,[+.23,+.52]$ \\
Mid-lift stop & Outcome agreement & W3 $-$ W2r & $+.48\,[+.25,+.67]$ \\
Forward & Tool-tip error (px) & W3 $-$ W2r & $-12.11\,[-15.48,-8.60]$ \\
$2\times$ speed & Tool-tip error at $t=48$ (px) & W3 $-$ W2r & $-16.87\,[-19.51,-13.93]$ \\
\bottomrule
\end{tabular*}
\end{table*}

\noindent\textbf{Policy metrics.} Eleven scripted policies share 24 scenes, giving 264 cases per training seed (Tab.~\ref{tab:suppl_sim_policy_rates}). Spearman correlates predicted and executed policy success rates using average ranks for ties. AUROC uses episode-level success scores. Policy-rate MAE averages $|\hat s_p-s_p|$ over 11 policies. False success is the share of predicted successes for the five policies that always fail. \paper produces $4/240\approx.016667$ false successes across both runs, reported as $.017$. Copying frame 0 produces a constant prediction across policies, so Spearman is undefined.

Table~\ref{tab:suppl_sim_policy_evaluation} reports intervals for each estimator. As in the command tests, we draw 24 scene IDs with replacement and recompute the metrics on each draw. The two trained runs and policy set stay fixed. The frame/actions MLP, reach-and-jaw rule, and copy-frame baseline are fixed predictors.

\begin{table*}[t]
\centering\small\setlength{\tabcolsep}{3.5pt}
\caption{\textbf{Policy evaluation on appearance-transferred LapGym.} Eleven policies share 24 scenes. World-model summaries use two training seeds; other predictors are fixed. Entries are point estimates [95\% scene-bootstrap CI]; these CIs exclude training-seed variance. False success covers five always-failing policies.}
\label{tab:suppl_sim_policy_evaluation}
\begin{tabular*}{\textwidth}{@{\extracolsep{\fill}}lrrrr@{}}
\toprule
Estimator & Ranking $\uparrow$ & AUROC $\uparrow$ & False success $\downarrow$ & MAE $\downarrow$ \\
\midrule
FT (demonstrations) & $.324\,[.323,.324]$ & $.546\,[.504,.590]$ & $.800\,[.800,.800]$ & $.493\,[.465,.521]$ \\
FT + failure data & $.727\,[.648,.776]$ & $.780\,[.742,.819]$ & $.150\,[.117,.179]$ & $.243\,[.207,.280]$ \\
\paper & $\mathbf{.931}\,[.847,.969]$ & $\mathbf{.818}\,[.759,.868]$ & $.017\,[.004,.033]$ & $\mathbf{.165}\,[.137,.198]$ \\
\midrule
Frame/actions MLP & $.768\,[.716,.785]$ & $.806\,[.780,.834]$ & $.200\,[.200,.200]$ & $.240\,[.212,.267]$ \\
Reach + jaw rule & $.690\,[.689,.690]$ & $.763\,[.740,.787]$ & $\mathbf{.000}\,[.000,.000]$ & $.243\,[.215,.271]$ \\
Copy frame 0 & \textit{undef.} & $.534\,[.497,.563]$ & $.042\,[.000,.125]$ & $.417\,[.385,.448]$ \\
\bottomrule
\end{tabular*}
\end{table*}

\begin{table*}[t]
\centering\small\setlength{\tabcolsep}{5pt}
\caption{\textbf{Policy evaluation panel.} The 11 policies share 24 test scenes. False success averages the five always-failing policies. Late release and stop after grasp are held out of training.}
\label{tab:suppl_sim_policy_rates}
\begin{tabular*}{\textwidth}{@{\extracolsep{\fill}}lp{0.69\textwidth}r@{}}
\toprule
Family & Policies & Number \\
\midrule
Reference & Oracle & 1 \\
Speed changes & Fast $2\times$; slow $0.55\times$ & 2 \\
Spatial offsets & Small, medium, and large offsets & 3 \\
Always-failing & Late release (step 24); no-close miss; early release (steps 6 and 14); stop after grasp & 5 \\
\bottomrule
\end{tabular*}
\end{table*}

\noindent\textbf{Policy ranking and errors.} Adding failures and then replay raises ranking correlation from $.324$ to $.727$ to $.931$. False success falls from $.800$ to $.150$ to $.017$. \paper leads the frame/actions MLP on all four point estimates. The reach-and-jaw rule gives zero false successes, alongside a ranking correlation of $.690$ and MAE of $.243$. \paper still has policy-rate MAE of $.165$, with substantial errors on policies of intermediate success. The experiment evaluates offline predictions for these policies.

\noindent\textbf{When replay preserves the outcome.} Replay teaches how motion changes with the command and carries forward the demonstrated outcome. In LapGym, executed $2\times$ lifts succeed, consistent with the faster targets, and training covers missed grasps and early releases. In SurRoL, the same speed edit makes the grasp fail, while the replay target still shows success. Adding pairs raises false successes from $1/24$ to $18/24$ in that single-run test. These experiments show why replay targets should be checked against execution when an edit can change contact. The environments, interventions, and policy sets differ.

\section{Blinded AI-judge study}
\label{sec:suppl_ai}

\subsection{Design and presentation}
Five judges from three model families review the same stimuli: Claude Opus 5.5, Claude Sonnet 5.5, GPT-6.1 Terra (low reasoning), GPT-6.1 Sol (medium reasoning), and Gemini 4 (\texttt{gemini-4-carbon-high}). We fixed trial selection, presentation, questions, parsing, and scoring before the first call.

The primary comparison uses 78 \paper--fine-tuned baseline (FT) pairs drawn with seed 20261112 before rating. Stop uses three episodes per dataset and hold uses three per bimanual dataset. Speed, reversal, release, and missed grasp use UCSD. The 24 \cosmosh (CH) pairs also use UCSD (Tab.~\ref{tab:ai_blocks}). Each model uses its native command convention, including FT's stored stops and holds on \textsc{Nephfat} and \textsc{Obuda}. Each model, scene, and command has one rollout at sampler seed 42.

Each trial shows the command and three 12-frame contact sheets: the real reference and generated clips A and B. Frames are evenly spaced. A red border marks command onset and a yellow ring identifies the held tool. We hide model and episode identities and present both A/B orders in fresh contexts without project information or reader outputs.

Judges choose A, B, or no clear difference, then score command following and tissue plausibility from 1 to 5. Command-specific questions ask about stillness, held and free arms, speed, return, and whether tissue follows the tool after release or a missed grasp.

Two planted pairs check a static stop against a moving recording and an identical pair. The realism task uses 16 single clips from distinct episodes (eight real, eight \paper). Each judge receives $2(78+24+2)+16=224$ presentations. The protocol permits retries for transport failures and omits missing answers. All five judges complete all presentations and pass both checks.

\begin{table}[t]
\centering
\footnotesize
\setlength{\tabcolsep}{3pt}
\caption{\textbf{AI-judge trial allocation and panel preference.} Scores average the five judges after averaging presentation orders. FT: success-only fine-tuned baseline; CH: \cosmosh. Command-level results are descriptive. Checks and realism are excluded from these scores.}
\label{tab:ai_blocks}
\begin{tabular*}{\columnwidth}{@{\extracolsep{\fill}}lcccc@{}}
\toprule
& \multicolumn{2}{c}{vs.\ FT} & \multicolumn{2}{c}{vs.\ CH} \\
Command & $n$ & Score & $n$ & Score \\
\midrule
Stop & 15 & $0.65$ & 6 & $1.00$ \\
Hold one arm & 12 & $0.60$ & -- & -- \\
Faster ($3\times$) & 12 & $0.71$ & -- & -- \\
Reverse & 12 & $0.73$ & 6 & $1.00$ \\
Early release & 15 & $0.77$ & 6 & $0.82$ \\
Missed grasp & 12 & $0.61$ & 6 & $1.00$ \\
\midrule
All comparisons & 78 & $0.68$ & 24 & $0.96$ \\
\bottomrule
\end{tabular*}
\end{table}

\subsection{Scoring and results}
Preference assigns 1 to a \paper win, 0 to a comparator win, and 0.5 to a tie. We average presentation orders within each trial. The panel score averages judges within trial and then averages across trials. Intervals use 10,000 bootstrap resamples of trials. They describe variation across trials for these fixed judges, without accounting for shared source episodes.

Panel preference is $0.68\,[0.63,0.73]$ against FT and $0.96\,[0.91,1.00]$ against CH. Counting a trial as a win when its judge mean exceeds $0.5$, and as half at equality, gives $0.76\,[0.67,0.85]$ against FT. Table~\ref{tab:ai_full} uses Wilcoxon signed-rank tests on order-averaged paired ratings, with unadjusted secondary $p$-values.

\begin{table*}[t]
\centering
\footnotesize
\setlength{\tabcolsep}{3pt}
\caption{\textbf{AI-judge preferences and paired ratings.} Brackets: 95\% trial-bootstrap intervals. Preference compares \paper with FT (78 pairs) or CH (24 UCSD pairs). CF/TP: command-following/tissue-plausibility differences on 1--5 scales. $p$: unadjusted Wilcoxon signed-rank value. Order: agreement of A/B and B/A preferences after un-swapping, over 104 pairs including checks.}
\label{tab:ai_full}\label{tab:ai_judges}
\begin{tabular*}{\textwidth}{@{\extracolsep{\fill}}lccccccc@{}}
\toprule
Judge & FT preference & CH & CF $\Delta$ [95\% CI] & $p$ & TP $\Delta$ [95\% CI] & $p$ & Order \\
\midrule
Claude Opus 5.5 & $0.64\,[0.57,0.70]$ & $0.94$ & $+0.53\,[0.30,0.78]$ & $5\times10^{-5}$ & $+0.29\,[0.12,0.47]$ & $0.0076$ & $0.88$ \\
Claude Sonnet 5.5 & $0.62\,[0.55,0.68]$ & $0.95$ & $+0.27\,[0.12,0.43]$ & $0.0128$ & $+0.22\,[0.10,0.36]$ & $0.0027$ & $0.68$ \\
GPT-6.1 Terra & $0.72\,[0.65,0.79]$ & $0.94$ & $+0.70\,[0.47,0.94]$ & $<10^{-4}$ & $+0.43\,[0.23,0.65]$ & $0.0022$ & $0.74$ \\
GPT-6.1 Sol & $0.73\,[0.67,0.80]$ & $0.99$ & $+0.87\,[0.59,1.15]$ & $<10^{-4}$ & $+0.49\,[0.26,0.74]$ & $0.0095$ & $0.81$ \\
Gemini 4 & $0.69\,[0.62,0.75]$ & $0.97$ & $+0.85\,[0.57,1.13]$ & $<10^{-4}$ & $+0.25\,[-0.08,0.58]$ & $0.0722$ & $0.78$ \\
\midrule
Five-judge mean & $0.68\,[0.63,0.73]$ & $0.96$ & -- & -- & -- & -- & -- \\
\bottomrule
\end{tabular*}
\end{table*}

Mean command-following and plausibility gains are positive for every judge. Gemini's plausibility interval crosses zero overall ($+0.25\,[-0.08,0.58]$, $p=0.0722$) and for early release ($-0.57\,[-1.60,0.40]$). Its early-release command preference is $0.87$.

The win, loss, and tie counts in Tab.~\ref{tab:ai_diagnostics} threshold each order-averaged score at $0.5$. The mean preference uses the original scores.

Judges more often report tissue staying behind after release or an open-jaw miss in \paper clips. These questions measure visible decoupling. Judges classify $8$--$10$ of 16 realism clips correctly ($50$--$63\%$) and call three to eight of the eight generated clips real.

\begin{table*}[t]
\centering
\footnotesize
\setlength{\tabcolsep}{3pt}
\caption{\textbf{AI-judge diagnostics.} Counts classify order-averaged scores above/below/equal to $0.5$. Release/missed: SV/FT percentages for tissue staying after opening/not following open jaws (15/12 pairs), averaged over orders. Realism columns count generated and real clips called real, then correct classifications.}
\label{tab:ai_diagnostics}
\begin{tabular*}{\textwidth}{@{\extracolsep{\fill}}lcccccc@{}}
\toprule
Judge & SV/FT/tie & Release & Missed & Gen.\ called real & Real called real & Accuracy \\
\midrule
Claude Opus 5.5 & 32/8/38 & 47/0 & 92/58 & 4/8 & 5/8 & 9/16 \\
Claude Sonnet 5.5 & 34/11/33 & 47/7 & 96/71 & 7/8 & 8/8 & 9/16 \\
GPT-6.1 Terra & 46/11/21 & 63/3 & 96/54 & 8/8 & 8/8 & 8/16 \\
GPT-6.1 Sol & 48/7/23 & 67/0 & 79/50 & 6/8 & 8/8 & 10/16 \\
Gemini 4 & 39/9/30 & 47/0 & 67/29 & 3/8 & 5/8 & 10/16 \\
\bottomrule
\end{tabular*}
\end{table*}

\subsection{Agreement and evaluation scope}
Across 102 comparisons, preference agreement is Krippendorff's $\alpha=0.58$ using interval distance on order-averaged scores. The protocol planned an ordinal calculation. Within-judge agreement across orders ranges from $0.68$ to $0.88$. Judge--reader concordance is $33/44$ ($0.75$). Agreement on the 1--5 scales was not measured.

The primary comparison includes 12--15 pairs per command. The 24 CH comparisons cover UCSD only. Contact sheets provide judgments at sampled frames. The clinical study and simulator execution provide separate evidence on perceived motion and physical outcomes.

\section{Clinical user study}
\label{sec:suppl_clinical}

\subsection{Participants and study design}
The 39 participants include 33 surgeons and six other clinicians. Their median experience is 11 years (IQR 6--15). They report watching a median of 74 hours of surgical video (IQR 61--80.5) and performing 26 robotic cases (IQR 14.5--36) per year.

Participants were blinded to model identity and study hypotheses. We randomized clip positions and trial order for each participant. Eligibility required passing both planted checks, and all 39 passed.

Each participant rates the same 104 pairs and 32 single clips. The pairs comprise 78 against the success-only fine-tuned baseline (FT), 24 against \cosmosh (CH), and two checks (Tab.~\ref{tab:clinical_allocation}). The 102 comparison pairs span 64 source episodes and yield 3,978 judgments, with some episodes appearing under multiple commands or comparators.

\begin{table}[!ht]
\centering
\small
\setlength{\tabcolsep}{3pt}
\caption{\textbf{Clinical trial allocation per respondent.} All 39 respondents rated the same set. The 102 model comparisons exclude two additional planted-check pairs.}
\label{tab:clinical_allocation}
\begin{tabular*}{\columnwidth}{@{\extracolsep{\fill}}lrr@{}}
\toprule
Command & vs.\ FT & vs.\ CH \\
\midrule
Stop & 15 & 6 \\
Hold one arm & 12 & -- \\
Faster ($3\times$) & 12 & -- \\
Reverse & 12 & 6 \\
Early release & 15 & 6 \\
Missed grasp & 12 & 6 \\
\midrule
Model-comparison pairs & 78 & 24 \\
\bottomrule
\end{tabular*}
\end{table}

Stop covers five datasets and hold covers four bimanual datasets. Speed, reversal, release, missed grasp, and all CH pairs use UCSD. Participants score command following, tissue plausibility, motion plausibility, and clinical realism from 1 to 5. For the single-clip task, they classify eight real recordings and 24 generated clips (eight per model) as real or generated.

\subsection{Scoring and uncertainty}
Score-derived preference assigns 1 when \paper has a higher command-following score, 0.5 for a tie, and 0 for a lower score. We also average paired score differences within the same participant and trial, using the same ratings for both summaries.

We use 20,000 crossed-bootstrap replicates for 95\% percentile intervals~\cite{owen2012bootstrap}. Each draw samples participants and, independently, source episodes within dataset. It keeps all commands and comparator contexts for a sampled episode. Estimates weight observed judgments equally. The analysis was specified after data collection and describes this participant sample and clip set.

\subsection{Paired results}
\paper has a 92.4\% score-derived, tie-adjusted preference (95\% CI [91.1,93.6]): 3,465 higher scores, 421 ties, and 92 lower scores. The strict win rate is 87.1\%. Preference is 90.3\% [88.9,91.7] against FT (3,042 judgments) and 99.1\% [98.2,99.8] against CH (936). The pooled result weights the comparators by their 78:24 pair counts.

\begin{table*}[!t]
\centering
\small
\setlength{\tabcolsep}{6pt}
\caption{\textbf{Clinical paired ratings (39 participants).} Mean score differences are \paper minus comparator on 1--5 scales, with 95\% crossed-bootstrap intervals. FT: success-only fine-tuned baseline; CH: \cosmosh. The comparisons use 78 FT pairs (60 source episodes) and 24 CH pairs (19 source episodes).}
\label{tab:clinical_ratings}
\begin{tabular*}{\textwidth}{@{\extracolsep{\fill}}lrrr@{}}
\toprule
Rating & \paper / FT mean & Difference vs.\ FT & Difference vs.\ CH \\
\midrule
Command following & 4.51 / 2.94 & $1.57\,[1.51,1.64]$ & $2.68\,[2.56,2.80]$ \\
Tissue plausibility & 4.51 / 2.93 & $1.58\,[1.51,1.64]$ & $2.65\,[2.54,2.76]$ \\
Motion plausibility & 4.50 / 2.93 & $1.58\,[1.51,1.64]$ & $2.67\,[2.56,2.78]$ \\
Clinical realism & 4.50 / 2.92 & $1.59\,[1.52,1.65]$ & $2.66\,[2.55,2.77]$ \\
\bottomrule
\end{tabular*}
\end{table*}

Command-following scores rise by 1.57 points against FT and 2.68 against CH (Tab.~\ref{tab:clinical_ratings}). Among the 33 surgeons, these gains are 1.56 [1.49,1.63] and 2.64 [2.52,2.78]. Their tissue-plausibility gains are 1.57 [1.50,1.64] and 2.61 [2.49,2.74]. The other clinician subgroup contains six participants.

\begin{table*}[!t]
\centering
\small
\setlength{\tabcolsep}{4pt}
\caption{\textbf{Command-level clinical results.} Score-derived preference counts a tied command-following score as half. Rating gains and preference use the same underlying scores. Intervals are 95\% crossed-bootstrap intervals; small command-level samples make these descriptive.}
\label{tab:clinical_commands}
\begin{tabular*}{\textwidth}{@{\extracolsep{\fill}}llrrr@{}}
\toprule
Comparator & Command & Pairs & Preference (\%) & Command-following gain \\
\midrule
FT & Stop & 15 & $90.4\,[86.8,93.5]$ & $1.59\,[1.44,1.74]$ \\
FT & Hold one arm & 12 & $88.6\,[85.0,91.9]$ & $1.52\,[1.35,1.68]$ \\
FT & Faster ($3\times$) & 12 & $92.1\,[88.5,95.1]$ & $1.66\,[1.50,1.81]$ \\
FT & Reverse & 12 & $89.3\,[84.5,93.1]$ & $1.53\,[1.33,1.72]$ \\
FT & Early release & 15 & $90.6\,[87.4,93.4]$ & $1.56\,[1.42,1.70]$ \\
FT & Missed grasp & 12 & $90.9\,[87.5,93.9]$ & $1.56\,[1.42,1.72]$ \\
\midrule
CH & Stop & 6 & $98.7\,[96.6,100.0]$ & $2.59\,[2.35,2.84]$ \\
CH & Reverse & 6 & $100.0\,[100.0,100.0]$ & $2.77\,[2.53,2.99]$ \\
CH & Early release & 6 & $99.1\,[97.6,100.0]$ & $2.66\,[2.44,2.88]$ \\
CH & Missed grasp & 6 & $98.5\,[96.2,100.0]$ & $2.68\,[2.48,2.88]$ \\
\bottomrule
\end{tabular*}
\end{table*}

The all-win CH reversal comparisons give a bootstrap interval of [100,100] for those observed clips (Tab.~\ref{tab:clinical_commands}). Release and missed-grasp trials record plausibility scores. They provide no binary tissue-following rates.

\subsection{Single-clip realism}
\begin{table}[!ht]
\centering
\small
\setlength{\tabcolsep}{3pt}
\caption{\textbf{Single-clip realism judgments.} Each row uses eight clips and 312 responses. Clip sets are unmatched across sources; CH uses UCSD only. Rates are descriptive, with 95\% crossed-bootstrap intervals.}
\label{tab:clinical_realism}
\begin{tabular*}{\columnwidth}{@{\extracolsep{\fill}}lrr@{}}
\toprule
Clip source & Judged real & Rate (\%) \\
\midrule
Real recordings & 294/312 & $94.2\,[90.7,97.1]$ \\
\paper & 291/312 & $93.3\,[89.7,96.2]$ \\
FT & 215/312 & $68.9\,[61.9,75.6]$ \\
CH & 90/312 & $28.8\,[20.2,38.5]$ \\
\bottomrule
\end{tabular*}
\end{table}

Participants classify 291 of 312 \paper presentations (93.3\%) as real (Tab.~\ref{tab:clinical_realism}). Real recordings, \paper, and FT each use a different set of eight clips: two \textsc{Nephfat}, two \textsc{Turin}, one \textsc{Obuda}, one \textsc{MIRACLE}, and two UCSD. CH uses eight UCSD clips. The rates describe these unmatched sets. The overall task contains eight real and 24 generated clips.

\subsection{Agreement and scope}
We calculate ordinal Krippendorff's $\alpha$~\cite{krippendorff2011alpha} over 204 trial-model units for each scale. The values are $0.619$ for command following, $0.620$ for tissue plausibility, $0.617$ for motion plausibility, and $0.620$ for clinical realism. Exact pairwise agreement is 38.8--39.0\%, and 86.0--86.2\% of ratings agree within one point. Command-following $\alpha$ ranges from 0.499 for hold to 0.664 for reversal. For binary realism, nominal $\alpha$ is 0.342 and exact agreement is 73.1\%.

Agreement is much lower within each model. Command-following $\alpha$ is 0.004 for \paper, $-0.001$ for FT, and 0.011 for CH. Participants agree more on differences between models than on rankings of individual clips from a single model. The study records scores and binary classifications.

\section{Teaser command-response measurements}
\label{sec:suppl_teaser_radar}

The fine-tuned models in main Fig.~\ref*{fig:teaser} use training seed 0. Table~\ref{tab:teaser_scores} collects the raw values from main Tab.~\ref*{tab:action} (stop), Tab.~\ref{tab:suppl_seed0_tools} (return), and main Tab.~\ref*{tab:ucsd} (tissue). Each score uses the sampler seeds and eligible episodes in its source table. For single-arm holds, see main Tab.~\ref*{tab:ablation} and Tab.~\ref{tab:suppl_hold_tool}.

The qualitative example is UCSD episode 233, selected by the median four-command contrast, with sampler seed 42.

\noindent\textbf{Axis scales.} Let the direction-aligned values be
\[
q=(1-r_{\rm stop},\;k_{\rm return},\;-d_{\rm release},\;\mathrm{AUROC},\;\ell_{\rm pull}).
\]
On axis $j$, model $m$ has radius $q_{m,j}/q_{\mathrm{SV},j}$. The outer ring is \paper's value, and the label gives the raw score and its favorable direction. All ratios fall in $[0,1]$ without clipping. Read each axis independently. On harder pull, FT and \paper share the outer value.

\noindent\textbf{Measurements.} Stop is the unweighted mean over five datasets of zero-command motion divided by logged motion. Its axis shows the suppressed share, $1-r_{\rm stop}$. The other axes use UCSD. Return is the fraction of the real path retraced from $I_{36}$. Release measures tissue decoupling after opening in learned 3-D. Missed grasp uses raw AUROC, and harder pull uses the tissue-lift log-ratio at $1.5\times$.

\noindent\textbf{Two-seed return.} On the 28 episodes valid across both methods and seeds, return is $0.743$ for FT and $0.939$ for \paper (paired gain $+0.196\,[0.145,0.247]$, 95\% episode-level $t$ CI). The teaser uses each seed-0 source table's eligible outputs.

\begin{table}[!ht]
\centering
\footnotesize
\setlength{\tabcolsep}{3pt}
\caption{\textbf{Teaser raw measurements (training seed 0).} FT: success-only fine-tuned baseline. Source tables are listed above.}
\label{tab:teaser_scores}
\fittable{%
\begin{tabular}{@{}lrrr@{}}
\toprule
Metric & \cosmosh & FT & \paper \\
\midrule
Stop ratio $\downarrow$ & .6072 & .6184 & \textbf{.3830} \\
Tool return $\uparrow$ & .23 & .72 & \textbf{.94} \\
Release (mm) $\downarrow$ & $-.32$ & $-.36$ & $\mathbf{-3.86}$ \\
Missed-grasp AUROC $\uparrow$ & .54 & .72 & \textbf{.93} \\
Harder-pull log-ratio $\uparrow$ & .37 & \textbf{.48} & \textbf{.48} \\
\bottomrule
\end{tabular}}
\end{table}

\section{\benchname{} benchmark card}
\label{sec:suppl_benchmark_card}

\subsection{Purpose and test splits}
\benchname{} measures command response against targets built from real video and consequence accuracy wherever an executed counterfactual is available. Separate failure recordings and independent judgments add evidence about plausibility. The generator sees the first frame and commands. Readers can use future images, masks, tracks, and depth after generation.

The core suite uses 94 episodes from five Open-H~\cite{openh2026} bench-top datasets held out from fine-tuning (Tab.~\ref{tab:safe_splits}). Backbone pretraining may overlap these datasets. The \cosmosh documentation lists the Turin MITIC and UCSD groups~\cite{cosmoshsim2026}.

\begin{table}[!ht]
\centering
\footnotesize
\setlength{\tabcolsep}{3pt}
\caption{\textbf{\benchname{} core test splits.} The counts total 94 edit episodes. UCSD has 120 logged test episodes; the core command-edit subset contains 30. Reader-specific eligible subsets and fidelity denominators are reported separately.}
\label{tab:safe_splits}
\begin{tabular}{@{}lp{0.34\columnwidth}rr@{}}
\toprule
Dataset & Bench-top setting & \shortstack{Edit\\episodes} & \shortstack{Logged\\episodes} \\
\midrule
\textsc{Nephfat}~\cite{pham2026nephfat} & nephrectomy-fat phantom (iMerse), stereo & 20 & 20 \\
\textsc{Turin}~\cite{pescio2025suturing} & plastic-pad manipulation & 24 & 24 \\
\textsc{Obuda} & ex-vivo pork manipulation & 12 & 12 \\
\textsc{MIRACLE} & needle regrasp & 8 & 8 \\
UCSD~\cite{chen2026ucsd} & tissue retraction & 30 & 120 \\
\midrule
Core suite & five datasets & 94 & \\
\bottomrule
\end{tabular}
\end{table}

The UCSD edit sets overlap: 15 scenes for early release, 30 for open-jaw missed grasp, 30 for graded pulls, and 29 eligible for faster reach. See each reader for its valid-scene count (Secs.~\ref{sec:suppl_reach} and~\ref{sec:suppl_rt_tool}, main Fig.~\ref*{fig:graded_pull}). UCSD fidelity uses 30, 51, or 120 episodes depending on the model (Sec.~\ref{sec:suppl_protocol}).

\subsection{Commands and reference evidence}
We edit commands in physical units before each model's normalization and hold the initial image fixed. Real-turn reversal starts from $I_{36}$. Table~\ref{tab:safe_commands} lists the reference for each edit. Replay supplies a target path, while simulation provides an executed outcome.

\begin{table*}[!t]
\centering
\small
\setlength{\tabcolsep}{5pt}
\renewcommand{\arraystretch}{1.12}
\caption{\textbf{\benchname{} commands and ground-truth scope.} Constructed targets evaluate command response. Real references provide consequence evidence; only executed simulator outcomes give exact counterfactual truth. Human/AI judgments are an additional evidence layer.}
\label{tab:safe_commands}
\begin{tabular}{@{}p{0.18\textwidth}p{0.14\textwidth}p{0.24\textwidth}p{0.36\textwidth}@{}}
\toprule
Command & Ground truth & Desired response & Reference and limits \\
\midrule
Stop & Constructed & suppress commanded motion & Repeat $I_0$; passive tissue relaxation is omitted. \\
Stop after motion & Constructed & follow three chunks, then stop & Real frames through $t=36$, then a frozen frame; relaxation is omitted. \\
Hold one arm & Constructed & held arm stays; other arm follows its log & Frozen held-arm track and the other arm's real track. \\
Faster ($2,3,4\times$) & Constructed & traverse the time-scaled real path & Subsampled real video/tracks; speed can change contact and grasp success. \\
Slower ($0.6\times$) & Constructed & traverse the slower real path & Time-scaled real video and tracks. \\
Reverse from a real turn & Constructed & retrace the path from $I_{36}$ & Time-reversed real tool path. \\
Generated round trip & Constructed, relative & reverse the generated outward motion & Model's own outward leg; no external outcome truth. \\
Swap arms & Constructed, directional & each arm follows the other's command & Directional reference only. \\
Early release (UCSD) & Real reference & tissue ceases to follow the moving tool & Tissue readers and separate real missed grasps; no exact counterfactual. \\
Missed grasp, open jaws (UCSD) & Real reference & tissue does not move as if captured & Separate real missed grasps; no paired counterfactual truth. \\
Graded pull ($0$--$2\times$, UCSD) & Constructed, relative & displacement increases with scale & Ordering/correlation, not a known force--deformation law. \\
SurRoL interventions & Exact simulation & match the executed outcome & Executed stop, speed, reversal; contact release compares demonstration-only and failure-data models. \\
LapGym interventions & Exact simulation & match tool and tissue outcomes & Tool error for five commands. Tissue measurements cover selected outcomes (Sec.~\ref{sec:suppl_exact_simulation}). \\
\bottomrule
\end{tabular}
\end{table*}

\noindent\textbf{Simulator tests.} NeedlePick supplies executed stop, speed, reversal, and release outcomes. GraspLiftTouch adds deformable-tissue responses. Both native-render tests use 24 states (Sec.~\ref{sec:suppl_exact_simulation}). The transferred LapGym study tests 11 policies on 24 scenes over two training seeds, with intervals conditional on the trained runs. Its independent SAM~2.1 check covers 48 generated clips from four scenes and one run (Secs.~\ref{sec:suppl_sim_transfer}).

\subsection{Readers and definition timing}
Table~\ref{tab:safe_readers} gives the measurement and definition timing for each reader. Tip drift, hold, and return were defined after generation. Faster reach was defined after training and before measurement.

\begin{table*}[!t]
\centering
\small
\setlength{\tabcolsep}{5pt}
\renewcommand{\arraystretch}{1.12}
\caption{\textbf{Reader definitions and timing.} Directions describe the command-specific target. A favorable tissue-reader score does not establish correct metric geometry or physical dynamics.}
\label{tab:safe_readers}
\begin{tabular}{@{}p{0.25\textwidth}p{0.45\textwidth}p{0.25\textwidth}@{}}
\toprule
Reader & Quantity and interpretation & Definition timing \\
\midrule
Moving-pixel L1 & Logged-frame error on per-dataset moving masks; lower is better. & Before scoring. \\
Whole-frame stop ratio & Stop motion relative to the same model's logged motion; lower is better. & Before scoring. \\
Near-tool tissue stop (STEP) & Residual 3-D tissue motion near the tool; lower is better. & Before scoring. \\
Tool-tip stop drift & Residual tip displacement in pixels; lower is better. & After rollouts existed. \\
Held-arm travel / share & Held-tip travel, absolute or relative to logged travel; lower is better. & After rollouts existed. \\
Faster reach fraction & Fitted fraction of the time-subsampled real tip displacement; target 1, with overshoot reported. & After training, before measurement (Sec.~\ref{sec:suppl_reach}). \\
Return fraction & Fitted fraction retraced along a real or generated outward path; target 1. & After rollouts existed (Sec.~\ref{sec:suppl_rt_tool}). \\
Release decoupling (STEP) & Lift change after opening; more negative indicates decoupling. The learned 3-D scale is reported in mm. & Before scoring. \\
Missed-grasp log-ratio / AUROC & Tissue motion with open jaws; lower lift ratio and higher discrimination AUROC. & Before scoring. \\
Dose rank correlation & Scene-wise monotonicity under pull scaling; higher is better. & Before graded-pull rollouts. \\
Perceptual / video metrics & Standard image/video quality; interpreted alongside motion and fidelity. & Standard metric definitions. \\
\bottomrule
\end{tabular}
\end{table*}

Reach and return require at least 20\,px of real travel. Fractions above one indicate overshoot (Eq.~\ref{eq:tool_fraction}). The tissue reader estimates 3-D displacement from video, with stereo comparisons where available.

\noindent\textbf{Reference controls.} A copy of $I_0$ checks whether fidelity metrics reward static clips. On \textsc{Nephfat}, it has FDS@72 $0.053$ versus $0.077$ for \cosmosh (Tab.~\ref{tab:suppl_fds}). Re-seeding (42 and 7) measures variation under the same command. Registered gains must exceed two paired SEs and the metric's noise floor. Later readers report uncertainty and definition timing.

\subsection{Human and AI judgment sets}
Five AI judges compare both orders of 104 pairs, including two checks, and rate 16 single clips (224 presentations each). Against FT, panel preference is $0.68\,[0.63,0.73]$. Judge--reader concordance is $33/44$ ($0.75$). Judge versions and scoring are in Sec.~\ref{sec:suppl_ai}.

The clinical study uses the same FT/CH pair allocation, with 39 participants rating 104 pairs and 32 single clips each. Its 92.4\% preference is derived from command-following scores, with half credit for ties. Section~\ref{sec:suppl_clinical} gives participant details, uncertainty, and agreement.

\subsection{Baseline leaderboard}
Tables~\ref{tab:safe_leaderboard_stop} and~\ref{tab:safe_leaderboard_ucsd} collect scores for six families: \cosmosh, \dreams, \egswm, a \textsc{KVLR}-style action field, LoRA, and the joint training ladder. Each cell points to its source. Dashes mark unreported scores. The release will include the dataset, eligible episode count, command convention, sampler seeds, and decoding for each result.

\begin{table}[!ht]
\centering
\footnotesize
\setlength{\tabcolsep}{2pt}
\caption{\textbf{\benchname{} stop leaderboard ($\downarrow$).} Scores come from main Tab.~\ref*{tab:action}, plus failure and stop rows from Tab.~\ref{tab:suppl_training_ladder}. FT: fine-tuned baseline.}
\label{tab:safe_leaderboard_stop}
\begin{tabular*}{\columnwidth}{@{\extracolsep{\fill}}lrrrrr@{}}
\toprule
Model & Neph. & Turin & Obuda & MIRA. & UCSD \\
\midrule
\cosmosh & .504 & .560 & .506 & .516 & .950 \\
Dreams & .721 & .870 & .636 & .717 & .974 \\
\egswm & .886 & .976 & .876 & .849 & .931 \\
\textsc{KVLR-AF} & 1.002 & -- & .867 & -- & -- \\
LoRA & .956 & -- & .575 & -- & .701 \\
\midrule
FT & .961 & .443 & .528 & .410 & .750 \\
\quad + failure data & 1.013 & .392 & .534 & .395 & .724 \\
\quad + stop pairs & .358 & .278 & .396 & .309 & .668 \\
\paper & \textbf{.336} & \textbf{.256} & \textbf{.390} & \textbf{.285} & \textbf{.648} \\
\bottomrule
\end{tabular*}
\end{table}

\begin{table}[!ht]
\centering
\footnotesize
\setlength{\tabcolsep}{2pt}
\caption{\textbf{\benchname{} UCSD scores (training seed 0).} L1 and return come from Tabs.~\ref{tab:suppl_fidelity} and~\ref{tab:suppl_seed0_tools}. Release decoupling (mm) and missed-grasp AUROC come from main Tab.~\ref*{tab:ucsd}.}
\label{tab:safe_leaderboard_ucsd}
\begin{tabular*}{\columnwidth}{@{\extracolsep{\fill}}lrrrr@{}}
\toprule
Model & L1 $\downarrow$ & Return $\uparrow$ & Release $\downarrow$ & AUROC $\uparrow$ \\
\midrule
\cosmosh & .352 & .23 & $-.32$ & .54 \\
Dreams & .374 & -- & $-.01$ & .54 \\
\egswm & .288 & -- & $-.01$ & .49 \\
\textsc{KVLR-AF} & -- & -- & -- & -- \\
LoRA & \textbf{.259} & -- & -- & -- \\
\midrule
FT & .271 & .72 & $-.36$ & .72 \\
\quad + failure data & .262 & .84 & $\mathbf{-4.96}$ & .89 \\
\quad + stop pairs & .265 & .87 & $-4.46$ & .88 \\
\paper & .264 & \textbf{.94} & $-3.86$ & \textbf{.93} \\
\bottomrule
\end{tabular*}
\end{table}

\noindent\textbf{Held-out fidelity.} Table~\ref{tab:suppl_lodo_fidelity} gives absolute moving-region errors alongside the paired contrasts in main Table~\ref*{tab:lodo}(b). Each fold trains on the other four datasets; Ctrl is the matched fine-tuned control and SV-s is \svs.

\begin{table}[!ht]
\centering\footnotesize\setlength{\tabcolsep}{1pt}
\caption{\textbf{Moving-region MAE on held-out datasets.} Means and 95\% CIs ($\times10^{-3}$, $\downarrow$). Difference: paired episode-bootstrap CI using three sampler seeds. Folds have equal weight. Means and contrasts are rounded separately. SV-s: \svs. CH: \cosmosh.}
\label{tab:suppl_lodo_fidelity}
\begin{tabular*}{\columnwidth}{@{\extracolsep{\fill}}lcccc@{}}
\toprule
Fold ($N$) & Ctrl & SV-s & CH & SV-s $-$ Ctrl \\
\midrule
\shortstack[l]{\textsc{UCSD}\\(24)} & \shortstack[r]{74.0\\$[63.2,85.9]$} & \shortstack[r]{70.8\\$[60.8,81.6]$} & \shortstack[r]{\textbf{67.6}\\$[59.1,76.4]$} & \shortstack[r]{$-3.21$\\$[-5.5,-1.2]$} \\[2pt]
\shortstack[l]{\textsc{Turin}\\(24)} & \shortstack[r]{132.3\\$[125.1,139.9]$} & \shortstack[r]{131.5\\$[124.3,138.9]$} & \shortstack[r]{\textbf{117.8}\\$[110.9,124.9]$} & \shortstack[r]{$-0.86$\\$[-3.7,+1.2]$} \\[2pt]
\shortstack[l]{\textsc{MIRACLE}\\(8)} & \shortstack[r]{132.2\\$[108.8,153.4]$} & \shortstack[r]{126.9\\$[108.1,143.9]$} & \shortstack[r]{\textbf{117.6}\\$[100.5,134.3]$} & \shortstack[r]{$-5.31$\\$[-13.4,+1.5]$} \\[2pt]
\shortstack[l]{\textsc{Nephfat}\\(20)} & \shortstack[r]{108.5\\$[86.7,135.9]$} & \shortstack[r]{105.7\\$[83.1,133.0]$} & \shortstack[r]{\textbf{102.3}\\$[82.4,126.7]$} & \shortstack[r]{$-2.76$\\$[-6.7,+0.8]$} \\[2pt]
\shortstack[l]{\textsc{Obuda}\\(12)} & \shortstack[r]{151.0\\$[131.6,171.7]$} & \shortstack[r]{\textbf{149.2}\\$[130.3,169.4]$} & \shortstack[r]{152.0\\$[133.0,172.2]$} & \shortstack[r]{$-1.78$\\$[-3.0,-0.7]$} \\[2pt]
\midrule
\shortstack[l]{5-fold mean\\(88)} & \shortstack[r]{119.6\\$[111.5,128.1]$} & \shortstack[r]{116.8\\$[109.3,124.8]$} & \shortstack[r]{\textbf{111.5}\\$[104.5,119.0]$} & \shortstack[r]{$-2.78$\\$[-4.7,-1.1]$} \\[2pt]
\bottomrule
\end{tabular*}
\end{table}

\subsection{Release commitment}
We will release \benchname{} for non-commercial research under the source-dataset terms. The package will include episode lists and UCSD command subsets, test clips, first frames, and logged commands, edit generators, evaluation code, readers, and decision rules, plus static and re-seed controls, and the masks, tip tracks, and stereo calibrations used by the readers. It will also include baseline outputs and scores, AI-judge stimuli and answers, and the SurRoL command protocol.

\subsection{Intended use and limitations}
\benchname{} supports command-response evaluation, reader development, and model comparison on phantom and ex-vivo tasks. The benchmark covers a limited set of platforms, with real failure edits and the clearest speed gains on UCSD. Small test sets, retrospective reader definitions, and estimated depth shape the precision and scope of the results.

Constructed replay targets describe desired trajectories. Executed simulator outcomes test physical consequences for two tasks. Separate real failures and independent judgments help assess plausibility on the observed clips.
\FloatBarrier

\end{document}